%% file: main.tex
\documentclass[10pt,twocolumn,letterpaper]{article}
\PassOptionsToPackage{final}{graphicx}
\usepackage{wacv}              

\input{preamble}

\input{mathmacros}
\input{tu_bs_colors}
\usepackage{siunitx}

\definecolor{wacvblue}{rgb}{0.21,0.49,0.74}
\usepackage[pagebackref,breaklinks,colorlinks,allcolors=wacvblue]{hyperref}

\def\wacvPaperID{5} 
\def\confName{WACV}
\def\confYear{2027}

\title{Region-of-Interest Warping \\for Efficient Semantic Segmentation of Driving Scenes}

\author{
  Timo Bartels\textsuperscript{1},
  Danish Nazir\textsuperscript{1},
  Jan Piewek\textsuperscript{2},
  Thorsten Bagdonat\textsuperscript{2},
  Tim Fingscheidt\textsuperscript{1}\\
  \textsuperscript{1}Technische Universität Braunschweig, Germany\\
  \textsuperscript{2}Group Innovation, Volkswagen AG, Wolfsburg, Germany\\
  \small\texttt{\{timo.bartels,danish.nazir,t.fingscheidt\}@tu-bs.de}
  \\
  \small\texttt{\{jan.piewek,thorsten.bagdonat\}@volkswagen.de}\\[4pt]
  \normalsize Accepted at the UrbanState Workshop at WACV 2027
}

\begin{document}
\maketitle
\begin{abstract}
  A deep neural network (DNN) for semantic segmentation classifies each pixel of an input image. Typically, this is done by convolutional neural networks or transformers, which assign to each pixel the same amount of computational effort regardless of its position in the image. However, the spatial distribution of errors of such networks is not uniform across the image as most segmentation errors in automotive data occur close to the horizon. This is due to smaller-sized objects (relatively more object contours) and a more uniform class prior close to the horizon. We exploit this fact and propose a horizon-aligned image transformation as novel image pre-processing method for improved efficiency. We aim at significantly decreasing the computational complexity (FLOPs) of DNNs while roughly keeping performance (mIoU) by warping the input image so that high-error regions (close to the horizon) retain high resolution, while low-error regions are spatially downsampled. Our method can be applied to most semantic segmentation DNN architectures, even without training or fine-tuning on the warped representations, although the latter is an option. We evaluate on various automotive benchmarks, such as Cityscapes, KITTI, and A2D2, and also prove applicability to tasks beyond semantic segmentation, which are panoptic segmentation and object detection. \textit{On Cityscapes, at about the same mIoU performance, we decrease the FLOPs for a variety of network topologies (CNNs, transformers) by up to $71\%$, and increase the frames per second (fps) on an \texttt{NVIDIA A100} GPU hardware by up to $56\%$.} Our proposed region-of-interest warping method for dense prediction tasks turns out to be more effective than current state-of-the-art pruning, while not excluding its combined usage.
\end{abstract}

\section{Introduction}
\label{sec:intro}
The dense prediction task of semantic segmentation assigns a class label to each pixel in an input image. Convolutional neural networks (CNNs) were the first models to achieve high accuracy on standard benchmarks such as Cityscapes \cite{Cordts2016} and ADE20K \cite{Zhou2017}. More recently, transformers have been adopted for image processing, resulting in further performance improvements \cite{Dosovitskiy2021, Xie2021}.

A core component of vision transformers---global self-attention---introduces significant computational overhead and scales quadratically with input image size \cite{Cheng_2022_CVPR,10205465,Fang_2023_CVPR}. As a result, especially in low-complexity settings, CNNs and hybrid models remain widely used \cite{xu2023pidnet, ddrnet}. These models are particularly relevant for edge applications such as environment perception in (autonomous) vehicles, where high accuracy, low computational cost, and minimal latency are critical.
Semantic segmentation performance is typically evaluated using three key metrics: mean intersection over union (mIoU) for quality, floating point operations (FLOPs) for computational complexity, and frames per second (fps) to reflect real-time efficiency on a given hardware platform. Accordingly, in our study, we report all three metrics, with fps measured on \texttt{NVIDIA A100 and GTX 1080 TI} GPUs.

Additional model compression techniques can be employed to further improve segmentation efficiency on edge devices, including knowledge distillation \cite{10204863, Hinton2014, 9578915, Romero2015}, quantization \cite{8953869, Nagel_2019_ICCV, Fang2020Post}, and structured pruning \cite{CAP, ACOSP, 10378640, slimming, fingscheidt_dnndataautomateddriving, varghese2022joint}. Structured pruning, in particular, is widely adopted and focuses on removing redundant components from the network architecture while leaving the input and intermediate feature representations unchanged \cite{slimming}.
Feature pruning has also been explored as an alternative approach, e.g., Tang \etal \cite{10378640} proposed pruning image tokens that are already confidently classified by early auxiliary heads. Meanwhile, input-level modifications, such as spatial warping or region-of-interest selection, have been successfully applied to object detection \cite{Girshick2015, Lin2017feature}, classification \cite{Yang_2020_CVPR}, and face parsing \cite{Lin_2019_CVPR}, but remain relatively underexplored for semantic segmentation. Marin \etal \cite{Marin2019} introduced a content-adaptive downsampling technique for semantic segmentation, while Jin \etal \cite{jin2021learning} proposed a small auxiliary CNN to learn how to downsample the input image. However, both approaches result in notable reductions in mIoU.

In this work, we make three key contributions. First, we propose a novel method for warping the input image in semantic segmentation tasks for automotive applications by leveraging their specific biases. This approach reduces image size while preserving high resolution in error-prone regions, thereby increasing fps and substantially decreasing FLOPs, while maintaining high segmentation performance (mIoU).
Second, we introduce a highly efficient approach to compute the warping, keeping the computational overhead for (un-)warping minimal.
Third, we propose an optional fine-tuning stage on warped images to potentially regain segmentation performance.
We evaluate our method across a range of architectures, including CNNs and vision transformers, on multiple automotive datasets such as Cityscapes \cite{Cordts2016}, A2D2 \cite{Geyer2020}, and KITTI \cite{Geiger2013}. Finally, we demonstrate that our method generalizes to other tasks, including panoptic segmentation and object detection.

\section{Related Work}
\label{sec:related}

\subsection{Semantic Segmentation}
\label{sec:semseg}
With the rise of CNNs \cite{Zhao2016a, annn, He2019b, Long2015}, the task of semantic segmentation---where each pixel is assigned a class label---has gained significant popularity. Fully convolutional networks (FCNs) first revolutionized the field \cite{Long2015}. 
More recently, the adoption of transformers for vision tasks such as semantic segmentation marked the next major paradigm shift in the field \cite{Cheng_2022_CVPR,10205465,Fang_2023_CVPR}.
Despite the variety of architectural approaches, modern networks still assign the same amount of computation to each input pixel. This is why in this work, we propose to focus computational expense on error-prone image regions to improve network efficiency, which can be applied to both CNNs and transformers.

\subsection{Efficient Semantic Segmentation}
\label{sec:effsemseg}
The real-world deployment of neural networks depends heavily on their efficiency, motivating the usage of model compression techniques, especially for edge deployment, e.g., in vehicles.
Beyond architectural improvements, further training techniques, like knowledge distillation \cite{10204863, Hinton2014, 9578915, Romero2015}, quantization \cite{8953869, Nagel_2019_ICCV, Fang2020Post}, and structured pruning \cite{CAP, ACOSP, 10378640, Bejnordi2020Batch-shaping, Bai, varghese2022joint}, can be employed to improve efficiency. Jin \etal \cite{10204863} proposed a new loss function for knowledge distillation consisting of an instance, a class, and a batch distillation term.
Fang \etal \cite{Fang2020Post} proposed piecewise linear quantization to reduce post-training quantization error without requiring retraining.
Liu \etal \cite{slimming} used $L_1$ regularization on the scaling factors of batch normalization layers to identify and remove entire irrelevant convolutional output channels. Similarly to structured pruning, network slimming techniques focus on training networks that can dynamically prune channels to adjust their width during runtime. Xue \etal \cite{xue2022slimseg} proposed \texttt{SlimSeg}, a slimmable network for semantic segmentation that enables adaptive inference. However, both, structured pruning and network slimming, neglect modifications on input level. We propose pruning on input level via a region-of-interest warping (RoI) technique, which can also be applied, by compressing the input to varying degrees.

\subsection{Region-of-Interest Warping}
\label{sec:roiwarp}
RoI warping techniques aim to allocate computational resources more effectively by focusing processing on spatially important areas of an image. Such methods have been successfully applied in object detection and classification tasks, where the input image or features are adaptively pooled or rescaled to emphasize salient regions \cite{Girshick2015, Lin2017feature, Yang_2020_CVPR}. Yang \etal \cite{Yang_2020_CVPR} introduced resolution-adaptive networks (RANets), which adjust input image resolution based on prediction confidence, enabling early exits for easy samples in classification.
Most RoI methods crop image regions in a rigid manner; Lin \etal \cite{Lin_2019_CVPR} proposed RoI tanh-warping, a spatial transformation that non-linearly compresses peripheral regions while preserving details in central areas for face parsing.

For semantic segmentation, RoI-based strategies and input warping have received comparatively little attention. Existing work includes content-adaptive downsampling \cite{Marin2019} and auxiliary CNN-based downsampling \cite{jin2021learning}, both of which lead to noticeable performance degradation. We propose a novel input warping approach being most advantageous for semantic segmentation in automotive scenarios, where computational efficiency and spatial accuracy are both critical. Our contributions are threefold: (1) Instead of tanh-based warping, we introduce a new method for spatial warping of input images exploiting typical spatial biases of automotive image data, reducing overall image size while preserving resolution in semantically rich regions. (2) We design a highly efficient warping mechanism with negligible computational overhead, enabling real-time deployment. (3) We show how an optional fine-tuning stage can be realized on warped inputs. Our method is model-agnostic and applicable to both CNNs and vision transformers, and we demonstrate its effectiveness across multiple automotive benchmarks, as well as its generalization to other dense prediction tasks.

\section{Method}
\label{sec:method}
In the following, we introduce our proposed methods, starting with the spatial error distribution analysis of the Cityscapes \cite{Cordts2016} dataset in Section \ref{sec:motivation}. Building upon this analysis, in Section \ref{sec:HWarpMinus} we introduce our novel horizon warping. In Section \ref{sec:slicedwarpingmatrixmultiplication}, we present our efficient method for calculating the warping. Finally, in Section \ref{sec:fine-tuning}, we describe the fine-tuning setup for the warped images.
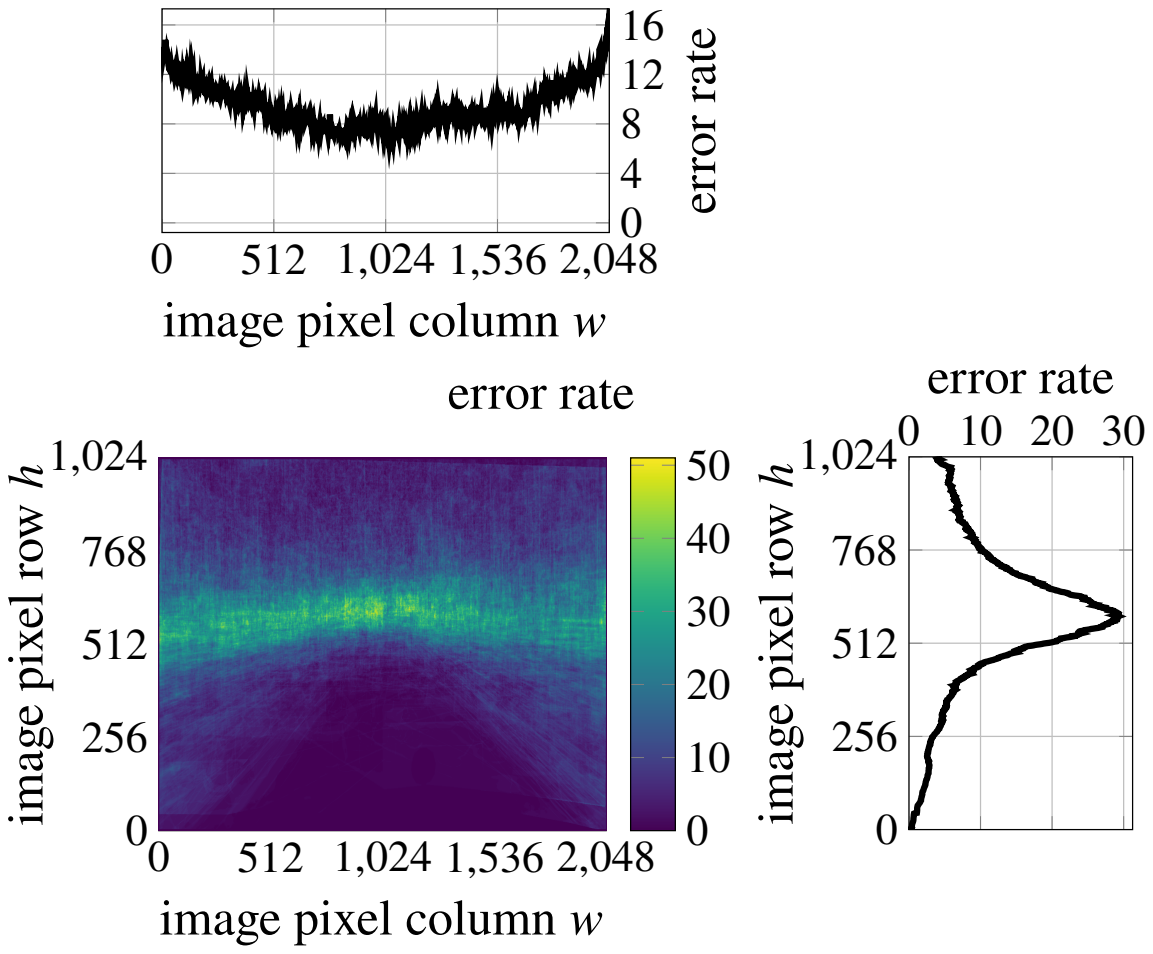
\begin{figure}[t]
\centering
\resizebox{0.9\columnwidth}{!}{%
  \subimport{./figures/fehlerverteilung}{fehlerverteilung.tex}%
}
   \caption{\textbf{Spatial error distribution} accumulated over all 500 images of $\mathcal{D}^\mathrm{CS}_\mathrm{val}$ for a \texttt{SegFormer MiT-B2} trained on the Cityscapes train split $\mathcal{D}^\mathrm{CS}_\mathrm{train}$. The colors represent the error rate at a pixel position $(w,h)$. The top and right curves show the error distribution over all rows and all columns, respectively. Error rates in (\%).}
    \label{fig:error_dist}
\end{figure}

\subsection{Spatial Error Distribution Analysis}
\label{sec:motivation}
In Figure \ref{fig:error_dist}, we analyze the spatial error distribution of semantic segmentation on the Cityscapes validation set $\mathcal{D}^\mathrm{CS}_\mathrm{val}$, visualizing the error rate at each pixel position (bottom left), per column (top), and per row (right). The error rate serves as a measure of difficulty associated with different spatial positions in the image. Our analysis reveals that pixels close to the horizon exhibit the highest error rates and are more challenging to segment, whereas error rates are significantly lower at the top and bottom of the image. The error distribution along the image rows $h$ (Figure \ref{fig:error_dist} (right)) underlines this observation: There is a strong peak around the horizon where the error rate is more than three times as large as at the bottom or top region.
This pattern may be explained by several factors: Distant objects close to the horizon are generally harder to detect as they are smaller, the class prior is more uniform close to the horizon, and high-variety classes such as pedestrians and riders are more frequent in this region. Also, semantic segmentation DNNs struggle with object contours, which make up a larger proportion of an object the more distant it is from the camera. We will build upon this vertical error distribution with the design of our proposed methods.

The horizontal error distribution (Figure \ref{fig:error_dist} (top)) is more uniform, where pixels at the left and right image border exhibit an only slightly higher error rate compared to the center image column. Accordingly, our proposed methods will warp in horizontal direction regardless of this error distribution.

\subsection{Novel Horizon Warping (\texorpdfstring{\texttt{HWarp}$^-$}{HWarp-})}
\label{sec:HWarpMinus}
We utilize the vertical error distribution for the design of our proposed methods, horizon warping (\texttt{HWarp}), which consists of three variants: \texttt{HWarp}$^-$, \texttt{HWarp}, and \texttt{HWarp}$^+$. These variants build upon each other, being step-by-step more sophisticated. We begin by detailing the basic variant \texttt{HWarp}$^-$, which warps the input image $\VEC{x}$ using a warping matrix $\normalizedA$ into a warped image $\VEC{x}^\mathrm{*}$, which is smaller but still has a high resolution for the error-prone image region around the horizon.
The normalized input image is defined as 
$\mathbf{x} = (\mathbf{x}_{w,h}) = (x_{c,w,h}) \in \mathbb{I}^{C\times W\times H}$,
with $C=3$ color channels, $W$ is the image width, $H$ is the image height, and $\mathbb{I} = [0,1]$.
The warped normalized image is defined as 
$\mathbf{x}^\mathrm{*}= (x^*_{c,w,h^*}) \in \mathbb{I}^{C\times W\times H^*}$,
where $H^*<H$ is the height of the warped image $\VEC{x}^\mathrm{*}$.
Further, we define a raw warping matrix $\unnormalizedA$, which we utilize for the warping and unwarping process, as
\begin{equation}
\label{equ:aunnorm}
\unnormalizedA = (\unnormalizeda_{h,h^*}) \in \{0,1\}^{H \times H^*},
\end{equation}
with $h \in \mathcal{H}=\{1,\dots,H\}$ and $h^* \in \mathcal{H}^*=\{1,\dots,H^*\}$. Each matrix element is:
\begin{equation}
\label{equ:aelem}
\unnormalizeda_{h,h^*} = \begin{cases} 
0, & \text{if } h^* \neq M(h) \\
1, & \text{if } h^* = M(h),
\end{cases}
\end{equation}
where $M(h)$ is a horizon-aligned mapping function. The function $M(h)$ is derived and presented in detail in Supplement \ref{sec:detailsOnHorizonAlignedMappingFunction}, and shown in \autoref{fig:warpingfunction} (a discussion w.r.t.\ the difference of our $M(h)$ to tanh-warping can also be found there). It maps the height index $h$ in the input image $\VEC{x}$ to a height index $h^*$ in the warped image $\VEC{x}^\mathrm{*}$.
Further, using (\ref{equ:aelem}), we define the normalized warping matrix $\normalizedA$ such that all rows in a column sum up to 1, as
\begin{equation}
\label{equ:anorm}
\normalizedA = (\normalizeda_{h,h^*}) \in \mathbb{I}^{H \times H^*} \quad
\text{with} \quad \normalizeda_{h,h^*} =
\frac{\unnormalizeda_{h,h^*}}{
\sum\limits_{h^\prime \in \mathcal{H}} \unnormalizeda_{h^\prime,h^*}
}.
\end{equation}

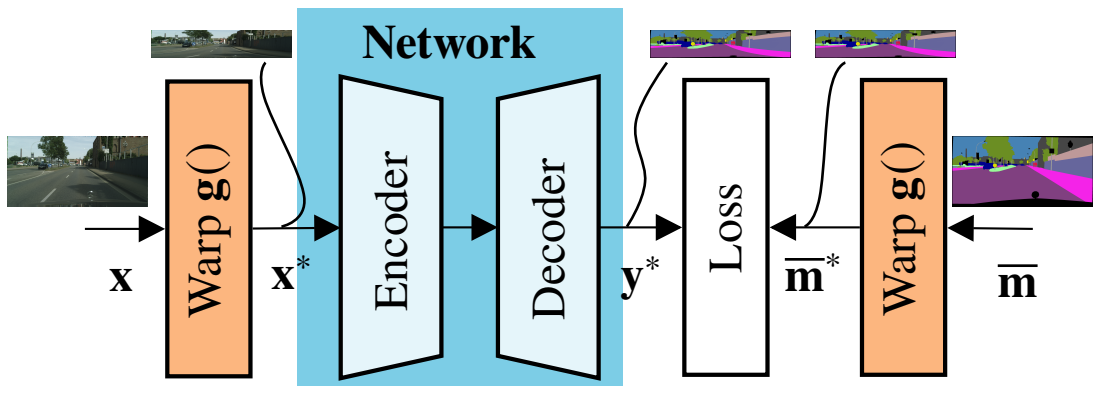
\begin{figure*}[t]
  \centering
  \begin{adjustbox}{max width=\textwidth}
    \subimport{figures/}{inference_setup3.tex}
  \end{adjustbox}
   \caption{\textbf{(a) General inference and (b) fine-tuning setup of our proposed methods}. Width resizing $(W \rightarrow W^*<W)$ before $\mathbf{g}()$ and after $\mathbf{g}^{-1}()$ is not depicted. Warping and unwarping is performed using (\ref{equ:warp}) and (\ref{equ:unwarp}) for \texttt{HWarp}$^-$, respectively, and using (\ref{equ:slicedwarpingstacking}) and (\ref{equ:slicedunwarpingstacking}), respectively, for \texttt{HWarp} and \texttt{HWarp}$^+$. Warping ground truth mask $\overline{\mathbf{m}}$ is performed using (\ref{equ:slicedwarpingstackingmask}).}
    \label{fig:setup}
\end{figure*}

Finally, using (\ref{equ:anorm}), we define the core of our proposed method, the warping function
\begin{equation}
\label{equ:warp}
\mathbf{x}^* = \mathbf{g}(\mathbf{x}) = \mathbf{x}\cdot \normalizedA.
\end{equation}
 An example of function $M(h)$ applied to images in the Cityscapes dataset is shown in \autoref{fig:warped_image2} in Supplement \ref{sec:detailsOnHorizonAlignedMappingFunction}. As shown in Figure \ref{fig:setup} (a), we apply $\mathbf{g}(\cdot)$ to each input image $\mathbf{x}$ \textit{during inference} before computing the segmentation mask, therefore generating a prediction mask $\mathbf{y}^* \in \mathbb{I}^{S\times W\times H^*}$ in warped dimensions, where $S$ is the number of classes. To obtain the full-resolution prediction mask $\mathbf{y} \in \mathbb{I}^{S\times W\times H}$, which is required for calculating the mIoU metric, the mask $\mathbf{y}^*$ needs to be unwarped.
To accomplish this, using (\ref{equ:aunnorm}), an unwarping function 
is defined as (with transpose $()^{\mathsf{T}}$)
\begin{equation}
\label{equ:unwarp}
\mathbf{y} = \mathbf{g}^{-1}(\mathbf{y}^\mathrm{*}) = \mathbf{y}^\mathrm{*}\cdot(\unnormalizedA)^{\mathsf{T}} \in \mathbb{I}^{S\times W\times H}.
\end{equation}
Note that we use the unnormalized warping matrix (\ref{equ:aunnorm}) to unwarp, since all columns in a row have to sum up to 1, which is already satisfied using the definition of the elements $\unnormalizeda_{h,h^*}$ in (\ref{equ:aelem}).

In addition to warping the input image during inference to reduce its \textit{height}, we combine this method with resizing the image width using bilinear interpolation \cite{press2007numerical} to reduce its \textit{width} $W\rightarrow W^*<W$. In the following, we refer to this first proposed method as \texttt{HWarp}$^-$.

\subsection{Sliced Warping Matrix Multiplication: Novel \texttt{HWarp}}
\label{sec:slicedwarpingmatrixmultiplication}
Application of $\mathbf{g}()$ and $\mathbf{g}^{-1}()$ from (\ref{equ:warp}) and (\ref{equ:unwarp}), respectively, introduces a high computational overhead (FLOPs). In most cases, the additional cost of warping and unwarping, using \texttt{HWarp}$^-$, exceeds the FLOPs saved during the network forward pass. For instance, for Cityscapes ($S=19$, $C=3$, $W=2048$, and $H=1024$) with a warped image height of $H^*=512$, the warping operation (\ref{equ:warp}) adds 3 GFLOPs per image, while unwarping by (\ref{equ:unwarp}) requires 20 GFLOPs. To mitigate this computational overhead, we propose two important optimizations to \texttt{HWarp}$^-$ (Section \ref{sec:HWarpMinus}), which then result in our proposed method \texttt{HWarp}.

First, the unwarping step is particularly expensive because it is applied independently to each of the $S=19$ channels of the predicted mask. However, in semantic segmentation, the predicted mask $\mathbf{y} \in \mathbb{I}^{S\times W\times H}$ is typically converted into an index mask $\mathbf{m} = (m_{w,h}) \in \mathcal{S}^{W\times H}$ with $m_{w,h} \in \mathcal{S}$ for evaluation, where $\mathcal{S}=\{1,\dots, S\}$. Performing unwarping directly on $\mathbf{m}^* \in \mathcal{S}^{W\times H^*}$ instead of on $\mathbf{y}^*$ reduces the FLOPs of unwarping by a factor of 19, bringing it down from 20 GFLOPs to only 1 GFLOPs:
\begin{figure}
    \centering
    \resizebox{\linewidth}{!}{
        \subimport{./figures/warpingmatrixA}{matrix_slicing3.tex}
    }
   \caption{\textbf{Visualization of slicing the warping matrix} $\mathbf{G}^\prime$ (\ref{equ:aunnorm}) for $H=64$, $H^*=32$, and $H^\mathrm{horizon}=24$ (indicated by the \textcolor{red}{red} horizontal line). A black dot represents an entry of "1" in $\mathbf{G}^\prime$, while the absence of a dot indicates a "0". (a) Matrix slicing of $\mathbf{G}^\prime$ with $K=4$. The blue rectangles mark the matrix slices $\tilde{\mathbf{G}}^\prime_k$, $k\in\{1,2,3,4\}$. A specific element $g_{h,h^*}$, marked by a \textcolor{red}{red} circle, has a value of "1" but is not included in any of the matrix slices $\tilde{\mathbf{G}}^\prime_k$, which highlights the approximative nature of this slicing approach. (b) Matrix slicing used for unwarping with \texttt{HWarp}. The blue rectangles mark the matrix slices $\tilde{\tilde{\mathbf{G}}}^\prime_k$.}
    \label{fig:warpingvis}
\end{figure}
\begin{equation}
\label{equ:unwarpmask}
\mathbf{m} = \mathbf{m}^*(\mathbf{G}^\prime)^\T.
\end{equation}

\paragraph{Efficiency Considerations:} Second, both matrices $\unnormalizedA$ (\ref{equ:aunnorm}) and $\normalizedA$ (\ref{equ:anorm}) are highly sparse, containing mostly zeros with only a few non-zero values along a pseudo-diagonal. Consequently, matrix multiplications in (\ref{equ:warp}) and (\ref{equ:unwarp}) can be significantly optimized, outlined in the following.

\paragraph{Efficient Warping:} For warping (\ref{equ:warp}), we propose to split the underlying warping matrix $\unnormalizedA \in \{0,1\}^{H \times H^*}$ in (\ref{equ:aunnorm}) \textit{along the first dimension (original height $H$) into} $K$ \textit{equally high but variably wide matrices} $\unnormalizedAk \in \{0,1\}^{\frac{H}{K} \times H^*_k}$, where $k \in \mathcal{K}=\{1,\dots,K\}$ is the matrix slice index. An illustration of this process is shown in Figure \ref{fig:warpingvis} (a). For defining the sliced warping function, each matrix slice needs to be normalized. We refer to the normalized matrix slices as:
\begin{equation}
\label{equ:normalized_warping_matrix_tilde}
\tilde{\normalizedA}_k = (\normalizeda_{k,h,h^*})\in \mathbb{I}^{\frac{H}{K} \times H^*_k},
\end{equation}
Instead of applying the normalized warping matrix $\normalizedA$ to the entire image according to (\ref{equ:warp}), we propose splitting the input image $\VEC{x}$ into $K$ equally high slices of height $\frac{H}{K}$, resulting in $\VEC{x}_k \in \mathbb{I}^{C\times W\times \frac{H}{K}}$.
Each slice is then multiplied with only its corresponding normalized warping matrix $\tilde{\normalizedA}_k$ (\ref{equ:normalized_warping_matrix_tilde}), and the results are concatenated to reconstruct the full warped image $\VEC{x}^{*}$:
\begin{equation}
\label{equ:slicedwarpingstacking}
\left[
\mathbf{x}_1\tilde{\mathbf{G}}_1
\quad \mathbf{x}_2\tilde{\mathbf{G}}_2
\quad \cdots \quad 
\mathbf{x}_K\tilde{\mathbf{G}}_K
\right] 
\approx \mathbf{x}^*.
\end{equation}
Note that this operation is only an approximation of the warping function (\ref{equ:warp}).

\paragraph{Efficient Unwarping:} For unwarping by efficient approximation of (\ref{equ:unwarp}), we apply the same approach but split $\unnormalizedA \in \mathbb{I}^{H \times H^{*}}$ \textit{along the second dimension (warping height $H^*$) into} $K$ \textit{equally wide but variably high matrix slices}, which we refer to as $\tilde{\tilde{\mathbf{G}}}^\prime_k \in \{0,1\}^{H_k \times \frac{H^*}{K}}$. An illustration of this process is shown in Figure \ref{fig:warpingvis} (b). In \texttt{HWarp} for unwarping, we split the warped predicted mask $\mathbf{m}^* \in \mathcal{S}^{W\times H^*}$ into equally high slices of height $\frac{H^*}{K}$, resulting in $\mathbf{m}^*_k \in \mathcal{S}^{W\times \frac{H^*}{K}}$, and multiply each mask slice $\mathbf{m}^*_k$ by its corresponding transposed matrix slice $(\tilde{\tilde{\mathbf{G}}}^\prime_k)^\T$ and obtain after concatenation
\begin{equation}
\label{equ:slicedunwarpingstacking}
\left[
\mathbf{m}_1^*(\tilde{\tilde{\mathbf{G}}}_1^\prime)^\T 
\quad \mathbf{m}_2^*(\tilde{\tilde{\mathbf{G}}}_2^\prime)^\T 
\quad \cdots \quad 
\mathbf{m}_K^*(\tilde{\tilde{\mathbf{G}}}_K^\prime)^\T
\right] 
= \mathbf{m}.
\end{equation}
Since in each row of $\unnormalizedA$ (\ref{equ:aunnorm}), and consequently also in $\tilde{\tilde{\mathbf{G}}}^\prime_k$, there is only one element with value "1", unwarping (\ref{equ:slicedunwarpingstacking}) is not an approximation, but identical to the unwarping function (\ref{equ:unwarpmask}), while using a lot less FLOPs.
Details on matrix slices for warping and unwarping are provided in Supplement \ref{sec:detailsSlicedWarpingMatrixMultiplication}.

These inference optimizations (\ref{equ:unwarpmask}), (\ref{equ:slicedwarpingstacking}), and (\ref{equ:slicedunwarpingstacking}) combined achieve a 98\% \textit{reduction in computational overhead ($K=8$)}. We refer to the application of \texttt{HWarp}$^-$ along with these optimizations as \texttt{HWarp}.
In all our experiments, we use $K=8$, which reduces the FLOPs for warping and unwarping on Cityscapes ($C=3$, $S=19$, $W=2048$, $H=1024$) with a warped image height of $H^*=512$ to only 0.5 GFLOPs per image, which is negligible compared to most semantic segmentation networks. A complexity comparison of \texttt{HWarp}$^-$ and \texttt{HWarp} for $K \in \{1, 4,8, 16,32\}$ is given in Supplement \ref{sec:comparisonHwarp-And_HWarp}.

\subsection{Fine-Tuning on Warped Images: Novel \texorpdfstring{\texttt{HWarp}$^+$}{HWarp+}}
\label{sec:fine-tuning}
While it is possible to apply \texttt{HWarp} without training or fine-tuning on the warped representation, our proposed warping increases the domain gap between the (unwarped) images used during training and the processed (warped) images encountered during inference. This discrepancy leads to a performance drop, particularly for strongly warped images ($H^*\ll H$). To mitigate this, as illustrated in \autoref{fig:setup} (b), we propose fine-tuning semantic segmentation networks on warped images and masks using a fixed predefined warped height $H^*$ during fine-tuning. Directly warping the ground truth mask $\overline{\mathbf{m}}$ to a warped ground truth mask $\overline{\mathbf{m}}^*$ using (\ref{equ:slicedwarpingstacking}) would average class indices across some rows $h$, so we modify the warping to resemble nearest-neighbor interpolation (see Supplement \ref{sec:detailsMaskWarping} for details). We refer to this approach as \texttt{HWarp}$^+$. Warping the masks instead of unwarping the network's logit predictions for loss computation (\autoref{fig:setup} (b)) offers two key advantages. First, it enables seamless integration into existing pre-processing pipelines that incorporate data augmentations, such as random resizing and cropping. Second, this approach inherently assigns greater weight to errors close to the horizon. Specifically, an error at the horizon, where no pixel rows are merged, retains a weight of one. In contrast, taking the example of $H=1024$ and $H^*=512$, up to five rows in the input image $\mathbf{x}$ are merged into a single row in the warped image $\mathbf{x}^*$ at the bottom, effectively reducing the weight of errors in these rows to only $0.2$.


\section{Evaluation Setup}
\label{sec:eval}

\subsection{Datasets}
\label{sec:datasets}
For semantic segmentation, we use the Cityscapes dataset \cite{Cordts2016} for most experiments, with the official training and validation splits denoted as $\mathcal{D}^\mathrm{CS}_\mathrm{train}$ and $\mathcal{D}^\mathrm{CS}_\mathrm{val}$, respectively. We also use the official KITTI validation split $\mathcal{D}^\mathrm{KITTI}_\mathrm{val}$ \cite{Geiger2013}, which follows the same 19-class label format as Cityscapes. Additionally, we utilize the A2D2 dataset \cite{Geyer2020}, which lacks official splits. For validation, we use a subset of 942 samples from subfolder \texttt{0180807\_145028}, denoted as $\mathcal{D}^\mathrm{A2D2}_\mathrm{val}$. Since A2D2 uses a different labeling scheme (e.g., no separation between bicycle and rider), we convert its labels to a Cityscapes-like format with 11 classes: \texttt{road}, \texttt{sidewalk}, \texttt{building}+\texttt{wall}+\texttt{fence}, \texttt{pole}, \texttt{traffic light}, \texttt{traffic sign}, \texttt{vegetation}+\texttt{terrain}, \texttt{sky}, \texttt{person}, \texttt{car}+\texttt{truck}+\texttt{bus}+\texttt{train}+\texttt{motorcycle}, and \texttt{rider}+\texttt{bicycle}. The class mapping is detailed in Supplement \ref{sec:detailsClassMapping}.
For object detection and panoptic segmentation, we use the Cityscapes validation split with the corresponding task labels, denoted as $\mathcal{D}^\mathrm{CSDet}_\mathrm{val}$ and $\mathcal{D}^\mathrm{CSPan}_\mathrm{val}$, respectively.
\subsection{Implementation Details}
\label{sec:Implementation}
For all experiments, we use the \texttt{MMSegmentation} toolbox \cite{mmseg2020}. Since our proposed method, \texttt{HWarp}, is applied solely during inference, no modifications were required to the configuration files provided by the toolbox for standard fine-tuning.
For the optional second fine-tuning on warped images (\texttt{HWarp}$^+$), we use 20\% of the iterations from the initial fine-tuning and set the initial learning rate to 16.7\% of the original value. All fine-tunings are conducted using an \texttt{NVIDIA A100} GPU.

\section{Results and Discussion}
\label{sec:discussion}

\paragraph{Study on warping output aspect ratio:}
In \autoref{fig:aspectratio}, we compare the mIoU on $\mathcal{D}^\mathrm{CS}_\mathrm{val}$ for our proposed \texttt{HWarp} method to baseline bilinear interpolation-based resizing (\texttt{Resize}) \cite{press2007numerical} across various warping output aspect ratios $\frac{W^*}{H^*}$. The study examines five different total pixel counts $H^* \cdot W^*$ per input image, whereby each pixel count is represented by a different color.\footnote{Each utilized image height $H^*$ and width $W^*$ is constrained to multiples of 32 to prevent artifacts from downsampling layers. Consequently, pixel counts for the same color only match up to the second decimal.}
Each data point represents evaluations using the same \texttt{SegFormer-B0} model with identical weights. The full-resolution result is marked with a blue circle. The model was trained on $\mathcal{D}^\mathrm{CS}_\mathrm{train}$ and evaluated on $\mathcal{D}^\mathrm{CS}_\mathrm{val}$.
Without surprise, we observe that higher pixel counts (green, orange) deliver better results than lower ones (purple, yellow). Deviating from the original $\frac{W}{H}=\frac{W^*}{H^*}=2$ (method \texttt{None}), the mIoU drops severely below but only gradually above, supporting the idea that we may aim at $H^*<H$. We note that for each total pixel count (i.e., color), the optimal $\frac{W^*}{H^*}$ of \texttt{Resize} ($\approx 2.0$) and \texttt{HWarp} ($\approx 2.0 ... 2.6$) may differ, with \texttt{HWarp} delivering slightly higher mIoU in all cases. Note that \texttt{HWarp} (orange) can deliver even higher mIoU than baseline \texttt{None} while operating only on 1.57M pixels instead of 2.1M pixels.
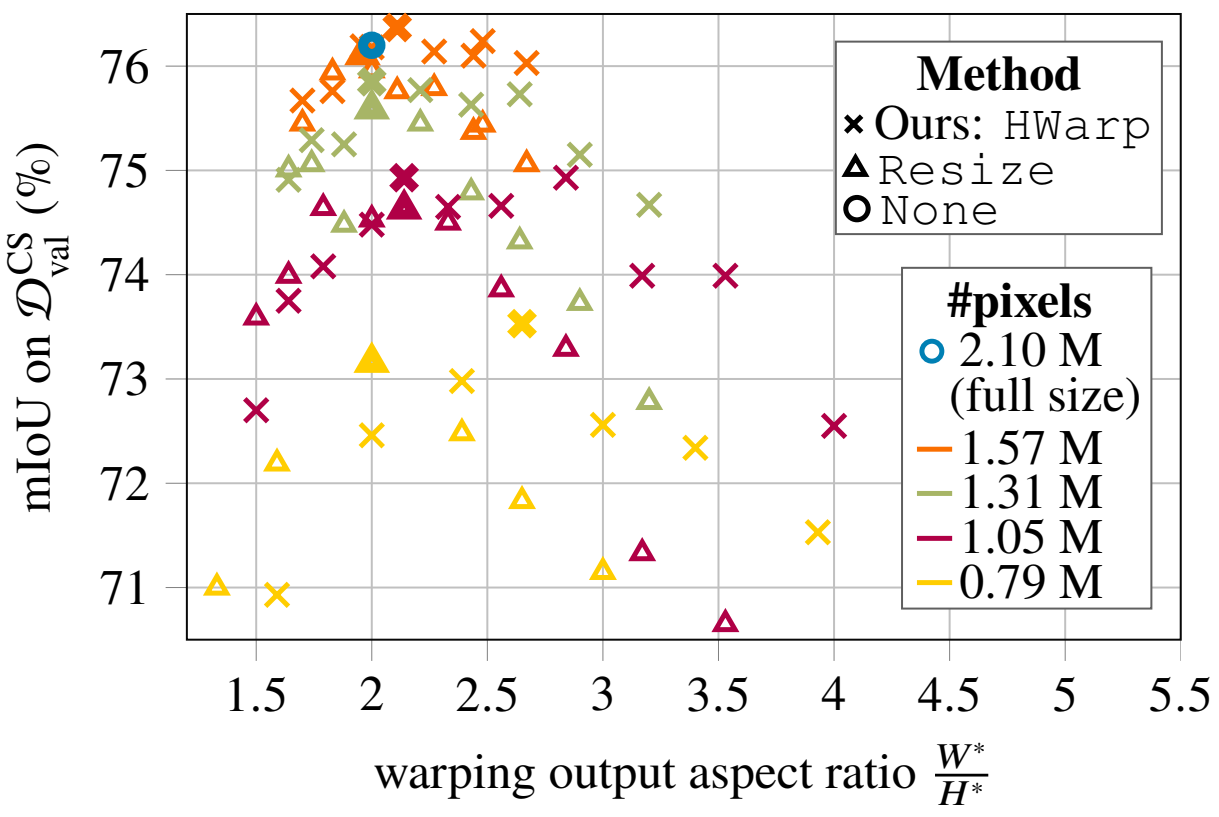
\begin{figure}[t]
\centering

\begin{minipage}[t]{\columnwidth}
\centering
\resizebox{\linewidth}{!}{
\subimport{./figures}{width_vs_height_scaling.tex}
}
\caption{\textbf{Study on warping output aspect ratio} $\frac{W^*}{H^*}$. Colors indicate pixel counts $W^*\cdot H^*$ per input image after reducing the image width and height using the respective method. Each data point represents evaluations using the same \texttt{SegFormer MiT-B0} baseline model with identical weights, whereby the full-resolution result is marked with a blue circle \textcolor{tu5}{\scalebox{1.5}{$\circ$}}. The model was trained on $\mathcal{D}^\mathrm{CS}_\mathrm{train}$ and evaluated on $\mathcal{D}^\mathrm{CS}_\mathrm{val}$.} 
\label{fig:aspectratio}
\end{minipage}

\end{figure}
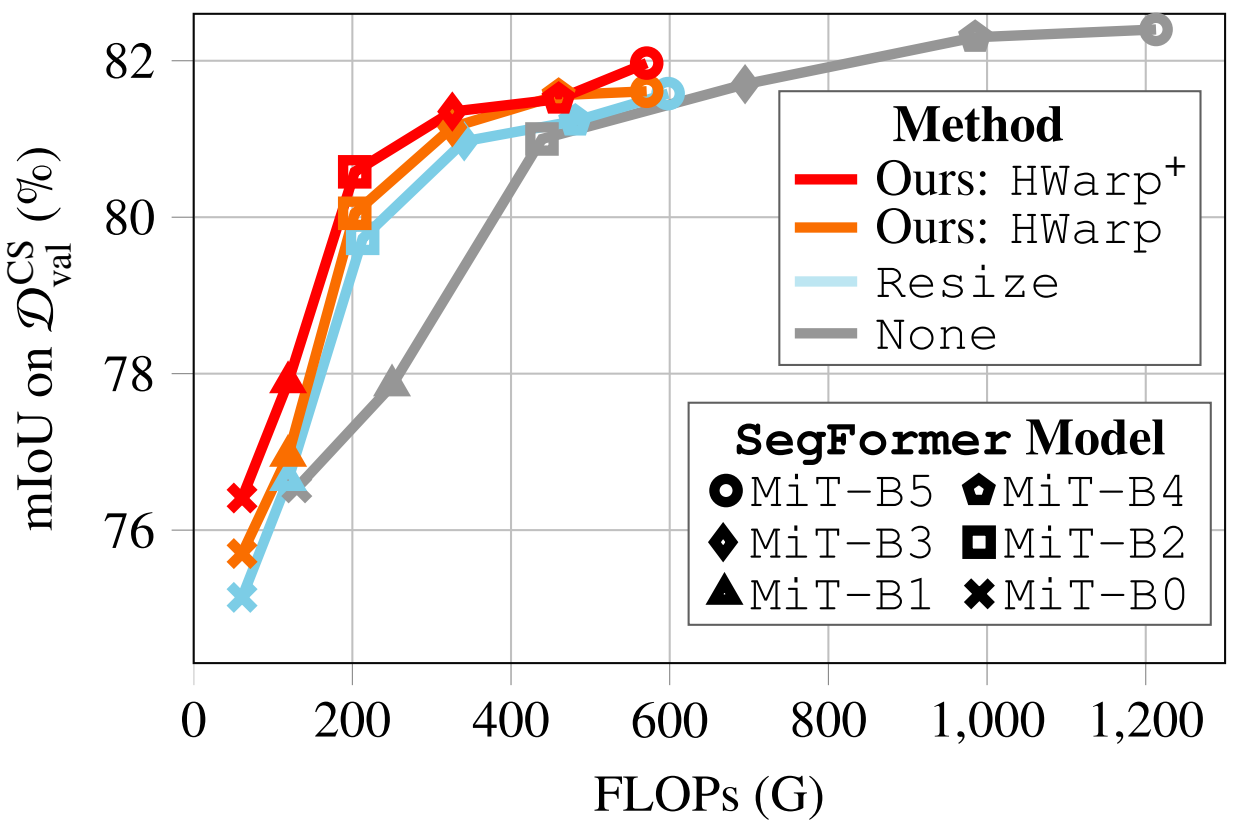
\begin{figure}[t]

\begin{minipage}[t]{\columnwidth}
\centering
\resizebox{\linewidth}{!}{
\subimport{./figures}{comparison_segformer_resize2.tex}
}
\caption{\textbf{Study on various \texttt{SegFormer MiT-Bn} \cite{Xie2021} encoder sizes.} We used a warped image height of $H^* = 768$ and downscaled the width of the image to $W^*=1696$ with bilinear interpolation, leading to a final resolution of $1696 \times 768$. For \texttt{Resize}, the models were tested on images with shape $1664 \times 800$. All models were trained on $\mathcal{D}^\mathrm{CS}_\mathrm{train}$, and evaluated on $\mathcal{D}^\mathrm{CS}_\mathrm{val}$.}
\label{fig:results_cs}
\end{minipage}
\end{figure}



\paragraph{Study of various \texttt{SegFormer} sizes:}
\label{sec:Withouttrain}
In Figure~\ref{fig:results_cs}, we compare \texttt{HWarp} and \texttt{HWarp}$^+$ to standard baseline (\texttt{None}) and to the baseline resizing (\texttt{Resize}). All methods were applied to various sizes of the \texttt{SegFormer MiT-Bn} encoder architecture~\cite{Xie2021}, trained on $\mathcal{D}^\mathrm{CS}_\mathrm{train}$ and evaluated on $\mathcal{D}^\mathrm{CS}_\mathrm{val}$. 
Baseline \texttt{None} sticks to the original image $\VEC{x}$ resolution of $2048 \times 1024$ ($\frac{W}{H}=2.0$). For \texttt{Resize}, the models were trained using the (for Cityscapes commonly used) random resize augmentation and tested on images with size $1664 \times 800$ ($\frac{W}{H}\approx 2.0$). For \texttt{HWarp} and \texttt{HWarp}$^+$ we used $\frac{W^*}{H^*} = \frac{1696}{768}\approx 2.2$. Total pixel counts of \texttt{Resize} ($1664 \times 800 = 1.33\cdot10^6$) and our methods ($1696\times768 = 1.30\cdot10^6$) match roughly. The FLOPs metrics contains all processing steps, except resizing in \texttt{Resize} is not counted.

In Figure~\ref{fig:results_cs}, the six \texttt{SegFormer} encoders deliver the best mIoU performance without any resizing (\texttt{None}, grey curve). The baseline \texttt{Resize} method very much decreases computational complexity, however, paying a clear price in mIoU performance (light blue curve). Our proposed preprocessor \texttt{HWarp} (orange curve) regains some performance without any relevant computational overhead. Compared to \texttt{HWarp}, our top method \texttt{HWarp}$^+$ regains even more mIoU points. \textit{Using \texttt{MiT-B1}, no pruning (\texttt{None}) costs 250 GFLOPs, while our proposed \texttt{HWarp}$^+$  only requires 119 GFLOPs ($-52\% $). Note that the \texttt{HWarp}$^+$ \texttt{MiT-B3} (341 GFLOPs) performs better than the more complex \texttt{MiT-B2} \texttt{None} (439 GFLOPs).} In Supplement \ref{sec:resources}, we document utilized computational resources.

\paragraph{Comparison to structured pruning methods:}

\texttt{HWarp} and \texttt{HWarp}$^+$ can be seen as an input pruning method, as they prune the input image in a way that preserves high prediction quality. In \autoref{tab:pruning}, we compare \texttt{HWarp} and \texttt{HWarp}$^+$ with state-of-the-art structured pruning methods for semantic segmentation. As structured pruning methods all use different networks to report
\begin{table}[t]
  \centering
  \caption{\textbf{Comparison of our proposed \texttt{HWarp} and \texttt{HWarp}$^+$ methods against state-of-the-art structured pruning methods}. Values marked with a ()$^\circ$ are taken from the respective papers. When two references are given, the first corresponds to the method and the second to the source of the reported numbers.
  Three warping output aspect ratios are used for our methods: $\text{(S):}\, \frac{W^*}{H^*}=\frac{1504}{704}$, $\text{(M):}\, \frac{W^*}{H^*}=\frac{1696}{736}$ and $\text{(L):}\, \frac{W^*}{H^*}=\frac{1696}{768}$. Best FLOPs and fps in bold.}
  \resizebox{0.9\linewidth}{!}{
    \input{tables/comparison_with_pruning2.tex}
  }
  \label{tab:pruning}
\end{table}
their results, we tested on a variety of networks and report FLOPs for an input resolution of $2048\times1024$ and fps on an \texttt{NVIDIA A100} GPU. Results for a \texttt{GTX 1080 TI} GPU are given in Supplement \ref{sec:results1080}.
All models were trained on $\mathcal{D}^\mathrm{CS}_\mathrm{train}$, while mIoU is reported as mean and $95$\% confidence interval over three models on $\mathcal{D}^\mathrm{CS}_\mathrm{val}$. 

Compared to the reported structured pruning methods, \texttt{HWarp} and \texttt{HWarp}$^+$ show equal or better mIoU. Compared to no pruning (\texttt{None}), we perform statistically equal or slightly worse. 
For all five models, our approaches require (much) lower FLOPs than no pruning (\texttt{None}) ($37$\% FLOPs reduction for CNNs and up to $71$\% reduction for the \texttt{MiT-B2} transformer). \textit{Importantly, FLOPs can also be reduced by up to 
$29$\% compared to any of the structured pruning baselines.} Note that we consider FLOPs in \textit{italics} being questionable in absolute terms, as our \texttt{None} measurement totally deviates from the \texttt{None}$^\circ$ value.

\textit{Different to FLOPs, \texttt{HWarp} and \texttt{HWarp}$^+$ speed-up fps throughout model types in the range $+21\% ... +56\% $ vs.\ no pruning.}

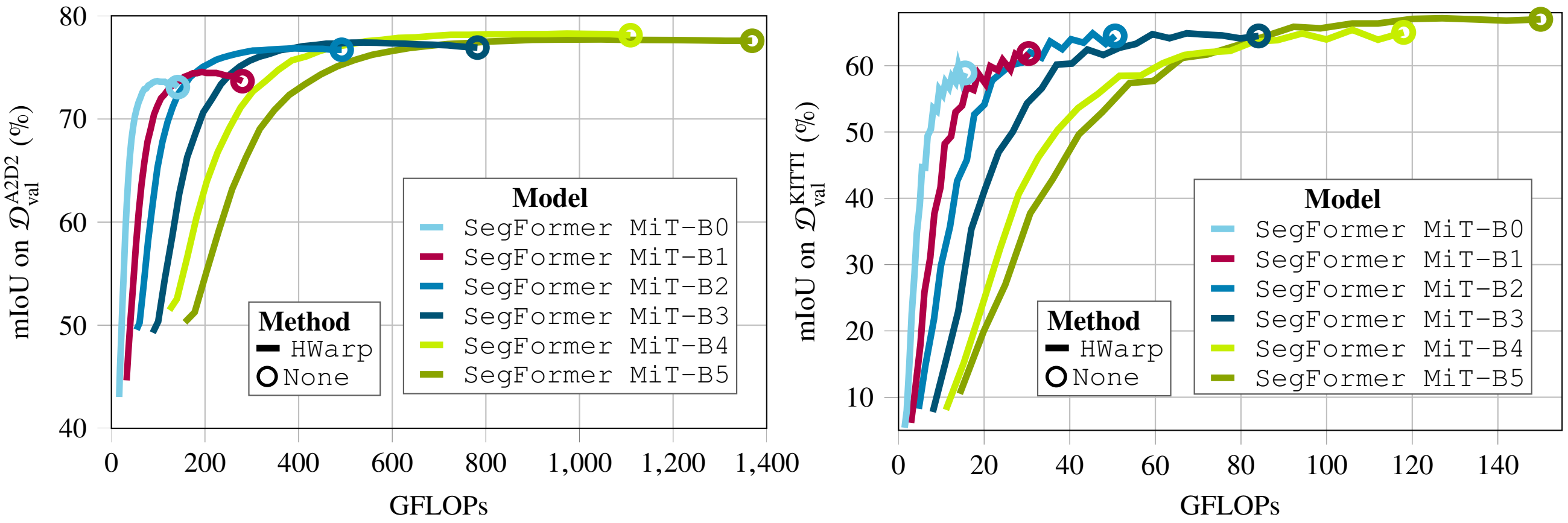
\begin{figure*}[t]
    \centering
    \resizebox{\linewidth}{!}{
    \begin{subfigure}{0.52\textwidth}
        \centering
        \resizebox{1.0\linewidth}{!}{
            \subimport{./figures/datasets}{a2d2.tex}
        }
    \end{subfigure}
    \hspace{-0.67cm}
    \hfill
    \begin{subfigure}{0.50\textwidth}
        \centering
        \resizebox{1.00\linewidth}{!}{
            \subimport{./figures/datasets}{kitti.tex}
        }
    \end{subfigure}}
    \caption{\textbf{Domain generalization semantic segmentation results on A2D2 (left) and KITTI (right) for \texttt{HWarp}} and full resolution images (\texttt{None}) showing FLOPs vs.\ mIoU for differently sized \texttt{SegFormer} models. Models were solely trained on (not warped) images from $\mathcal{D}^\mathrm{CS}_\mathrm{train}$.
    The full resolution results (\texttt{None}) are marked by a \scalebox{1.5}{$\circ$}, while results for \texttt{HWarp} are marked by solid lines and represent different warped image heights $H^*$, starting from the full resolution.}
    \label{fig:datasets}
\end{figure*}

\paragraph{Generalization of various \texttt{SegFormer} sizes to other datasets:}
\label{sec:cross_dataset}
In \autoref{fig:datasets}, we present \texttt{HWarp} semantic segmentation results on A2D2 ($\mathcal{D}^\mathrm{A2D2}_\mathrm{val}$) and on KITTI ($\mathcal{D}^\mathrm{KITTI}_\mathrm{val}$) for models trained on unwarped samples from $\mathcal{D}^\mathrm{CS}_\mathrm{train}$. We report FLOPs vs.\ mIoU for \texttt{SegFormer} models of various sizes, denoted by certain marker colors. 

Starting from the no-pruning baseline (\texttt{None}, \scalebox{1.5}{$\circ$} marker), reducing warped height $H^*$ according to \texttt{HWarp}, we observe quite constant mIoU curves for a while---particularly for the larger \texttt{SegFormer} models. \textit{This confirms the efficacy of our proposed \texttt{HWarp} even under data domain shift.}

\paragraph{Generalization to other tasks:}
\label{sec:cross_task}
In \autoref{fig:object_detection} and
in \autoref{fig:instance_segmentation}, we present results for applying \texttt{HWarp} to two dense prediction tasks on the Cityscapes dataset: object detection and panoptic segmentation.

For object detection in Figure \ref{fig:object_detection}, we start again with the original image size (\texttt{None}, \scalebox{1.5}{$\circ$} marker) and go to the left along the curves by reducing image height $H^*$. Down to $H^*=640$, both models are able to roughly preserve their mAP, resulting in GFLOPs savings of $32\% $ or more: In absolute terms, this is $460 \rightarrow 312$ (\texttt{Mask-RCNN}) and $408 \rightarrow 260$ (\texttt{Faster-RCNN}), all in GFLOPs. \textit{This confirms the applicability of \texttt{HWarp} also for the object detection task.}

For panoptic segmentation in Figure \ref{fig:instance_segmentation}, we start again with \texttt{None} and go to the left along the curves by reducing image height $H^*$. Choosing $H^*=768$, we roughly maintain the no-warping baseline panoptic quality (PQ) \cite{Kirillov2019a}, but \texttt{HWarp} is able to reduce the GFLOPs by about $25$\% for all models. \textit{This confirms the applicability of \texttt{HWarp} also for the panoptic segmentation task.}

\begin{figure}[t]
\centering
\begin{minipage}[t]{0.47\textwidth}
\centering
\resizebox{\linewidth}{!}{
\subimport{./figures/object_detection}{flops_mAP_cityscapes.tex}
}
\caption{\textbf{Object detection results} showing mAP vs.\ FLOPs on $\mathcal{D}^\mathrm{CSDet}_\mathrm{val}$ for \texttt{HWarp} applied to two image detection networks \cite{He2017, Ren2015}. \texttt{HWarp} marker colors show different image heights $H^*$. Models were trained on (not warped) samples from $\mathcal{D}^\mathrm{CSDet}_\mathrm{train}$. Black \scalebox{1.5}{$\circ$} markers indicate the full-resolution ($H=1024$) baseline.}
\label{fig:object_detection}
\end{minipage}
\end{figure}
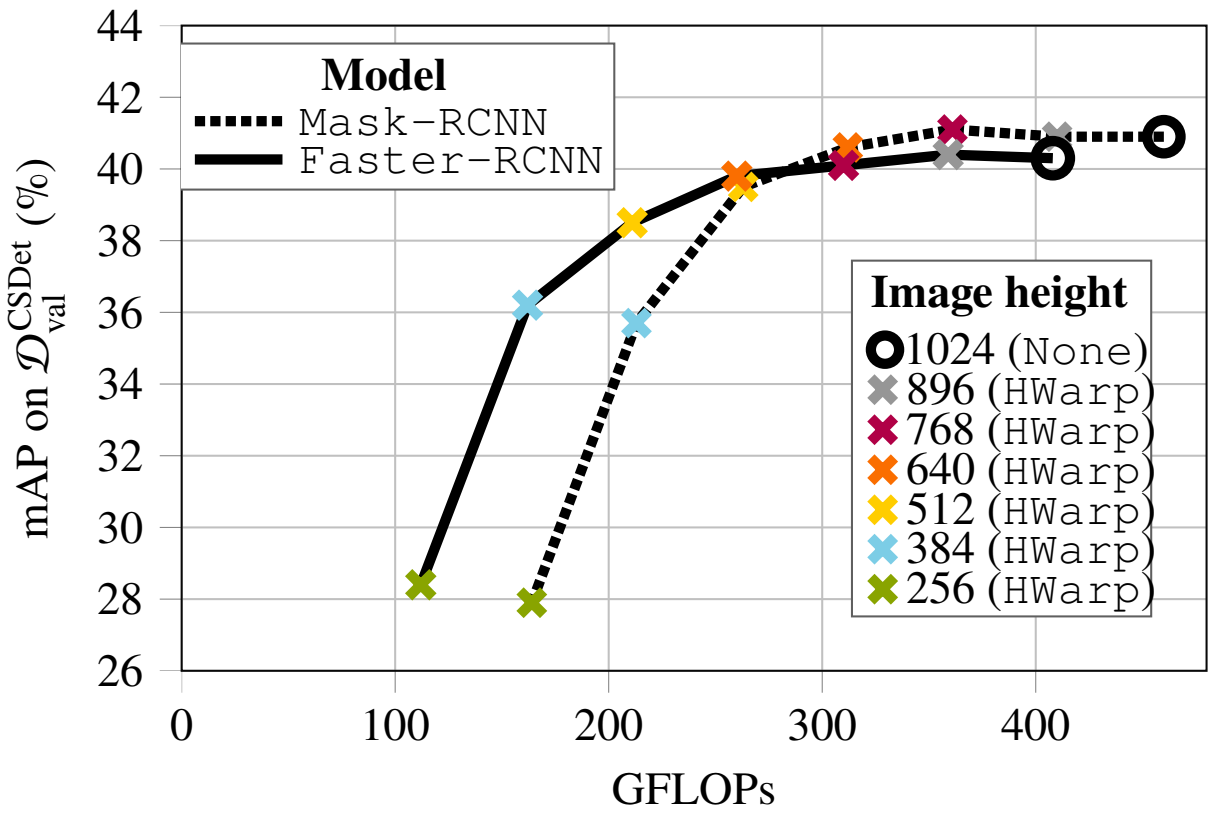
\begin{figure}[t]
\begin{minipage}[t]{\columnwidth}
\centering
\resizebox{\linewidth}{!}{
\subimport{./figures/instance_segmentation}{flops_PQ_cityscapes2.tex}
}
\caption{\textbf{Panoptic segmentation results} showing panoptic quality (PQ) vs.\ FLOPs on $\mathcal{D}^\mathrm{CSPan}_\mathrm{val}$ for \texttt{HWarp} applied to different \texttt{Mask2Former} \cite{Cheng_2022_CVPR} networks. \texttt{HWarp} marker colors show different image heights $H^*$. Models were trained on (not warped) samples from $\mathcal{D}^\mathrm{CSPan}_\mathrm{train}$. Black \scalebox{1.5}{$\circ$} markers indicate the full-resolution ($H=1024$) baseline.}
\label{fig:instance_segmentation}
\end{minipage}
\end{figure}
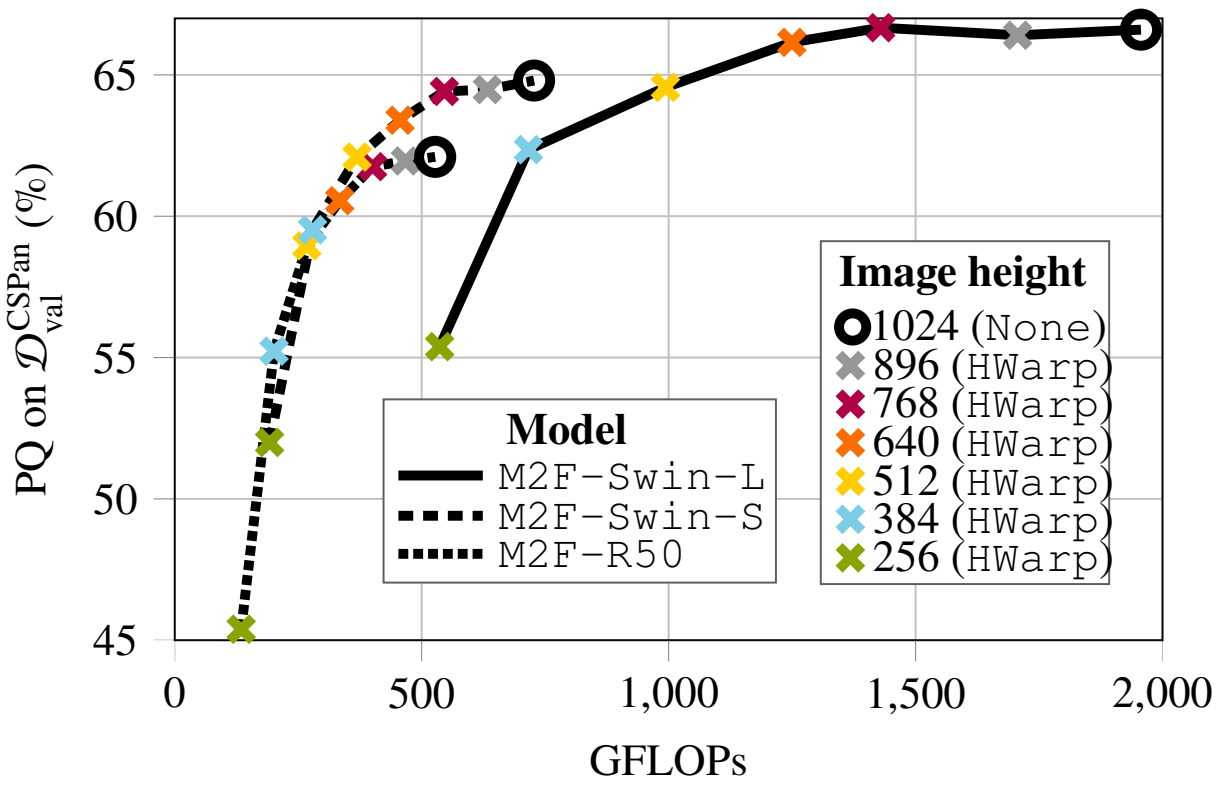

\section{Limitations and Future Work}
\label{sec:Dynamic}
While \texttt{HWarp} and \texttt{HWarp}$^+$ improve efficiency in automotive semantic segmentation, they have limitations. They are designed for outdoor scenes, assume a fixed forward-facing camera, and rely on a flat-ground assumption, which can degrade performance on sloped roads. Future work could mitigate these limitations by dynamically estimating the horizon line or adapting input compression based on scene complexity, e.g., by using prior-frame masks or uncertainty estimates in video segmentation.

\section{Conclusions}
\label{sec:Conclusion}
We proposed \texttt{HWarp}, which improves semantic segmentation efficiency by reducing input resolution in low-error regions while preserving detail near the horizon. Optional fine-tuning (\texttt{HWarp}$^+$) brings a small further improvement. Across network sizes and architectures, the two variants reduce FLOPs by up to $71\%$ and increase fps by up to $56\%$ at similar mIoU. They generalize across CNNs, transformers, and automotive datasets and also speed up panoptic segmentation and object detection.

{\small
\bibliographystyle{ieee_fullname}
\bibliography{egbib}
}

\clearpage

\appendix
\twocolumn[
\begin{center}
    {\Large \bfseries Supplementary Material: Region-of-Interest Warping}\\
    {\Large \bfseries for Efficient Semantic Segmentation of Driving Scenes}
\end{center}
\vspace{1em}
]
\section{Details on the Horizon-Aligned Mapping Function \texorpdfstring{$M(h)$}{M(h)}}
\label{sec:detailsOnHorizonAlignedMappingFunction}
\begin{figure}[h]
  \centering
  \includegraphics[draft=false,width=\linewidth]{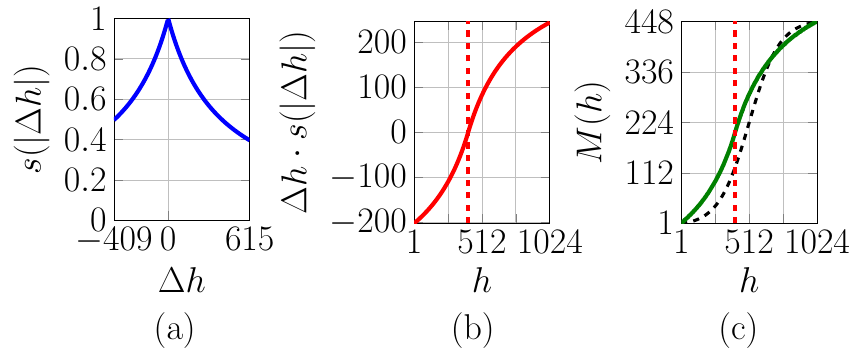}
  \caption{\textbf{Illustration of horizon-aligned mapping} for $H=1024$, $H^*=448$, and $H^\mathrm{horizon} = 409$ ($H^\mathrm{horizon}$ indicated by the vertical \textcolor{black}{red} dotted line). (a) Scaling function $s(|\Delta h|)$ as function of the signed height difference $\Delta h = h-H^\mathrm{horizon}$. (b) Product of this difference and its corresponding scale, $\Delta h \cdot s(|\Delta h|)$. (c) Final mapping function $M(h)$ in green, which is equivalent to (b) but shifted by a constant offset of $- \lfloor (1-H^\mathrm{horizon}) \cdot s(|1-H^\mathrm{horizon}|) \rfloor + 1$ to ensure that at $\Delta h = 1-H^\mathrm{horizon}$ we obtain $M(1) = 1$. The black dotted line refers to tanh-warping \cite{Lin_2019_CVPR} and Supplement \ref{sec:tanhwarp}, (\ref{equ:tanhwarp}).}
  \label{fig:warpingfunction}
\end{figure}
In the following, we will provide further details about the horizon-aligned mapping function $M(h)$ employed in (\ref{equ:aelem}) in Section \ref{sec:HWarpMinus} for the definition of our proposed methods \texttt{HWarp}$^-$, \texttt{HWarp}, and \texttt{HWarp}$^+$.

\paragraph{Horizon-Aligned Mapping Function \texorpdfstring{$M(h)$}{M(h)}:} The mapping function is defined as (illustrated in \autoref{fig:warpingfunction} (c))
\begin{equation}
\label{equ:mappingfunctionM}
\begin{split}
M(h) &= \lfloor \Delta h \cdot s(|\Delta h|)\rfloor \\
     &\quad - \lfloor (1 - H^\mathrm{horizon}) \cdot s(|1 - H^\mathrm{horizon}|)\rfloor + 1 \\
     &\in \{1,\dots,H^*\}
\end{split}
\end{equation}
where $\lfloor \cdot \rfloor$ denotes the floor operation and $\Delta h = h - H^\mathrm{horizon}$ is the (signed) difference of a pixel's height $h$ to the horizon, where $H^\mathrm{horizon} \in \mathcal{H}$ is the estimated height of the horizon in the image, dataset, or application in general.
Function $M(h)$ adjusts the signed difference $\Delta h$ using a scaling function $s(|\Delta h|)$ (Figure \ref{fig:warpingfunction} (a)), defined as
\begin{equation}
\label{equ:scalingfunction}
s(|\Delta h|) = \frac{1}{1 + \gamma\cdot |\Delta h|}
\end{equation}
with $\gamma > 0$ representing a compression factor, which is chosen depending on the warped image's height $H^*$. Accordingly, our proposed method \texttt{HWarp}$^-$ has only one independent hyperparameter $H^*$. In (\ref{equ:gammafromHHstar}), we will show how to obtain $\gamma$ from a given $H^*$, $H$, and $H^\mathrm{horizon}$, the latter two being predefined.
Each term in the mapping function $M(h)$ is visualized in \autoref{fig:warpingfunction}. In \autoref{fig:warpingfunction} (b), the signed difference $\Delta h$ is multiplied by its corresponding scale factor $s(|\Delta h|)$ to compute the warped height. To ensure that the mapping satisfies $M(h=1) = 1$, we apply a vertical shift to the function by subtracting the constant term $\lfloor (1-H^\mathrm{horizon})\cdot s(|1-H^\mathrm{horizon}|)\rfloor - 1$ in (\ref{equ:mappingfunctionM}).

This yields the final definition of $M(h)$, shown in \autoref{fig:warpingfunction} (c). At the end of this section we provide further details about the concept of the chosen scaling function. A visualization of the warping matrix $\mathbf{G}^\prime$ (\ref{equ:aunnorm}) obtained by using the mapping function $M(h)$ (\ref{equ:mappingfunctionM}) is shown in Figure \ref{fig:warpingvis} as black dotted line.

An example of the mapping function $M(h)$ applied to three images is shown in \autoref{fig:warped_image2}. In the (a) upper images are the original input images $\mathbf{x} \in \mathbb{I}^{3\times2048\times1024}$, while the (b) lower images show the vertically warped images $\mathbf{x}^* \in \mathbb{I}^{3\times2048\times384}$. Despite the strong reduction in vertical resolution, most details, especially around the horizon, are preserved. Note that during inference with \texttt{HWarp}$^-$, we additionally resize the width of $\mathbf{x}^*$ before calculating the segmentation mask. Width resizing is not shown in \autoref{fig:warped_image2}.

\paragraph{Calculating the Scaling Factor:} Our proposed method \texttt{HWarp}$^-$ has only one independent hyperparameter $H^*$. The scaling factor $\gamma$ used in (\ref{equ:scalingfunction}) can be obtained from a given $H^*$, $H$, and $H^\mathrm{horizon}$ by solving (\ref{equ:mappingfunctionM}) for input $h=H$, which by definition results in
\begin{equation}
\label{equ:gammaequation}
H^* = M(H)
\end{equation}
for $\gamma$, which yields:
\begin{equation}
\label{equ:gammafromHHstar}
    \gamma = \frac{-2  (H^{\mathrm{horizon}})^2  H + H  z + 2  H^\mathrm{horizon}  H  u - H  u  v}{2  (H^\mathrm{horizon}  u  v - (H^{\mathrm{horizon}})^2  v)}
\end{equation}
with
\begin{equation}
\begin{aligned}
z
&= \Bigl( 4 (H^\mathrm{horizon})^4 - 8 (H^\mathrm{horizon})^3 u + 4 (H^\mathrm{horizon})^2 u^2 \\
&\qquad {} + 4 (H^\mathrm{horizon})^2 v^2 - 4 H^\mathrm{horizon} u v^2 + u^2 v^2 \Bigr)^{1/2}
\end{aligned}
\end{equation}
and parameters
\begin{equation}
    u = H-1, \quad v = H^*-1.
\end{equation}

\begin{figure}[t]
\begin{center}
\resizebox{0.9\columnwidth}{!}{
\subimport{./figures/pinhole_camera_model}{pinhole_model.tex}}
\end{center}
   \caption{\textbf{Pinhole camera model} showing (a) the distance between the horizon to pixel indices below the horizon $|H^\mathrm{horizon}-h|$, and (b) the distance $d^\mathrm{ground}$ on the ground associated with that pixel at height $h$.}
    \label{fig:pinhole_model}
\end{figure}
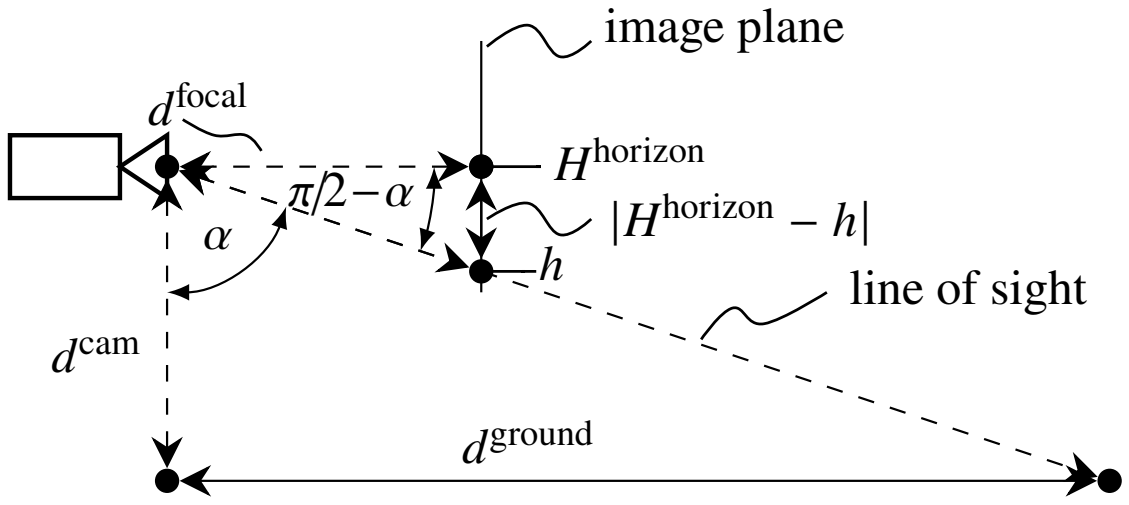

\paragraph{Geometric Derivation of the Scaling Function:} In the following, we will give further insights into and the actual idea behind the chosen scaling function $s(|\Delta h|)$ (\ref{equ:scalingfunction}). The selection for the chosen scaling function is based on the relation between the distance of a pixel at height $h$ to the horizon, $|H^\mathrm{horizon} -h|$, and the distance $d^\mathrm{ground}$ from the camera to the associated point on the ground. Consider the pinhole camera model shown in \autoref{fig:pinhole_model}. Using trigonometric functions, we can calculate the distance $d^\mathrm{ground}$ of a point on the ground to the camera using the vertical pixel position in the image $h$, assuming that the camera's view axis is parallel to the ground.
\begin{figure*}[t]
  \begin{center}
\resizebox{\linewidth}{!}{
\subimport{./figures}{warped_image3.tex}}
\end{center}
  \caption{\textbf{Examples from the Cityscapes training split ($\mathcal{D}^\mathrm{CS}_\mathrm{train}$) warped with \texttt{HWarp}$^-$}. (a) Original image $\mathbf{x}$ and (b) corresponding warped image $\mathbf{x}^*$ compressed to a height $H^* = 384$ pixels.}
    \label{fig:warped_image2}
\end{figure*}
The triangle that is spanned between the image plane and the camera fulfills
\begin{equation}
\label{equ:triangleA}
\tan (\frac{\pi}{2}-\alpha) = \frac{1}{\tan \alpha} = \frac{|H^\mathrm{horizon} - h|}{d^\mathrm{focal}},
\end{equation}
while the second triangle spanned between the ground and the camera holds
\begin{equation}
\label{equ:triangleB}
\tan (\alpha) = \frac{d^\mathrm{ground}}{d^\mathrm{cam}},
\end{equation}
where $d^\mathrm{focal}$ is the focal length \cite{Hartley_Zisserman_2004} of the camera, $d^\mathrm{cam}$ is the fixed height the camera is mounted at, and $d^\mathrm{ground}$ is the distance on the ground from the camera to some arbitrary point on the ground that appears in image row $h$, we want to obtain the distance for.
Using (\ref{equ:triangleA}) and (\ref{equ:triangleB}), we obtain the relation
\begin{equation}
|H^\mathrm{horizon} - h| = d^\mathrm{focal}\cdot d^\mathrm{cam}\cdot\frac{1}{d^\mathrm{ground}},
\end{equation}
which shows an inverse proportionality between the distance of a pixel to the horizon $|H^\mathrm{horizon} - h|$ and the distance of the associated point on the ground $d^\mathrm{ground}$ for this pixel. Simplifying, we apply this model also to pixels not showing objects on the ground and assume: \textit{The further below a pixel is from the horizon, the closer its associated object is in the real world.}

Therefore, we chose for the design of our scaling function $s(|\Delta h|)$ (\ref{equ:scalingfunction}) also an inverse proportionality and apply additionally the compression factor $\gamma$ to control the warped image height. To avoid division by zero and a denominator $< 1$ in (\ref{equ:scalingfunction}), leading to an enlargement instead of the desired shrinking effect, we added 1 to the denominator.

In \autoref{fig:warpingfunction} (c), we also visualize an alternative tanh-based warping function, inspired by Lin \etal~\cite{Lin_2019_CVPR}, shown as a black dotted line. This function is formally defined in Supplement~\ref{sec:tanhwarp}, (\ref{equ:tanhwarp}). 
We prefer our proposed mapping function $M(h)$ over tanh-warping for two crucial reasons: (a) tanh-warping maintains a nearly constant slope of 1 over a broad region centered around the image center $h = \frac{H}{2} = 512$, resulting in significantly flatter mappings at both the top and bottom image rows when compared to $M(h)$. This behavior does not align with the shape of the vertical error distribution observed in \autoref{fig:error_dist}, right side. (b) Secondly, also inspired by the spatial error distribution \autoref{fig:error_dist}, right, $M(h)$ is centered at the horizon $h=H^\mathrm{horizon}=409$, while tanh according to \cite{Lin_2019_CVPR} is centered simply at $h=\frac{H}{2}=512$. A detailed comparison between the tanh-warp function and our proposed $M(h)$, along with supporting empirical results, is provided in Supplement~\ref{sec:tanhwarp}, showing that $M(h)$ is superior to tanh for semantic segmentation in automotive applications.

\section{Details on Sliced Warping Matrix Multiplication}
\label{sec:detailsSlicedWarpingMatrixMultiplication}
In Section \ref{sec:slicedwarpingmatrixmultiplication}, we presented the computational optimizations for efficient warping employed in our proposed method \texttt{HWarp}. In the following, we provide details on how to obtain the matrix slices for warping used in (\ref{equ:slicedwarpingstacking}) and for unwarping used in (\ref{equ:slicedunwarpingstacking}).

\paragraph{Warping:} For warping (\ref{equ:warp}), we propose to split the underlying warping matrix $\unnormalizedA \in \{0,1\}^{H \times H^*}$ in (\ref{equ:aunnorm}) \textit{along the first dimension into} $K$ \textit{equally high but variably wide matrices} $\unnormalizedAk \in \{0,1\}^{\frac{H}{K} \times H^*_k}$. Each matrix slice $\unnormalizedAk$ (\ref{equ:normalized_warping_matrix_tilde}), $k \in \mathcal{K} = \{1,2,\dots,K\}$, is defined as
\begin{equation}
\label{equ:warping_matrix_slices}
\unnormalizedAk = (\tilde{g}^\prime_{k,h,h^*}) \quad \text{with} \quad h \in \mathcal{H}_K, \quad h^* \in \mathcal{H}^*_k,
\end{equation}
where $\mathcal{H}_K=\{1,\dots,\frac{H}{K}\}$ and $\mathcal{H}^*_k = \{1,\dots, (\phi(k) - \phi(k-1)) \}$. The function $\phi(k)$ determines where to cut the warping matrix $\unnormalizedA$ along the second dimension for slice index $k$. This is where the first element "1" appears in row $h=\frac{H}{K} k$ of the full warping matrix $\unnormalizedA$:
\begin{equation}
\label{equ:phi_function}
\phi(k) =
\begin{cases}
0, & k = 0, \\
\min \{ h^* \mid \unnormalizeda_{\frac{H}{K} k, h^*} = 1 \lor h^*=H^*\}, & k > 0.
\end{cases}
\end{equation}
The elements in $\unnormalizedAk$ are derived from the full matrix $\unnormalizedA$ as
\begin{equation}
\label{equ:warping_matrix_elements}
\tilde{g}^\prime_{k,h,h^*} = \unnormalizeda_{h + \frac{H}{K} (k-1), h^* + \phi(k-1)}.
\end{equation}
Using these matrix slices $\unnormalizedAk$ (\ref{equ:warping_matrix_slices}), we then normalize each slice element-wise by
\begin{equation}
\label{equ:normalized_elements}
g_{k,h,h^*} = \frac{\tilde{g}^\prime_{k,h,h^*}}{\sum_{j \in \mathcal{H}_K} \tilde{g}^\prime_{k,j,h^*}}
\end{equation}
and obtain
\begin{equation}
\label{equ:normalized_warping_matrix}
\tilde{\normalizedA}_k = (\normalizeda_{k,h,h^*})\in \mathbb{I}^{\frac{H}{K} \times H^*_k}.
\end{equation}
These normalized matrix slices are then employed for the sliced warping (\ref{equ:slicedwarpingstacking}) in Section \ref{sec:slicedwarpingmatrixmultiplication}.

\paragraph{Unwarping:} For unwarping, we apply the same approach but split $\unnormalizedA \in \mathbb{I}^{H \times H^{*}}$ \textit{along the second dimension into} $K$ \textit{equally wide but variably high matrix slices of shape} $H_k \times \frac{H^*}{K}$.

Each matrix slice for unwarping $\tilde{\tilde{\mathbf{G}}}^\prime_k $ (\ref{equ:slicedunwarpingstacking}) is defined as
\begin{equation}
\label{equ:unwarping_matrix_slices}
\tilde{\tilde{\mathbf{G}}}^\prime_k = (\tilde{\tilde{g}}^\prime_{k,h,h^*}) \quad \text{with} \quad h \in \mathcal{H}_k, \quad h^* \in \mathcal{H}^*_K,
\end{equation}
where $\mathcal{H}_k = \{1,\dots, (\phi^*(k) - \phi^*(k-1)) \}$ and $\mathcal{H}^*_K=\{1,\dots,\frac{H^*}{K}\}$. The function $\phi^*(k)$ determines where to cut the warping matrix $\unnormalizedA$ along the first dimension for slice index $k$. This is where the first element "1" appears in column $h^*=\frac{H^*}{K} k$ of the full warping matrix $\unnormalizedA$:
\begin{equation}
\label{equ:phi_star_function}
\phi^*(k) =
\begin{cases}
0, & k = 0, \\
\min \{ h \mid \unnormalizeda_{h,\frac{H^*}{K} k} = 1 \lor h=H\}, & k > 0.
\end{cases}
\end{equation}
The elements in $\tilde{\tilde{\mathbf{G}}}^\prime_k $ used for unwarping in (\ref{equ:slicedunwarpingstacking}) are derived from the full matrix $\unnormalizedA$ as
\begin{equation}
\label{equ:unwarping_matrix_elements}
\tilde{\tilde{g}}^\prime_{k,h,h^*} = \unnormalizeda_{h + \phi^*(k-1) , h^* + \frac{H^*}{K} (k-1)}.
\end{equation}

\section{Comparison of \texorpdfstring{\texttt{HWarp}$^-$}{HWarp-} and \texttt{HWarp}}
\label{sec:comparisonHwarp-And_HWarp}
In this section, we provide further experimental results on the efficiency improvements explained in Section \ref{sec:method} for \texttt{HWarp}. In \autoref{tab:Hwarp-_vs_HWarp}, we compare \texttt{HWarp}$^-$ and \texttt{HWarp} with $K \in \{1,4,8,16,32\}$ and provide FLOPs and fps on an \texttt{NVIDIA A100} GPU and on a \texttt{GTX 1080 TI} for two warped image heights $H^*=992$ and $H^*=512$. We also provide results using two existing image-warping frameworks, namely \texttt{OpenCV} \cite{opencv_library} and \texttt{Kornia} \cite{eriba2019kornia}.
\begin{table*}[t]
\captionsetup{skip=1em}
  \centering
  \caption{\textbf{Comparison of our proposed \texttt{HWarp}$^-$ method against our proposed \texttt{HWarp} method and the two baselines, \texttt{OpenCV} \cite{opencv_library} and \texttt{Kornia} \cite{eriba2019kornia}}. FLOPs are measured with an input resolution of $2048\times1024$ and a warped image resolution of $2032\times992$ ($H^*=992$) and $1168\times512$ ($H^*=512$). mIoU is measured with a \texttt{SegFormer MiT-B0} trained on $\mathcal{D}^\mathrm{CS}_\mathrm{train}$ and evaluated on $\mathcal{D}^\mathrm{CS}_\mathrm{val}$. Fps and FLOPs measures refer to frames per second and computational complexity of warping (\ref{equ:slicedwarpingstacking}) and un-warping (\ref{equ:slicedunwarpingstacking}), (\ref{equ:slicedwarpingstackingmask}) only, network runtime and FLOPs are not considered. Fps were averaged over 1000 runs after 1000 warm-up runs. Best values in bold, second best underlined.
  }
  \resizebox{0.6\linewidth}{!}{
    \input{tables/comparison_Hwarp-_and_HWarp.tex}
  }
  \label{tab:Hwarp-_vs_HWarp}
\end{table*}

We observe that \texttt{HWarp}$^-$ incurs by far the highest number of FLOPs across both warping heights. For \texttt{HWarp}, the FLOPs decrease as the number of slices $K$ increases, showing the effectiveness of \texttt{HWarp} with its sliced warping strategy (see Section \ref{sec:slicedwarpingmatrixmultiplication}). Interestingly, the frames per second (fps) on an \texttt{NVIDIA A100} GPU peak at $K=4$ and $K=8$ for both resolutions. A similar trend is observed on a \texttt{GTX 1080 TI} GPU, where fps peak at $K=8$.
This behavior can be attributed to the fact that, although slicing significantly reduces the number of FLOPs required for (un-)warping, the slicing operation itself introduces additional memory-related operations such as data moves, which are generally known to be 10 to 100 times slower than arithmetic FLOPs. Once the FLOPs are reduced to below a certain threshold, where the GPU can fully parallelize the (un-)warping process, increasing the number of slices no longer increases fps. Instead, it adds further memory-related overhead without any fps benefit.
Compared to the existing frameworks \texttt{OpenCV} \cite{opencv_library} and \texttt{Kornia} \cite{eriba2019kornia}, our proposed \texttt{HWarp} achieves higher fps on both the \texttt{GTX 1080 TI} and the \texttt{NVIDIA A100} GPU, while also yielding slightly higher mIoU and only marginally higher FLOPs.

\textit{Importantly, the mIoU performance remains unchanged across all settings, indicating that the approximations employed in the proposed slicing operation has no impact on segmentation accuracy.}

\section{Details on Warping of Ground Truth Mask \texorpdfstring{$\overline{\mathbf{m}}$}{m-bar}}
\label{sec:detailsMaskWarping}
To warp the ground-truth mask $\overline{\mathbf{m}}$ for fine-tuning in \texttt{HWarp}$^+$ (cf.\ Section \ref{sec:fine-tuning}), a modification to (\ref{equ:slicedwarpingstacking}) is required.
The normalization in (\ref{equ:normalized_warping_matrix_tilde}) and warping in (\ref{equ:slicedwarpingstacking}) implicitly average pixel values, which is unsuitable for 
class indices in $\overline{\mathbf{m}}$. Instead, we apply a nearest-neighbor-like scheme. Specifically, for each set of 
rows $\mathcal{H}^\mathrm{mask}_{k,h^*} = \{h \in \mathcal{H}_K \mid g^\prime_{k,h,h^*} = 1\}$ that would be averaged, we 
select only the center row 
$h^\mathrm{mask}_{k,h^*} = \lfloor \frac{1}{|\mathcal{H}^\mathrm{mask}_{k,h^*}|}\sum\limits_{h \in \mathcal{H}^\mathrm{mask}_{k,h^*}}h\rfloor$. 
This yields the sliced warping matrices for masks

\begin{equation}
\label{equ:hcenter}
\begin{aligned}
\tilde{\mathbf{G}}_{k}^{\mathrm{mask}} &= (\tilde{g}_{k,h,h^*}^{\mathrm{mask}}) \in \{0,1\}^{\frac{H}{K} \times H^*_k} \quad \text{where} \\ \quad \tilde{g}_{k,h,h^*}^{\mathrm{mask}} &= \begin{cases} 
0, & \text{if } h \neq h^\mathrm{mask}_{k,h^*} \\
1, & \text{if } h = h^\mathrm{mask}_{k,h^*}, \quad k \in \mathcal{K}.
\end{cases}
\end{aligned}
\end{equation}

We split $\overline{\mathbf{m}}$ into $K$ equally high slices $\overline{\mathbf{m}}_k \in \mathcal{S}^{W \times \frac{H}{K}}$,
and define the final warped ground-truth mask $\overline{\mathbf{m}}^* \in \mathcal{S}^{W \times H^*}$ as the following concatenation:

\begin{equation}
\label{equ:slicedwarpingstackingmask}
\left[
\overline{\mathbf{m}}_1\tilde{\mathbf{G}}_{1}^{\mathrm{mask}}
\quad \overline{\mathbf{m}}_2\tilde{\mathbf{G}}_{2}^{\mathrm{mask}}
\quad \cdots \quad 
\overline{\mathbf{m}}_K\tilde{\mathbf{G}}_{K}^{\mathrm{mask}}
\right] 
= \overline{\mathbf{m}}^*.
\end{equation}

This operation is depicted on the very right in \autoref{fig:setup} (b).

\section{Details on Class Mapping for A2D2}
\label{sec:detailsClassMapping}
In this section, we provide additional details on the class mapping used in Section~\ref{sec:discussion}, \autoref{fig:datasets} (left). The A2D2 dataset \cite{Geyer2020} is used exclusively in a domain generalization setting, where networks are trained on $\mathcal{D}^\mathrm{CS}_\mathrm{train}$ and evaluated on $\mathcal{D}^\mathrm{A2D2}_\mathrm{val}$.
Since the A2D2 dataset employs a different labeling scheme, we convert its labels to a Cityscapes-like format comprising only 11 classes. Despite this, the networks are trained to predict the full 19-class Cityscapes label set. To reconcile this mismatch, we apply a class-merging post-processing step before computing the mIoU metric. The detailed class mapping used for this conversion is provided in Table~\ref{table:a2d2mapping}.

\begin{table*}[t]
\captionsetup{skip=1em}
\caption{Utilized class mapping of A2D2 classes to a Cityscapes-like format, with 11 classes.}
\captionsetup{skip=1em}
\centering
\begin{tabular}{ll}
\textbf{A2D2 classes} & \textbf{Cityscapes classes} \\
\hline
\texttt{bicycle 1}, \texttt{bicycle 2}, \texttt{bicycle 3}, \texttt{bicycle 4} & \texttt{rider}+\texttt{bicycle} \\
\midrule
\texttt{pedestrian 1}, \texttt{pedestrian 2}, \texttt{pedestrian 3} & \texttt{person} \\
\midrule
\texttt{truck 1}, \texttt{truck 2}, \texttt{truck 3}, \texttt{small vehicles 1},& \texttt{car}+\texttt{truck}+\texttt{bus}+\\ \texttt{small vehicles 2}, \texttt{small vehicles 3}, \texttt{utility vehicle 1},& \texttt{train}+\texttt{motorcycle}\\ \texttt{utility vehicle 2}, \texttt{tractor}, \texttt{car 1}, \texttt{car 2}, \texttt{car 3}, \texttt{car 4} \\
\midrule
\texttt{traffic signal 1}, \texttt{traffic signal 2}, \texttt{traffic signal 3},& \texttt{traffic light}\\ \texttt{signal corpus}\\
\midrule
\texttt{traffic sign 1}, \texttt{traffic sign 2}, \texttt{traffic sign 3},& \texttt{traffic sign}\\ \texttt{electronic traffic}\\
\midrule
\texttt{speed bumper}, \texttt{curbstone}, \texttt{solid line}, \texttt{zebra crossing},& \texttt{road}\\
\texttt{drivable cobbleston}, \texttt{dashed line}, \texttt{rd normal street} \\
\midrule
\texttt{poles} & \texttt{pole} \\
\midrule
\texttt{parking area}, \texttt{nature object} & \texttt{vegetation}+\texttt{terrain} \\
\midrule
\texttt{sidewalk} & \texttt{sidewalk} \\
\midrule
\texttt{sky} & \texttt{sky} \\
\midrule
\texttt{sidebars}, \texttt{road blocks}, \texttt{buildings} & \texttt{building}+\texttt{wall}+\texttt{fence} \\
\midrule
\texttt{irrelevant signs}, \texttt{non-drivable street},& Ignore\\
\texttt{obstacles / trash}, \texttt{rd restricted area}, \texttt{animals},\\
\texttt{grid structure}, \texttt{slow drive area}, \texttt{ego car}, \texttt{rain dirt}, \\
\texttt{painted driv.\ instr.},\texttt{traffic guide obj.}, \texttt{blurred area}\\
\end{tabular}
\label{table:a2d2mapping}
\end{table*}

\section{Inference Speed on \texttt{GTX 1080 TI} GPU}
\label{sec:results1080}
In this section we provide further results on our comparison to structured pruning methods in Section~\ref{sec:discussion}, \autoref{tab:pruning}.
In \autoref{tab:pruning_1080}, we compare \texttt{HWarp} and \texttt{HWarp}$^+$ with state-of-the-art structured pruning methods for semantic segmentation. \autoref{tab:pruning_1080} is an extension of \autoref{tab:pruning} showing additional results on a \texttt{GTX 1080 TI} GPU. As the structured pruning methods all use different networks to report their results, we tested our proposed methods on a variety of networks and report FLOPs for an input resolution of $2048\times1024$, fps on an \texttt{NVIDIA A100} GPU and on a \texttt{GTX 1080 TI} GPU, and report mIoU on $\mathcal{D}^\mathrm{CS}_\mathrm{val}$. All models were trained on $\mathcal{D}^\mathrm{CS}_\mathrm{train}$.

In \autoref{tab:pruning_1080}, we observe that the fps on a \texttt{GTX 1080 TI} GPU exhibit even higher fps speed-ups compared to those on an \texttt{NVIDIA A100} GPU. Both of our proposed methods, \texttt{HWarp} and \texttt{HWarp}$^+$, consistently improve fps on the \texttt{GTX 1080 TI} across all model types, achieving speed-ups in the range of $\times1.40 ... \times2.38$ vs.\ no pruning (\texttt{None}).

\begin{table}[t]
  \centering
  \caption{
  \textbf{Comparison of our proposed \texttt{HWarp} and \texttt{HWarp}$^+$ methods against state-of-the-art structured pruning methods}. This table is an extension of \autoref{tab:pruning} and shows additional fps results on a \texttt{GTX 1080 TI} GPU. Values marked with a ()$^\circ$ are taken from the respective papers. When two references are given, the first corresponds to the method and the second to the source of the reported numbers.
  Three warping output aspect ratios are used for our methods: $\text{(S):}\, \frac{W^*}{H^*}=\frac{1504}{704}$, $\text{(M):}\, \frac{W^*}{H^*}=\frac{1696}{736}$ and $\text{(L):}\, \frac{W^*}{H^*}=\frac{1696}{768}$. Best FLOPs and fps in bold.}
  \resizebox{1\linewidth}{!}{
    \input{tables/comparison_with_pruning_1080.tex}
  }
  \label{tab:pruning_1080}
\end{table}

\section{Licenses for Existing Assets}
\label{sec:licences}
This section presents details on licenses for existing assets utilized in this paper.
We employed four publicly available different assets, namely the Cityscapes dataset \cite{Cordts2016}, the A2D2 dataset \cite{Geyer2020}, the KITTI dataset \cite{Geiger2013} and the \texttt{MMSegmentation} toolbox \cite{mmseg2020}.

The Cityscapes dataset \cite{Cordts2016} is made available for non-commercial use under a custom research license by Daimler AG, MPI Informatics, and TU Darmstadt.
The KITTI \cite{Geiger2013} dataset is provided under the \texttt{CC BY-NC-SA 3.0} license. The A2D2 dataset \cite{Geyer2020} by is released under the \texttt{CC BY-ND 4.0} license.

The utilized framework \texttt{MMSegmentation}, we build upon, is an open-source library for semantic segmentation released under the \texttt{Apache License 2.0}.

\section{Utilized Computational Resources}
\label{sec:resources}
All fine-tuning experiments were conducted on a single \texttt{NVIDIA A100} GPU. Training the baseline models (\texttt{None}) required no more than $24$ hours for the largest configurations (\texttt{SegFormer MiT-B4} and \texttt{SegFormer MiT-B5}). In contrast, the proposed secondary fine-tuning necessary for \texttt{HWarp}$^+$ took at most 8 hours.

For the ablation study on \texttt{HWarp} shown in \autoref{fig:aspectratio}, no additional training was necessary; only inference was performed, which required at most $5$ minutes per inference run on the entire Cityscapes validation split $\mathcal{D}^\mathrm{CS}_\mathrm{val}$. For Figures \ref{fig:datasets}, \ref{fig:object_detection}, and \ref{fig:instance_segmentation}, the inference on the entire corresponding dataset also required at most $5$ minutes per reported data point. For the results reported in \autoref{tab:pruning_1080}, inference was conducted on a \texttt{GTX 1080 TI} GPU, taking no more than $6$ minutes.


\section{Comparison of Our Mapping Function \texorpdfstring{$M(h)$}{M(h)} and Tanh-Warping}
\label{sec:tanhwarp}
In this section, we compare our proposed mapping function (\ref{equ:mappingfunctionM}) with the tanh-warping approach introduced by Lin et al.~\cite{Lin_2019_CVPR}, and present experimental results using both functions.

Adapting the tanh-warping method—originally developed for face parsing—to semantic segmentation is non-trivial. Lin et al.~\cite{Lin_2019_CVPR} first identify a face rectangle that fully encloses the face, and define a source coordinate system in which the center of this rectangle becomes the origin, while the rectangle’s borders are mapped to 1 and -1. Subsequently, tanh-warping is applied using this source coordinate system. Due to the approximately linear behavior of the tanh function in the range $[-1, 1]$, regions inside the face rectangle are only minimally warped, whereas regions outside the rectangle experience increasingly strong warping.

To apply tanh-warping to semantic segmentation, we must likewise define an appropriate source coordinate system. Following Lin et~al.~\cite{Lin_2019_CVPR}, we place the origin, its height denoted as $H^\mathrm{tanh}$, at the center of the rectangle, here $h=H^\mathrm{tanh}=\frac{H}{2}$, and define a hyperparameter $d^\mathrm{tanh}$ that determines the vertical distance from the horizon to where pixels are mapped to 1 (above) and -1 (below). This hyperparameter $d^\mathrm{tanh}$ effectively controls the height of the warped image $H^*$. The coordinate transformation is defined as $f(h) = \frac{h - H^\mathrm{tanh}}{d^\mathrm{tanh}}$ with $H^\mathrm{tanh} = \frac{H}{2}$, which maps pixel heights $h \in \mathcal{H}$ from the original image to the source coordinate system. The inverse transformation is given by $f^{-1}(h) = h \cdot d^\mathrm{tanh} + H^\mathrm{tanh}$. Thus, the tanh-warping function for semantic segmentation could be defined as

\begin{align}
\label{equ:tanhwarp}
    \operatorname{tanh\text{-}warp}(h) \notag
    &= h^*\\
    &= f^{-1}\!\left(\tanh(f(h))\right)
    - f^{-1}\!\left(\tanh(f(1))\right) + 1 .
\end{align}

which is depicted in \autoref{fig:warpingfunction} (c) as a black dotted line. The corresponding warping matrix generated using $\text{tanh-warp}(h)$ (\ref{equ:tanhwarp}) is shown in \autoref{fig:tanhmatrix}. As illustrated in \autoref{fig:tanhmatrix}, $\text{tanh-warp}(h)$ exhibits an approximately linear slope of 1 in the range $8 \le h \le 24$, corresponding to roughly $50\%$ of the entire image. In the remaining $50\%$, the slope deviates significantly from 1. For example, the lowest $13\%$ of the image rows in the unwarped image are compressed into a single row in the warped image according to (\ref{equ:tanhwarp}), illustrating that $\text{tanh-warp}(h)$ is unsuitable for semantic segmentation in safety-critical automotive environment perception, as close-by objects or persons in the lower image part might be overlooked.

\begin{figure}[t]
\begin{center}
\resizebox{0.5\columnwidth}{!}{
\subimport{./figures/warpingmatrixA}{matrix_slicing_tanh.tex}}
\end{center}
   \caption{\textbf{Warping matrix for tanh-warping} (\ref{equ:tanhwarp}) for $H=64$, $H^*=32$, and $H^\mathrm{tanh}=32$ (indicated by the \textcolor{red}{red} horizontal line)}
    \label{fig:tanhmatrix}
\end{figure}
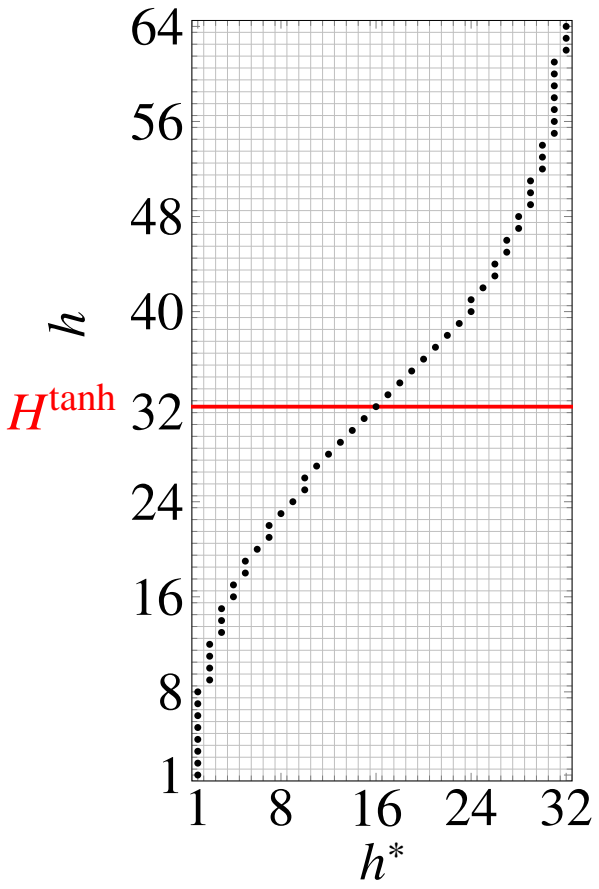
\begin{table}[t]
\captionsetup{skip=1em}
  \centering
  \caption{\textbf{Comparison of our proposed mapping function $M(h)$ used in \texttt{HWarp} against tanh-warping}. mIoU is measured with a \texttt{SegFormer MiT-B0} trained on $\mathcal{D}^\mathrm{CS}_\mathrm{train}$ and evaluated on $\mathcal{D}^\mathrm{CS}_\mathrm{val}$. \texttt{tanh-warp} refers to (\ref{equ:tanhwarp}), with $H^\mathrm{tanh}=\frac{H}{2}$, following Lin et~al.~\cite{Lin_2019_CVPR}. \texttt{tanh-warp}, horizon aligned refers to (\ref{equ:tanhwarp}), with $H^\mathrm{tanh}=H^\mathrm{horizon}$ and \texttt{HWarp} refers to our proposed method (see Section \ref{sec:slicedwarpingmatrixmultiplication}). Best mIoU in bold, second best underlined.}
  \resizebox{1\linewidth}{!}{
    \input{tables/tanhWarp.tex}
  }
  \label{tab:tanhwarp}
\end{table}
To further support our argument of $M(h)$ being superior to tanh-warping, we provide empirical results comparing $M(h)$ and $\text{tanh-warp}(h)$ in Table \ref{tab:tanhwarp}.
We observe that using $\text{tanh-warp}(h)$ (\ref{equ:tanhwarp}) with the origin set to $H^\mathrm{tanh} = \frac{H}{2}$ results in the lowest mIoU scores. When shifting the origin to our proposed image row position ($H^\mathrm{tanh} = H^\mathrm{horizon}$), the mIoU improves by $0.5\%$ absolute. Applying our proposed mapping function $M(h)$ (\ref{equ:mappingfunctionM}) further increases the mIoU, yielding an additional absolute improvement of $0.4\%$.
\end{document}

%% file: preamble.tex
\usepackage{amsmath}
\usepackage{amssymb}
\usepackage{booktabs}
\usepackage{import}
\usepackage{times}
\usepackage{epsfig}
\usepackage{amsmath}
\usepackage{amssymb}
\usepackage{booktabs}
\usepackage{float}
\usepackage{xr}
\usepackage[subpreambles=true]{standalone}

\DeclareFontFamily{OMS}{ntxtt}{}
\DeclareFontShape{OMS}{ntxtt}{m}{n}{<-> ssub * cmsy/m/n}{}

%% file: mathmacros.tex
\ifdefined\mathmarcosdefown
    
\else

\newcommand{\mathmarcosdefown}{}

\newcommand{\VEC}[1]{\mathbf{#1}}          

\newcommand{\putindex}[3]{\vtop{\hbox{\hspace{#3} $#1$}
            \hbox{\raise 6mm \hbox{$\scriptscriptstyle #2$}}}}

\newcommand{\gradx}[0]{\vtop{\hbox{\rm grad}
            \hbox{\raise 2.5mm \hbox{\rm \hspace{2mm} \footnotesize x}}}}

\newcommand{\grady}[0]{\vtop{\hbox{\rm grad}
            \hbox{\raise 2.5mm \hbox{\rm \hspace{2mm} \footnotesize y}}}}

\newcommand{\grad}[1]{\vtop{\hbox{\rm grad}
            \hbox{\raise 2.5mm \hbox{#1}}}}

\ifdefined\N
    
\else

\newcommand{\N}{\mathbb{N}}

\fi

\ifdefined\MW
\else
\newcommand{\MW}[1]{\eta_{#1}}                
\fi

\newcommand{\stz}{\rule{0mm}{2.3ex}}

\newcommand{\btb}{     \begin{tabbing}             }
\newcommand{\bte}{     \end{tabbing}               }

\newcommand{\T}[0]{\mathsf{T}}
\newcommand{\normalizedA}[0]{\mathbf{G}}
\newcommand{\normalizeda}[0]{g}
\newcommand{\unnormalizedA}[0]{\mathbf{G}^\prime}
\newcommand{\unnormalizedAk}[0]{\tilde{\mathbf{G}}^\prime_k}
\newcommand{\unnormalizeda}[0]{g^\prime}

\newcommand{\remHyp}[1]{\NoHyper#1\endNoHyper}

\fi

%% file: tu_bs_colors.tex
\definecolor{tu0}{rgb}{0.7451, 0.1176, 0.2353}

\definecolor{tu1}{rgb}{1.0000, 0.8039, 0.0000}
\definecolor{tu11}{rgb}{1.0000, 0.8627, 0.3020}
\definecolor{tu12}{rgb}{1.0000, 0.9020, 0.4980}
\definecolor{tu13}{rgb}{1.0000, 0.9412, 0.6980}
\definecolor{tu14}{rgb}{1.0000, 0.9608, 0.8000}

\definecolor{tu2}{rgb}{0.9804, 0.4314, 0.0000}
\definecolor{tu21}{rgb}{0.9882, 0.6039, 0.3020}
\definecolor{tu22}{rgb}{0.9882, 0.7137, 0.4980}
\definecolor{tu23}{rgb}{0.9922, 0.8275, 0.6980}
\definecolor{tu24}{rgb}{0.9961, 0.8863, 0.8000}

\definecolor{tu3}{rgb}{0.6902, 0.0000, 0.2745}
\definecolor{tu31}{rgb}{0.7529, 0.2000, 0.4196}
\definecolor{tu32}{rgb}{0.8431, 0.4980, 0.6353}
\definecolor{tu33}{rgb}{0.9216, 0.7490, 0.8196}
\definecolor{tu34}{rgb}{0.9529, 0.8510, 0.8902}

\definecolor{tu4}{rgb}{0.4863, 0.8039, 0.9020}
\definecolor{tu41}{rgb}{0.6431, 0.8627, 0.9333}
\definecolor{tu42}{rgb}{0.7412, 0.9020, 0.9490}
\definecolor{tu43}{rgb}{0.8431, 0.9412, 0.9686}
\definecolor{tu44}{rgb}{0.8980, 0.9608, 0.9804}

\definecolor{tu5}{rgb}{0.0000, 0.5020, 0.7059}
\definecolor{tu51}{rgb}{0.3020, 0.6510, 0.7961}
\definecolor{tu52}{rgb}{0.5490, 0.7765, 0.8667}
\definecolor{tu53}{rgb}{0.7490, 0.8745, 0.9255}
\definecolor{tu54}{rgb}{0.8510, 0.9255, 0.9569}

\definecolor{tu6}{rgb}{0.0000, 0.3255, 0.4549}
\definecolor{tu61}{rgb}{0.2510, 0.4941, 0.5922}
\definecolor{tu62}{rgb}{0.5490, 0.6941, 0.7529}
\definecolor{tu63}{rgb}{0.7490, 0.8314, 0.8627}
\definecolor{tu64}{rgb}{0.8510, 0.8980, 0.9176}

\definecolor{tu7}{rgb}{0.0314, 0.0314, 0.0314}
\definecolor{tu71}{rgb}{0.3725, 0.3725, 0.3725}
\definecolor{tu72}{rgb}{0.5882, 0.5882, 0.5882}
\definecolor{tu73}{rgb}{0.7529, 0.7529, 0.7529}
\definecolor{tu74}{rgb}{0.8667, 0.8667, 0.8667}

\definecolor{tu8}{rgb}{0.7765, 0.9333, 0.0000}
\definecolor{tu81}{rgb}{0.8431, 0.9529, 0.3020}
\definecolor{tu82}{rgb}{0.8863, 0.9647, 0.4980}
\definecolor{tu83}{rgb}{0.9333, 0.9804, 0.6980}
\definecolor{tu84}{rgb}{0.9569, 0.9882, 0.8000}

\definecolor{tu9}{rgb}{0.5373, 0.6431, 0.0000}
\definecolor{tu91}{rgb}{0.6784, 0.7490, 0.3020}
\definecolor{tu92}{rgb}{0.7686, 0.8196, 0.4980}
\definecolor{tu93}{rgb}{0.8588, 0.8941, 0.6980}
\definecolor{tu94}{rgb}{0.9059, 0.9294, 0.8000}

\definecolor{tu10}{rgb}{0.0000, 0.4431, 0.3373}
\definecolor{tu101}{rgb}{0.3020, 0.6118, 0.5373}
\definecolor{tu102}{rgb}{0.5490, 0.7490, 0.7020}
\definecolor{tu103}{rgb}{0.7490, 0.8588, 0.8353}
\definecolor{tu104}{rgb}{0.8549, 0.9176, 0.9059}

\definecolor{tu110}{rgb}{0.8000, 0.0000, 0.6000}
\definecolor{tu111}{rgb}{0.8706, 0.3490, 0.7412}
\definecolor{tu112}{rgb}{0.9216, 0.6000, 0.8392}
\definecolor{tu113}{rgb}{0.9608, 0.8000, 0.9216}
\definecolor{tu114}{rgb}{0.9804, 0.8980, 0.9608}

\definecolor{tu120}{rgb}{0.4627, 0.0000, 0.4627}
\definecolor{tu121}{rgb}{0.5961, 0.2510, 0.5961}
\definecolor{tu122}{rgb}{0.7294, 0.4980, 0.7294}
\definecolor{tu123}{rgb}{0.8392, 0.6980, 0.8392}
\definecolor{tu124}{rgb}{0.9216, 0.8510, 0.9216}

\definecolor{tu130}{rgb}{0.4627, 0.0000, 0.3294}
\definecolor{tu131}{rgb}{0.6118, 0.3020, 0.5333}
\definecolor{tu132}{rgb}{0.7569, 0.5490, 0.6980}
\definecolor{tu133}{rgb}{0.8667, 0.7490, 0.8314}
\definecolor{tu134}{rgb}{0.9216, 0.8510, 0.9020}

\definecolor{GreenLight}{cmyk}{0.4,0.0,1.0,0.0}
\definecolor{Green}{cmyk}{0.45,0.0,1.0,0.4}
\definecolor{GreenDark}{cmyk}{0.94,0.0,0.59,0.64}

%% file: figures/fehlerverteilung/fehlerverteilung.tex
\hspace{-0.550cm}
\begin{tabular}{ll}
\hspace{1.60cm}
\begin{tikzpicture}
\begin{axis}[
       xtick={0,512,...,2048},
       grid=major,
       label style={font=\fontsize{16}{18}\selectfont},
        title style={font=\fontsize{16}{18}\selectfont},
        tick label style={font=\fontsize{14}{16}\selectfont},
       xlabel={image pixel column \scalebox{1.0}[1.0]{$w$}},
        ylabel=\shortstack{error rate},
        scaled ticks=false,
        xmin=0, xmax=2048,
        ymin=-4000, 
        ytick={0, 20480,40960,61440,81920},
        yticklabels={$0$,$4$,$8$,$12$,$16$},
        yticklabel pos=right,
        y axis line style={anchor=origin},
        width=\columnwidth *0.6, height=0.3\columnwidth,
        scale only axis,
    ]
        \addplot[line width=2pt] table [col sep=comma, x=Index, y=columns] {figures/fehlerverteilung/output.csv};

\end{axis}
\end{tikzpicture}
&
\multirow{2}{*}{
\raisebox{-5.35cm}[0pt][0pt]{
\hspace{-0.7cm}
\begin{tikzpicture}
\begin{axis}[
       ytick={0,128,...,1024},
       grid=major,
       label style={font=\fontsize{16}{18}\selectfont},
        title style={font=\fontsize{16}{18}\selectfont},
        tick label style={font=\fontsize{14}{16}\selectfont},
        ymin=0, ymax=1024,
        width=\columnwidth *0.3, height=0.5\columnwidth,
        scale only axis,
        ylabel={image pixel row $h$},
        xlabel=\shortstack{error rate},
        xtick={0, 102400,204800,307200},
        ytick={0, 256,...,1024},
        xmin=0, xmax=320000,
        xticklabel pos=top,
        x axis line style={anchor=origin},
        xticklabels={$0$,$10$,$20$,$30$},
        scaled ticks=false,
        ylabel style={
            yshift=-3mm 
        },
    ]
        \addplot[line width=2pt] table [col sep=comma, x=rows, y expr=1024-\thisrow{Index}] {figures/fehlerverteilung/output.csv};

\end{axis}
\end{tikzpicture}
}}
\\
\hspace{0.0cm}
\begin{tikzpicture}
\begin{axis}[
    colormap name=viridis,
    label style={font=\fontsize{16}{18}\selectfont},
        title style={font=\fontsize{16}{18}\selectfont},
        tick label style={font=\fontsize{14}{16}\selectfont},
    xlabel=\shortstack{image pixel column $\textstyle w$\\ \quad \textcolor{white}{$\mathcal{D}^\mathrm{CS}_\mathrm{val}$}},
    ylabel={image pixel row $h$},
    colorbar,
    filter discard warning=false, 
    unbounded coords=discard,       
    ymin=0, ymax=1024, 
    xmin=0, xmax=2048, 
    point meta min=0, 
    point meta max=255, 
    ytick={0,256,...,1024},
    xtick={0,512,...,2048},
    colorbar style={
        ytick={0, 50,...,250},
        yticklabels={$0$,$10$,$20$,$30$,$40$,$50$},
        ylabel={}, 
        ylabel near ticks, 
        ylabel style={
            yshift=15mm 
        },
        title style={font=\fontsize{16}{18}\selectfont},
        title style={at={(-2.0,1.05)}},
        title={error rate},
        xshift=-7.0mm,
        yticklabel style={/pgf/number format/fixed} 
    },
    ylabel style={
        yshift=-3mm 
    },
    clip=false,
    width=\columnwidth *0.6, 
    height=0.5\columnwidth, 
    scale only axis,
]
    \addplot graphics [
            xmin=0, xmax=2048, 
            ymin=0, ymax=1024 
        ] {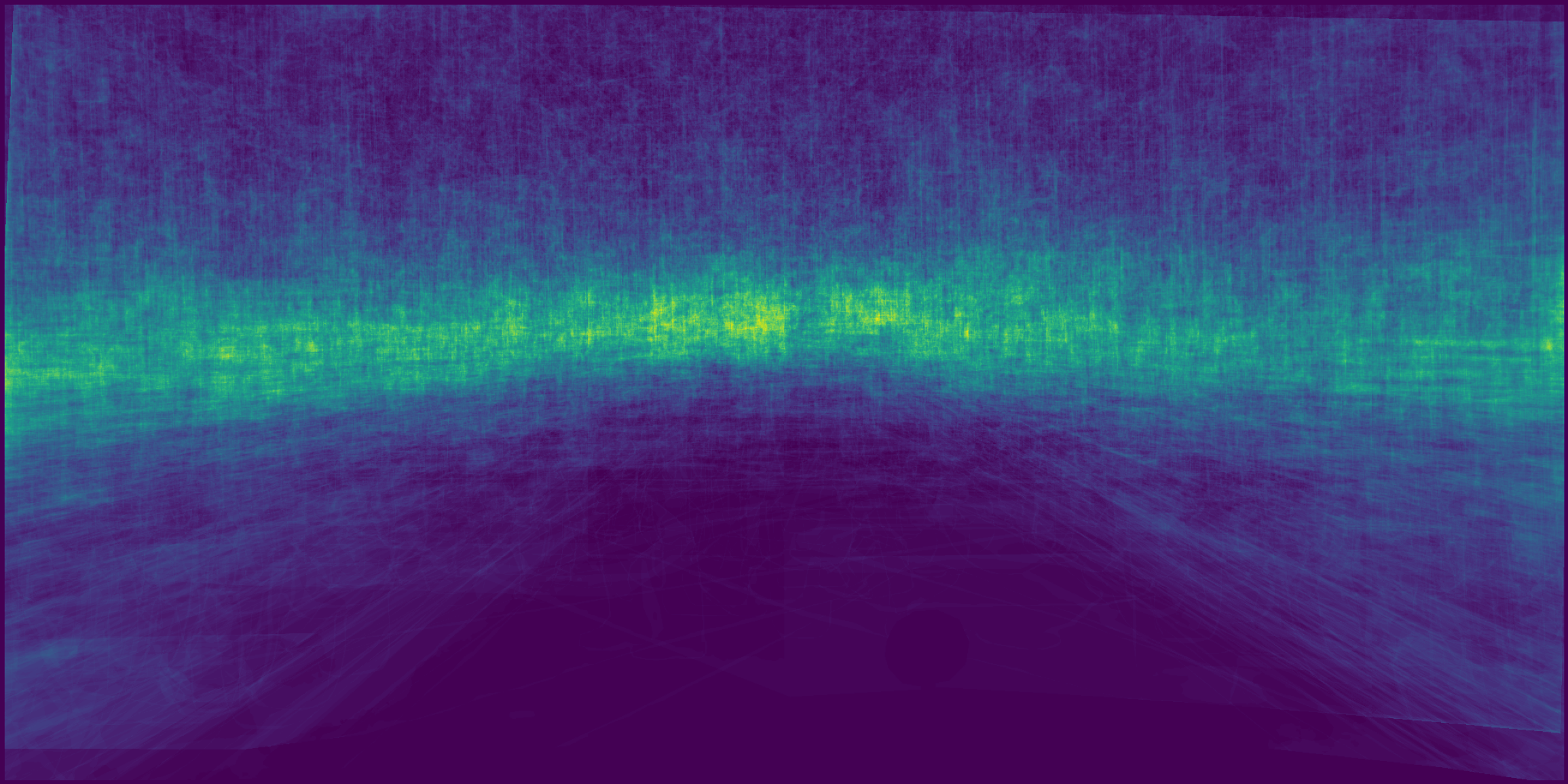}; 

\end{axis}
\end{tikzpicture}
\vspace{-1.60cm}
\end{tabular}
\hspace{-0.50cm}

%% file: figures/inference_setup3.tex
\begin{tikzpicture}[every node/.style={font=\fontsize{9}{10}\selectfont}]

\coordinate (start) at (1.53,4.7) {} {} {} {} {} {} {} {} {} {} {} {} {} {} {} {} {} {};
\node [fill=tu4, shape=rectangle, minimum width=2.15cm, minimum height=2.5cm, align=center] (BACK) at (3.895,4.915) {};
\node [rotate=0, align=center] (f1dim) at (3.9,5.93) {\textbf{Network}};

\node [inner sep=0, draw=black, thick, fill=tu22, shape=rectangle, minimum width=0.55cm, minimum height=1.95cm, align=center] (Warp) at (2.23,4.7) {\rotatebox{90}{\parbox[c]{1.8cm}{\centering \hspace*{0.0mm}Warp $\mathbf{g}()$}}};
\node [inner sep=0, draw=black, thick, fill=tu24, shape=rectangle, minimum width=0.95cm, minimum height=1.95cm, align=center] (UnWarp) at (5.84,4.7) {\rotatebox{90}{\parbox[c]{1.6cm}{\centering \hspace*{0.0mm}UnWarp\\ $\mathbf{g}^{-1}()$}}};

\node[align=center,trapezium, rotate=-90,trapezium angle=77.5, draw, inner ysep=6pt,inner xsep=2pt, outer sep=0pt, minimum height=2mm, minimum width=2.0cm, thick,fill=tu44] (enc) at (3.4,4.7) {\rotatebox{180}{\parbox[c]{1.5cm}{\centering \hspace*{-0.5mm}Encoder}}};
\node[align=center,trapezium, rotate=90,trapezium angle=77.5, draw, inner ysep=6pt,inner xsep=2pt, outer sep=0pt, minimum height=2mm, minimum width=2.0cm, thick,fill=tu44] (dec) at (4.5,4.7) {\rotatebox{0}{\parbox[c]{1.5cm}{\centering \hspace*{-1.5mm}Decoder}}};
\coordinate (end) at (7.925,4.7) {} {} {} {} {} {} {} {} {} {} {} {} {} {} {} {} {} {} {} {} {};
\node [inner sep=0, draw=black, thick, fill=white, shape=rectangle, minimum width=0.55cm, minimum height=1.95cm, align=center] (mIoU) at (7.09,4.7) {\rotatebox{90}{\parbox[c]{1.6cm}{\centering \hspace*{0.0mm}mIoU}}};

\node[anchor=south west, inner sep=0, minimum width=1.024cm, minimum height=0.192cm] (imageA3) at (1.79,5.82) {
            \includegraphics[width=0.053\textwidth]{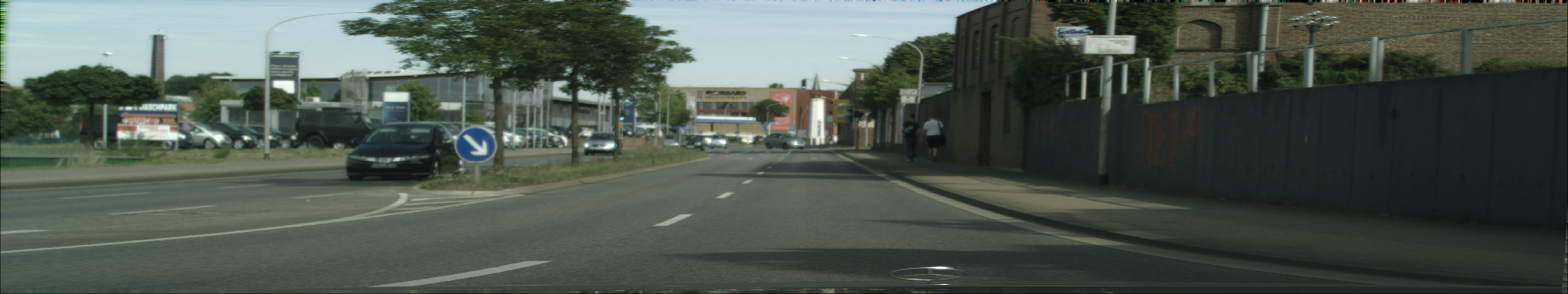}
};

\node[anchor=south west, inner sep=0, minimum width=1.024cm, minimum height=0.512cm] (imageA3) at (0.900,4.815) {
            \includegraphics[width=0.053\textwidth]{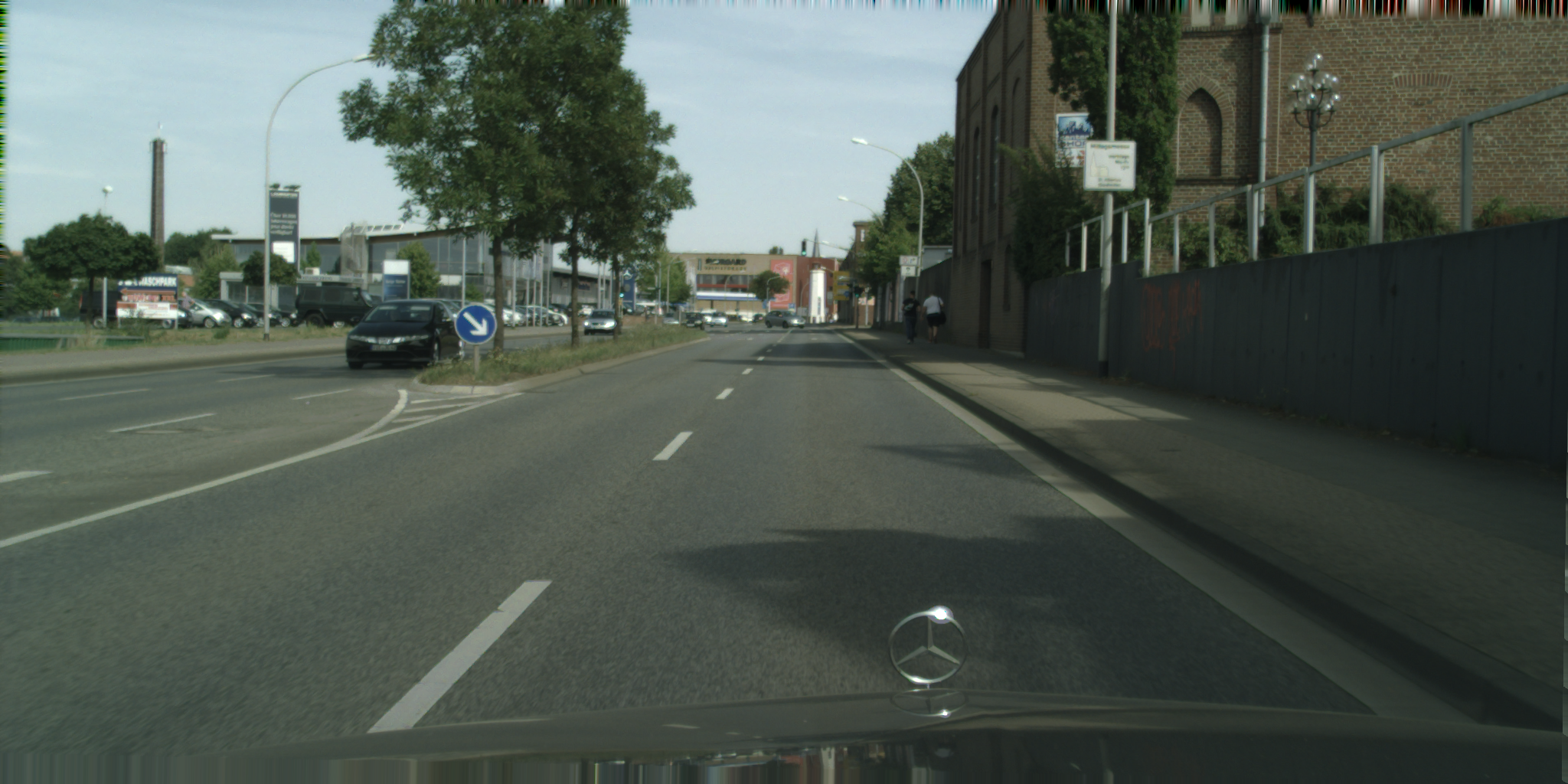}
};

\node[anchor=south west, inner sep=0, minimum width=1.024cm, minimum height=0.192cm] (imageA3) at (4.995,5.82) {
            \includegraphics[width=0.053\textwidth]{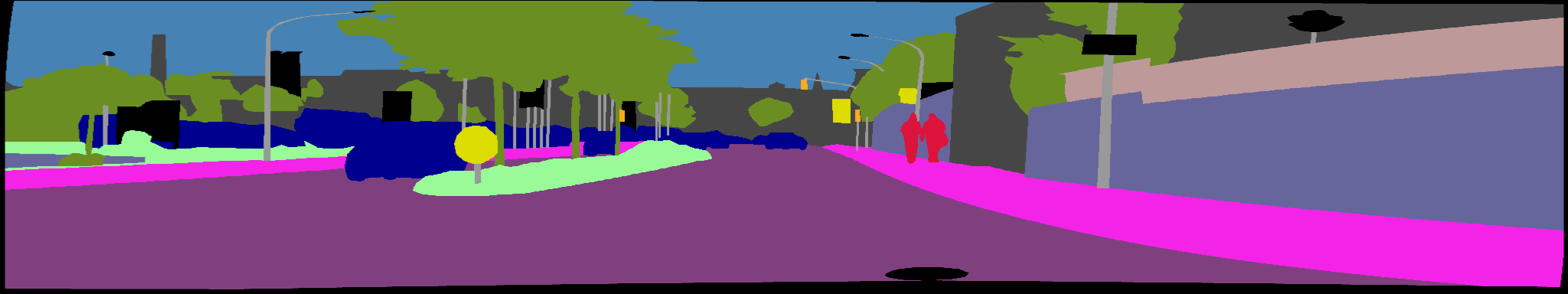}
};

\node[anchor=south west, inner sep=0, minimum width=1.024cm, minimum height=0.512cm] (imageA3) at (6,5.715) {
            \includegraphics[width=0.053\textwidth]{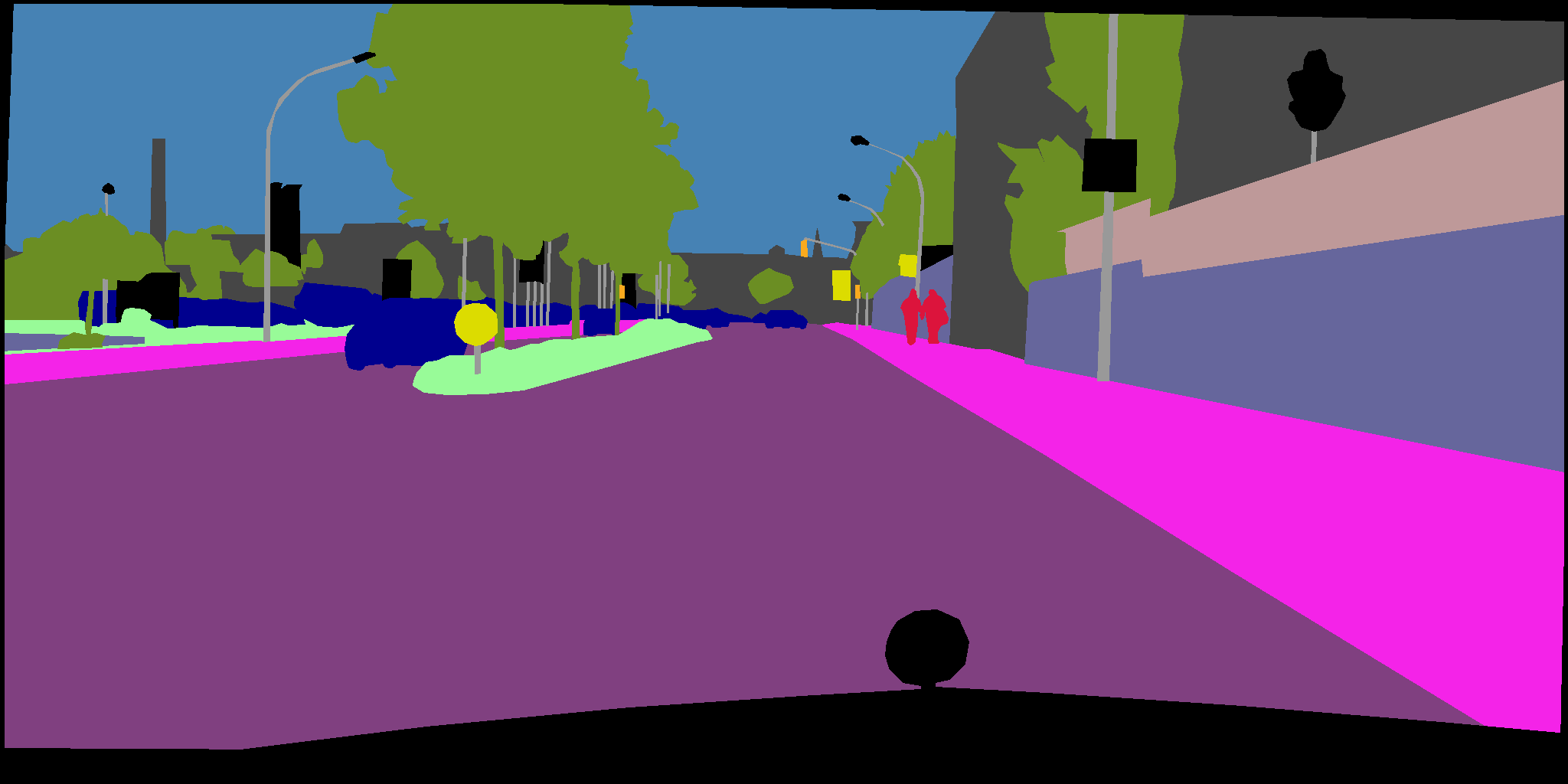}
};

\node[anchor=south west, inner sep=0, minimum width=1.024cm, minimum height=0.512cm] (imageA3) at (7.40,4.815) {
            \includegraphics[width=0.053\textwidth]{images/monchengladbach_000000_001294_gtFine_color.png}
};

\node [rotate=0, align=center] (f1dim) at (1.75,4.365) {\textbf{$\mathbf{x}$}};
\draw [-{Triangle[length=1.75mm,width=1.75mm]}] (start) -- (Warp);
\draw [-{Triangle[length=1.75mm,width=1.75mm]}] (Warp) -- (enc);
\draw [-{Triangle[length=1.75mm,width=1.75mm]}] (enc) -- (dec);
\draw [-{Triangle[length=1.75mm,width=1.75mm]}] (dec) -- (UnWarp);
\draw [-{Triangle[length=1.75mm,width=1.75mm]}] (UnWarp) -- (mIoU);
\node [rotate=0, align=center] (f1dim) at (7.65,4.365) {\textbf{$\overline{\mathbf{m}}$}};
\draw [-{Triangle[length=1.75mm,width=1.75mm]}] (end) -- (mIoU);

\node [rotate=0, align=center] (f1dim) at (5.1,4.375) {\textbf{$\mathbf{y}^*$}};
\node [rotate=0, align=center] (f1dim) at (6.55,4.335) {\textbf{$\mathbf{y}$}};

\node [rotate=0, align=center] (f1dim) at (2.77,4.415) {\textbf{$\mathbf{x}^*$}};

\draw[line width = 0.5pt] plot[smooth, tension=.7] coordinates {(2.65,5.8-0.00) (2.59,5.575) (2.81,4.915) (2.715,4.715)};

\draw[line width = 0.5pt] plot[smooth, tension=.7] coordinates {(5.12-0.05,5.8-0.00) (5.06-0.1,5.575) (5.28-0.15,4.915) (5.194-0.2,4.715)};

\draw[line width = 0.5pt] plot[smooth, tension=.7] coordinates {(6.535,5.775-0.05) (6.435,5.575-0.2) (6.455,4.915+0.05) (6.355,4.715)};

\node [rotate=0, align=center] (f1dim) at (5.01,3.175) {(a) Inference setup for \texttt{HWarp}$^-$,\\\texttt{HWarp}, and \texttt{HWarp}$^+$};

\coordinate (start) at (9.315,4.7) {} {} {} {} {} {} {} {} {} {} {} {} {} {} {} {} {} {} {} {} {} {};
\node [fill=tu4, shape=rectangle, minimum width=2.15cm, minimum height=2.5cm, align=center] (BACK) at (11.795,4.91) {};

\node [rotate=0, align=center] (f1dim) at (11.725,5.93) {\textbf{Network}};

\node [inner sep=0, draw=black, thick, fill=tu22, shape=rectangle, minimum width=0.55cm, minimum height=1.95cm, align=center] (Warp) at (10.135,4.7) {\rotatebox{90}{\parbox[c]{1.8cm}{\centering \hspace*{0.0mm}Warp $\mathbf{g}()$}}};
\node [inner sep=0, draw=black, thick, fill=tu22, shape=rectangle, minimum width=0.55cm, minimum height=1.95cm, align=center] (UnWarp) at (14.73,4.71) {\rotatebox{90}{\parbox[c]{1.8cm}{\centering \hspace*{0.0mm}Warp $\mathbf{g}()$}}};

\node[align=center,trapezium, rotate=-90,trapezium angle=77.5, draw, inner ysep=6pt,inner xsep=2pt, outer sep=0pt, minimum height=2mm, minimum width=2.0cm, thick,fill=tu44] (enc) at (11.34,4.71) {\rotatebox{180}{\parbox[c]{1.5cm}{\centering \hspace*{-0.5mm}Encoder}}};
\node[align=center,trapezium, rotate=90,trapezium angle=77.5, draw, inner ysep=6pt,inner xsep=2pt, outer sep=0pt, minimum height=2mm, minimum width=2.0cm, thick,fill=tu44] (dec) at (12.38,4.71) {\rotatebox{0}{\parbox[c]{1.5cm}{\centering \hspace*{-1.5mm}Decoder}}};
\coordinate (end) at (15.585,4.7) {} {} {} {} {} {} {} {} {} {} {} {} {} {} {} {} {} {} {} {} {} {} {};
\node [inner sep=0, draw=black, thick, fill=white, shape=rectangle, minimum width=0.55cm, minimum height=1.95cm, align=center] (mIoU) at (13.555,4.71) {\rotatebox{90}{\parbox[c]{1.6cm}{\centering \hspace*{0.0mm}Loss}}};

\node[anchor=south west, inner sep=0, minimum width=1.024cm, minimum height=0.192cm] (imageA3) at (9.7,5.82) {
            \includegraphics[width=0.053\textwidth]{images/monchengladbach_000000_001294_leftImg8bit_small.png}
};

\node[anchor=south west, inner sep=0, minimum width=1.024cm, minimum height=0.512cm] (imageA3) at (8.75,4.815) {
            \includegraphics[width=0.053\textwidth]{images/monchengladbach_000000_001294_leftImg8bit.png}
};

\node[anchor=south west, inner sep=0, minimum width=1.024cm, minimum height=0.192cm] (imageA3) at (13.0,5.82) {
            \includegraphics[width=0.053\textwidth]{images/monchengladbach_000000_001294_gtFine_color_small.png}
};

\node[anchor=south west, inner sep=0, minimum width=1.024cm, minimum height=0.192cm] (imageA3) at (14.09,5.82) {
            \includegraphics[width=0.053\textwidth]{images/monchengladbach_000000_001294_gtFine_color_small.png}
};

\node[anchor=south west, inner sep=0, minimum width=1.024cm, minimum height=0.512cm] (imageA3) at (15.0,4.815) {
            \includegraphics[width=0.053\textwidth]{images/monchengladbach_000000_001294_gtFine_color.png}
};

\node [rotate=0, align=center] (f1dim) at (9.555,4.365) {\textbf{$\mathbf{x}$}};
\draw [-{Triangle[length=1.75mm,width=1.75mm]}] (start) -- (Warp);
\draw [-{Triangle[length=1.75mm,width=1.75mm]}] (Warp) -- (enc);
\draw [-{Triangle[length=1.75mm,width=1.75mm]}] (enc) -- (dec);
\draw [-{Triangle[length=1.75mm,width=1.75mm]}] (dec) -- (mIoU);
\draw [-{Triangle[length=1.75mm,width=1.75mm]}] (UnWarp) -- (mIoU);
\node [rotate=0, align=center] (f1dim) at (15.485,4.365) {\textbf{$\overline{\mathbf{m}}$}};
\draw [-{Triangle[length=1.75mm,width=1.75mm]}] (end) -- (UnWarp);

\node [rotate=0, align=center] (f1dim) at (13.00,4.375) {\textbf{$\mathbf{y}^*$}};
\node [rotate=0, align=center] (f1dim) at (14.14,4.415) {\textbf{$\overline{\mathbf{m}}^*$}};

\node [rotate=0, align=center] (f1dim) at (10.69,4.415) {\textbf{$\mathbf{x}^*$}};

\draw[line width = 0.5pt] plot[smooth, tension=.7] coordinates {(10.51,5.8) (10.5,5.575) (10.765,4.915) (10.615,4.715)};
\draw[line width = 0.5pt] plot[smooth, tension=.7] coordinates {(13.165,5.8) (12.96,5.41) (13.02,5.01) (12.9,4.715)};

\draw[line width = 0.5pt] plot[smooth, tension=.7] coordinates {(14.345,5.8) (14.245,5.61) (14.175,4.91) (14.075,4.715)};

\node [rotate=0, align=center] (f1dim) at (12.475,3.265) {(b) Fine-Tuning setup for \texttt{HWarp}$^+$};

\end{tikzpicture}

%% file: figures/warpingmatrixA/matrix_slicing3.tex
\large

\pgfplotstableread[col sep=comma]{figures/warpingmatrixA/data.csv}\datatable

\begin{tabular}{cc}

\begin{tikzpicture}[every node/.style={font=\fontsize{24}{26}\selectfont}]
\begin{axis}[
    xlabel={$h^*$},
    ylabel={$h$},
    grid=minor,
    minor xtick={0.5,1.5,...,260.5},
    minor ytick={0.5,1.5,...,260.5},
    xtick={1,8,16,...,64},
    ytick={1,8,16,24,32,40,48,56,64},
    yticklabels={1,8,16,$\textcolor{red}{H^\mathrm{horizon}}\ 24$,32,40,48,56,64},
    width=7cm, 
    height=14cm, 
    scale only axis,
    ymin=0.5, 
    ymax=64.5, 
    xmin=0.5, 
    xmax=32.5, 
    title={(a) Matrix slicing\\ for warping (\ref{equ:slicedwarpingstacking})},
    ylabel style={at={(axis description cs:-0.16,0.5)}, anchor=south},
    title style={at={(0.5,-0.16)}, anchor=north, align=center},
]

\addplot[
      only marks,
      mark=*,
      mark options={solid},
      mark size=1.313pt,
      line width=1.0pt,
                  ] table [x=hstar, y=h] {\datatable};

\addplot[red, line width=2pt] coordinates {(0,24) (100,24)};
\addplot[tu9, dashed, line width=2pt] coordinates {(0,16.5) (32.5,16.5)};
\addplot[tu9, dashed, line width=2pt] coordinates {(0,32.5) (32.5,32.5)};
\addplot[tu9, dashed, line width=2pt] coordinates {(0,48.5) (32.5,48.5)};

\addplot[blue, line width=2pt] coordinates {(0,16.5) (20.5,16.5)};
\addplot[blue, line width=2pt] coordinates {(7.5,32.5) (7.5,0)};

\addplot[blue, line width=2pt] coordinates {(7.5,32.5) (27.5,32.5)};
\addplot[blue, line width=2pt] coordinates {(20.5,48.5) (20.5,16.5)};

\addplot[blue, line width=2pt] coordinates {(20.5,48.5) (32.5,48.5)};
\addplot[blue, line width=2pt] coordinates {(27.5,64.5) (27.5,32.5)};

\node [inner sep=0, draw=white, thick, fill=white, shape=rectangle, minimum width=0.0cm, minimum height=0.0cm, align=center] () at (10.5,80.4) {\fontsize{24}{26}\selectfont$\tilde{\mathbf{G}}^\prime_{1}$};

\node [inner sep=0, draw=white, thick, fill=white, shape=rectangle, minimum width=0.0cm, minimum height=0.0cm, align=center] () at (23.5,240.4) {\fontsize{24}{26}\selectfont$\tilde{\mathbf{G}}^\prime_{2}$};

\node [inner sep=0, draw=white, thick, fill=white, shape=rectangle, minimum width=0.0cm, minimum height=0.0cm, align=center] () at (17.5,450.4) {\fontsize{24}{26}\selectfont$\tilde{\mathbf{G}}^\prime_{3}$};

\node [inner sep=0, draw=white, thick, fill=white, shape=rectangle, minimum width=0.0cm, minimum height=0.0cm, align=center] () at (24.5,560.4) {\fontsize{24}{26}\selectfont$\tilde{\mathbf{G}}^\prime_{4}$};

\draw[tu9, line width=2pt] (22.5,347) -- (12.7,450);
\draw[tu9, line width=2pt] (20.5,295) -- (6,335);

\node[draw=tu9, thick, circle, minimum size=3cm, line width=2pt, path picture={
      \node at (path picture bounding box.center) {
          \includegraphics[width=3cm]{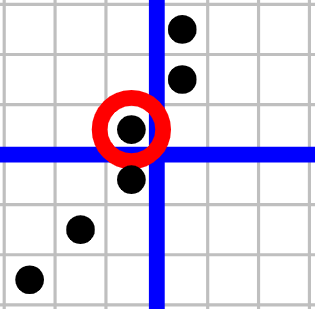}
      };
  }] at (8,400) {};

\draw[draw=tu9, fill=none, line width=2pt] (20.5,325) ellipse[x radius=3, y radius=30];

\node[circle, red, draw, line width=0.7mm, minimum size=8pt, inner sep=0pt] at (axis cs:20,33) {};

\end{axis}

\end{tikzpicture}
\hspace{-0.75cm}
&

\begin{tikzpicture}[every node/.style={font=\fontsize{24}{26}\selectfont}]
\begin{axis}[
    xlabel={$h^*$},
    ylabel={$h$},
    grid=minor,
    minor xtick={0.5,1.5,...,260.5},
    minor ytick={0.5,1.5,...,260.5},
    xtick={1,8,16,...,64},
    ytick={1,8,16,...,64},
    width=7cm, 
    height=14cm, 
    scale only axis,
    ymin=0.5, 
    ymax=64.5, 
    xmin=0.5, 
    xmax=32.5, 
    title={(b) Matrix slicing\\ for unwarping (\ref{equ:slicedunwarpingstacking})},
    title style={at={(0.5,-0.16)}, anchor=north, align=center},
]

\addplot[
      only marks,
      mark=*,
      mark options={solid},
      mark size=1.313pt,
      line width=1.0pt,
                  ] table [x=hstar, y=h] {\datatable};

\addplot[red, line width=2pt] coordinates {(0,24) (100,24)};
\addplot[tu9, dashed, line width=2pt] coordinates {(8.5,64.5) (8.5,0)};
\addplot[tu9, dashed, line width=2pt] coordinates {(16.5,64.5) (16.5,0)};
\addplot[tu9, dashed, line width=2pt] coordinates {(24.5,64.5) (24.5,0)};

\addplot[blue, line width=2pt] coordinates {(0,18.5) (16.5,18.5)};
\addplot[blue, line width=2pt] coordinates {(8.5,28.5) (8.5,0)};

\addplot[blue, line width=2pt] coordinates {(8.5,28.5) (24.5,28.5)};
\addplot[blue, line width=2pt] coordinates {(16.5,40.5) (16.5,18.5)};

\addplot[blue, line width=2pt] coordinates {(16.5,40.5) (32.5,40.5)};
\addplot[blue, line width=2pt] coordinates {(24.5,64.5) (24.5,28.5)};

\node [inner sep=0, draw=white, thick, fill=white, shape=rectangle, minimum width=0.0cm, minimum height=0.0cm, align=center] () at (11.5,80.4) {\fontsize{24}{26}\selectfont$\tilde{\tilde{\mathbf{G}}}^\prime_{1}$};

\node [inner sep=0, draw=white, thick, fill=white, shape=rectangle, minimum width=0.0cm, minimum height=0.0cm, align=center] () at (19.5,200.4) {\fontsize{24}{26}\selectfont$\tilde{\tilde{\mathbf{G}}}^\prime_{2}$};

\node [inner sep=0, draw=white, thick, fill=white, shape=rectangle, minimum width=0.0cm, minimum height=0.0cm, align=center] () at (13.5,350.4) {\fontsize{24}{26}\selectfont$\tilde{\tilde{\mathbf{G}}}^\prime_{3}$};

\node [inner sep=0, draw=white, thick, fill=white, shape=rectangle, minimum width=0.0cm, minimum height=0.0cm, align=center] () at (21.5,560.4) {\fontsize{24}{26}\selectfont$\tilde{\tilde{\mathbf{G}}}^\prime_{4}$};

\end{axis}

\end{tikzpicture}

\end{tabular}

%% file: figures/width_vs_height_scaling.tex
\small
\begin{tikzpicture}[every node/.style={font=\fontsize{10}{10}\selectfont}]
\pgfplotstableread[col sep=comma]{figures/csv_data/width_vs_height_scaling2.csv}\datatable

\begin{axis}[
name=plot3,
at={(0cm,0cm)},
width=86mm,
height=60mm,
legend cell align={left},
axis line style={tu7},
grid style={tu73},
legend style={fill opacity=1.0, draw opacity=1, text opacity=1, at={(1.03,0.97)}, anchor=south east, draw=tu73, fill=white, line width=0.85,}, 
legend image post style={inner sep=1pt, outer sep=0pt},
tick align=outside,
tick pos=left,
xmin=1.2, xmax=5.5,
xlabel={warping output aspect ratio $\frac{W^*}{H^*}$},
xmajorgrids,
ytick={71,72.0,73,74.0,75,76.0,77},
xtick={1.5,2.0,2.5,3.0,3.5,4.0,4.5,5.0, 5.5},
ylabel={mIoU on $\mathcal{D}^\mathrm{CS}_\mathrm{val}$ (\%)},
ylabel shift = 0mm,
ymajorgrids,
ymin=70.5, ymax=76.5
]

\addplot[
      scatter,
      only marks,
      mark size=2.25pt,
      scatter src=explicit symbolic,
      point meta=explicit symbolic,
      scatter/classes={10={mark=x, mark size=3.25pt, line width=1.0pt,tu2},
                   11={mark=x, mark size=3.25pt,tu2, line width=2.0pt},
                   50={mark=triangle, line width=1.0pt,tu2},
                   51={mark=triangle,tu2, line width=2.0pt},
                   12={mark=square,tu2},
                   13={mark=diamond,tu2},
                   14={mark=pentagon,tu2},
                   15={mark=o,tu2}
      },
      x filter/.expression={\thisrow{method_num} == 1 ? x : NaN},
      visualization depends on={value \thisrow{meta_class} \as \pointclass},
                  ] table [x=sideratio, y=mIoU, meta=meta_class, col sep=comma] {\datatable};

\addplot[
      scatter,
      only marks,
      mark size=2.25pt,
      scatter src=explicit symbolic,
      point meta=explicit symbolic,
      scatter/classes={20={mark=x, mark size=3.25pt, line width=1.0pt,tu140},
                   21={mark=x, mark size=3.25pt,tu140, line width=2.0pt},
                   60={mark=triangle, line width=1.0pt,tu140},
                   61={mark=triangle,tu140, line width=2.0pt},
                   22={mark=square,tu140},
                   23={mark=diamond,tu140},
                   24={mark=pentagon,tu140},
                   25={mark=o,tu140}
      },
      x filter/.expression={\thisrow{method_num} == 2 ? x : NaN},
      visualization depends on={value \thisrow{meta_class} \as \pointclass},
                  ] table [x=sideratio, y=mIoU, meta=meta_class, col sep=comma] {\datatable};

\addplot[
      scatter,
      only marks,
      mark size=2.25pt,
      scatter src=explicit symbolic,
      point meta=explicit symbolic,
      scatter/classes={30={mark=x, mark size=3.25pt, line width=1.0pt,tu3},
                   31={mark=x, mark size=3.25pt,tu3, line width=2.0pt},
                   70={mark=triangle, line width=1.0pt,tu3},
                   71={mark=triangle,tu3, line width=2.0pt},
                   32={mark=square,tu3},
                   33={mark=diamond,tu3},
                   34={mark=pentagon,tu3},
                   35={mark=o,tu3}
      },
      x filter/.expression={\thisrow{method_num} == 3 ? x : NaN},
      visualization depends on={value \thisrow{meta_class} \as \pointclass},
                  ] table [x=sideratio, y=mIoU, meta=meta_class, col sep=comma] {\datatable};
\addplot[
      scatter,
      only marks,
      mark size=2.25pt,
      scatter src=explicit symbolic,
      point meta=explicit symbolic,
      scatter/classes={40={mark=x, mark size=3.25pt, line width=1.0pt,tu1},
                   41={mark=x, mark size=3.25pt,tu1, line width=2.0pt},
                   80={mark=triangle, line width=1.0pt,tu1},
                   81={mark=triangle,tu1, line width=2.0pt},
                   42={mark=square,tu1},
                   43={mark=diamond,tu1},
                   44={mark=pentagon,tu1},
                   45={mark=o,tu1}
      },
      x filter/.expression={\thisrow{method_num} == 4 ? x : NaN},
      visualization depends on={value \thisrow{meta_class} \as \pointclass},
                  ] table [x=sideratio, y=mIoU, meta=meta_class, col sep=comma] {\datatable};

\addplot[
      scatter,
      only marks,
      mark size=1.75pt,
      line width=3pt,
      scatter src=explicit symbolic,
      point meta=explicit symbolic,
      scatter/classes={0={mark=o,tu5, line width=2.0pt},
                   1={mark=triangle,tu2},
                   2={mark=square,tu2},
                   3={mark=diamond,tu2},
                   4={mark=pentagon,tu2},
                   5={mark=o,tu2}
      },
      x filter/.expression={\thisrow{method_num} == 0 ? x : NaN},
      visualization depends on={value \thisrow{meta_class} \as \pointclass},
                  ] table [x=sideratio, y=mIoU, meta=meta_class, col sep=comma] {\datatable};

\addlegendimage{no marks, tu140,line width=1pt,shorten >=5pt,shorten <=5pt}
\label{WithHeightScalinghorizon}
\addlegendimage{no marks,  tu3, line width=1pt,shorten >=5pt,shorten <=5pt}
\label{WithHeightScalinghorizon-}
\addlegendimage{no marks, tu2,line width=1pt,shorten >=5pt,shorten <=5pt}
\label{WithHeightScalingresize}
\addlegendimage{no marks, tu1,line width=1pt,shorten >=5pt,shorten <=5pt}
\label{WithHeightScalingresize-}
\addlegendimage{only marks, mark=o, tu5,line width=1pt,shorten >=5pt}
\label{WithHeightScalingbase}

\node [draw=tu71,fill=white,fill opacity=01,inner xsep=2,minimum height = 7mm] at (rel axis cs: 0.838+0.007,0.322) {\shortstack[l]{
\hspace*{2.5mm}\textbf{\#pixels}\\[-2pt]
\hspace{0.2em}\ref{WithHeightScalingbase}\hspace{0.1em} 2.10 M\\[-1pt]
\hspace{0.5em} (full size)\\[-1pt]
\hspace{-0.45em}\ref{WithHeightScalingresize}\hspace{-0.65em} 1.57 M\\[-1pt]
\hspace{-0.45em}\ref{WithHeightScalinghorizon}\hspace{-0.65em} 1.31 M\\[-1pt]
\hspace{-0.45em}\ref{WithHeightScalinghorizon-}\hspace{-0.65em} 1.05 M\\[-1pt]
\hspace{-0.45em}\ref{WithHeightScalingresize-}\hspace{-0.65em} 0.79 M\\[-4pt]
}};

\addlegendimage{only marks, mark=x, mark size=3.25pt, mark options={solid}, mark size=2.25, black,line width=1pt}
\label{WithHeightScalingbaseline_best}
\addlegendimage{only marks, mark=triangle, mark options={solid}, mark size=2.25, black,line width=1pt}
\label{WithHeightScalingdynasegformer}
\addlegendimage{only marks, mark=o, mark options={solid}, mark size=2.25, black,line width=1pt}
\label{WithHeightScalingbasline}

\node [draw=tu71,fill=white,fill opacity=01,inner xsep=2,minimum height = 7mm] at (rel axis cs: 0.805+0.012,0.802) {\shortstack[l]{
\hspace*{5mm}\textbf{Method}\\
\remHyp{\ref{WithHeightScalingbaseline_best}} Ours: \texttt{HWarp}\\[-2.2pt]
\remHyp{\ref{WithHeightScalingdynasegformer}} \texttt{Resize}\\[-0.8pt]
\remHyp{\ref{WithHeightScalingbasline}} \texttt{None}\\[-4.0pt]
}};

\end{axis}

\end{tikzpicture}

%% file: figures/comparison_segformer_resize2.tex
\small
\begin{tikzpicture}[every node/.style={font=\fontsize{10}{10}\selectfont}]
\pgfplotstableread[col sep=comma]{figures/csv_data/comparison_segformer_resize.csv}\datatable

\begin{axis}[
name=plot3,
at={(0cm,0cm)},
width=86mm,
height=60mm,
legend cell align={left},
axis line style={tu7},
grid style={tu73},
legend style={fill opacity=1.0, draw opacity=1, text opacity=1, at={(1.03,0.97)}, anchor=south east, draw=tu73, fill=white, line width=0.85,}, 
legend image post style={inner sep=1pt, outer sep=0pt},
tick align=outside,
tick pos=left,
xmin=0, xmax=1300,
xlabel={FLOPs (G)},
xmajorgrids,
ytick={72,74,76,78,80,82},
ylabel={mIoU on $\mathcal{D}^\mathrm{CS}_\mathrm{val}$ (\%)},
ylabel shift = 0mm,
ymajorgrids,
ymin=74.3, ymax=82.6
]
\addplot[
      scatter,
      solid,
      tu72,
      mark options={solid},
      mark size=2.25pt,
      line width=2.0pt,
      scatter src=explicit symbolic,
      point meta=explicit symbolic,
      scatter/classes={0={mark=x,tu72,mark size=3.25pt},
                   1={mark=triangle,tu72},
                   2={mark=square,tu72},
                   3={mark=diamond,tu72},
                   4={mark=pentagon,tu72},
                   5={mark=o,tu72}
      },
      x filter/.expression={\thisrow{method_num} == 0 ? x : NaN},
      visualization depends on={value \thisrow{meta_class} \as \pointclass},
                  ] table [x=Flops, y=mIoU, meta=meta_class, col sep=comma] {\datatable};
\label{baseline}

\addplot[
      scatter,
      mark options={solid},
      tu4,
      mark size=2.25pt,
      line width=2.0pt,
      scatter src=explicit symbolic,
      point meta=explicit symbolic,
      scatter/classes={40={mark=x,tu4,mark size=3.25pt},
                   41={mark=triangle,tu4},
                   42={mark=square,tu4},
                   43={mark=diamond,tu4},
                   44={mark=pentagon,tu4},
                   45={mark=o,tu4}
      },
      x filter/.expression={\thisrow{method_num} == 4 ? x : NaN},
      visualization depends on={value \thisrow{meta_class} \as \pointclass},
                  ] table [x=Flops, y=mIoU, meta=meta_class, col sep=comma] {\datatable};



\addplot[
      scatter,
      solid,
      mark options={solid},
      mark size=2.25pt,
      tu2,
      line width=2.0pt,
      scatter src=explicit symbolic,
      point meta=explicit symbolic,
      scatter/classes={10={mark=x,tu2,mark size=3.25pt},
                   11={mark=triangle,tu2},
                   12={mark=square,tu2},
                   13={mark=diamond,tu2},
                   14={mark=pentagon,tu2},
                   15={mark=o,tu2}
      },
      x filter/.expression={\thisrow{method_num} == 1 ? x : NaN},
      visualization depends on={value \thisrow{meta_class} \as \pointclass},
                  ] table [x=Flops, y=mIoU, meta=meta_class, col sep=comma] {\datatable};


\addplot[
      scatter,
      scatter src=explicit symbolic,
      point meta=explicit symbolic,
      red,
      mark size=2.25pt,
      line width=2.0pt,
      scatter/classes={20={mark=x,red,mark size=3.25pt},
                   21={mark=triangle,red},
                   22={mark=square,red},
                   23={mark=diamond,red},
                   24={mark=pentagon,red},
                   25={mark=o,red}
      },
      x filter/.expression={\thisrow{method_num} == 2 ? x : NaN},
      visualization depends on={value \thisrow{meta_class} \as \pointclass},
                  ] table [x=Flops, y=mIoU, meta=meta_class, col sep=comma] {\datatable};


\addlegendimage{no marks, red,line width=2pt,shorten >=5pt}
\label{horizon}
\addlegendimage{no marks, tu2 ,line width=2pt,shorten >=5pt}
\label{horizon-}
\addlegendimage{no marks, tu4,line width=2pt,shorten >=5pt}
\label{resizeSegFormer}
\addlegendimage{no marks, tu42,line width=2pt,shorten >=5pt}
\label{resize-SegFormer}
\addlegendimage{no marks, tu72,line width=2pt,shorten >=5pt}
\label{baselineSegFormer}

\addlegendimage{only marks, mark=x, black,line width=2.0pt, mark size=3.25}
\label{MiT-B0}
\addlegendimage{only marks, mark=triangle, black,line width=2.0pt, mark size=2.25, shorten <=5pt, shorten >=5pt}
\label{MiT-B1}
\addlegendimage{only marks, mark=square, black,line width=2.0pt, mark size=2.25, shorten <=5pt, shorten >=5pt}
\label{MiT-B2}
\addlegendimage{only marks, mark=diamond, black,line width=2.0pt, mark size=2.25, shorten <=5pt, shorten >=5pt}
\label{MiT-B3}
\addlegendimage{only marks, mark=pentagon, black,line width=2.0pt, mark size=2.25, shorten <=5pt, shorten >=5pt}
\label{MiT-B4}
\addlegendimage{only marks, mark=o, black,line width=2.0pt, mark size=2.25, shorten <=5pt, shorten >=5pt}
\label{MiT-B5}




\node [draw=tu71,fill=white,fill opacity=01,inner xsep=2,minimum height = 7mm] at (rel axis cs: 0.765+0.007,0.670) {\shortstack[l]{
\hspace*{7mm}\textbf{Method}\\
\remHyp{\ref{horizon}}\hspace{-0.5em} Ours: \texttt{HWarp}$^+$\\[-2pt]
\remHyp{\ref{horizon-}}\hspace{-0.5em} Ours: \texttt{HWarp}\\[-0.75pt]
\remHyp{\ref{resize-SegFormer}}\hspace{-0.5em} \texttt{Resize}\\[1.25pt]
\remHyp{\ref{baselineSegFormer}}\hspace{-0.5em} \texttt{None}\\[-3pt]}};


\node (twocolumn) at (rel axis cs: 0.71+0.023,0.23) [draw=tu71,fill=white,fill opacity=01,inner xsep=-2,minimum height = 7mm] {
    \begin{tabular}{@{\hskip -0mm}l@{\hskip -0mm}l}
        \multicolumn{2}{c}{\textbf{\texttt{SegFormer} Model}}\\
        \hspace{0.7em}\remHyp{\ref{MiT-B5}}\hspace{0.0em} \texttt{MiT-B5}&\hspace{0.605em}\remHyp{\ref{MiT-B4}}\hspace{0.0em} \texttt{MiT-B4} \\
        
        \hspace{0.7em}\remHyp{\ref{MiT-B3}}\hspace{0.1em} \texttt{MiT-B3} &\hspace{0.35em} \remHyp{\ref{MiT-B2}}\hspace{0.0em} \texttt{MiT-B2} \\
        
        \hspace{0.7em}\remHyp{\ref{MiT-B1}}\hspace{0.05em} \texttt{MiT-B1} &\hspace{0.35em} \remHyp{\ref{MiT-B0}}\hspace{0.0em} \texttt{MiT-B0} \\[-3pt]
    \end{tabular}
};
 
\end{axis}
\end{tikzpicture}

%% file: tables/comparison_with_pruning2.tex
\setlength{\tabcolsep}{2pt}
\belowrulesep=0pt
\resizebox{0.5\linewidth}{!}{
\begin{tabular}{@{}clrrr@{}}
\toprule[.9pt]
\textbf{Model} & \textbf{Method} & \makecell{\textbf{FLOPs}\\(G)}& \makecell{\textbf{fps}\\ \texttt{A100}} & \textbf{\makecell{mIoU \\$\csval$ (\%)}}\stz \\
\midrule

\multirow{5}{*}{\rotatebox{90}{\shortstack{\texttt{SegFormer} \\ \texttt{MiT-B0}}}}
 & \texttt{None}$^\circ$ \cite{Xie2021} & 126 & - & 76.2{\scriptsize\textcolor{white}{$\pm$ 0.0}} \stz \\
& \texttt{DynaSegFormer}$^\circ$ \cite{Bai} & 47 & - & 74.3{\scriptsize\textcolor{white}{$\pm$ 0.0}} \stz \\
\cmidrule{2-5}
 & \texttt{None} \cite{Xie2021}& 126 & 23.6 & 76.4\textsuperscript{\scriptsize$\pm$ 0.4} \stz \\
 & Ours: \texttt{HWarp} (S)& \textbf{46} & \textbf{35.2} & {75.0}\textsuperscript{\scriptsize$\pm$ 0.0} \stz \\
 & Ours: \texttt{HWarp}$^+$ (S)& \textbf{46} & \textbf{35.2} & 75.4\textsuperscript{\scriptsize$\pm$ 0.6} \stz\\
\midrule\midrule

\multirow{5}{*}{\rotatebox{90}{\shortstack{\texttt{SegFormer} \\ \texttt{MiT-B2}}}}
& \texttt{None}$^\circ$ \cite{Xie2021} & 717 & - & 81.0{\scriptsize\textcolor{white}{$\pm$ 0.0}} \stz \\
& \texttt{DynaSegFormer}$^\circ$ \cite{Bai}  & 287 & - & 80.3{\scriptsize\textcolor{white}{$\pm$ 0.0}} \stz \\
\cmidrule{2-5}
 & \texttt{None} \cite{Xie2021}& 717 & 10.1 & 81.0\textsuperscript{\scriptsize$\pm$ 0.1} \stz \\
 & Ours: \texttt{HWarp} (M) & \textbf{203} & \textbf{14.2} & {80.3}\textsuperscript{\scriptsize$\pm$ 0.2} \stz \\
 & Ours: \texttt{HWarp}$^+$ (M) & \textbf{203} & \textbf{14.2} & 80.5\textsuperscript{\scriptsize$\pm$ 0.1} \stz \\
\midrule\midrule

\multirow{5}{*}{\rotatebox{90}{\shortstack{\texttt{PSPNet} \\ \texttt{ResNet101}}}}
 & \texttt{None}$^\circ$ \cite{Zhao2016a, CAP} & 2228 & - & 78.4{\scriptsize\textcolor{white}{$\pm$ 0.0}} \stz \\
 & CAP$^\circ$ \cite{CAP}  & 1453 & - & 78.2{\scriptsize\textcolor{white}{$\pm$ 0.0}} \stz \\
\cmidrule{2-5}
 & \texttt{None} \cite{Zhao2016a}& 2051 & 12.1 & 78.7\textsuperscript{\scriptsize$\pm$ 0.4} \stz \\
 & Ours: \texttt{HWarp} (L) & \textbf{1275} & \textbf{18.8} & 79.0\textsuperscript{\scriptsize$\pm$ 0.3} \stz \\
 & Ours: \texttt{HWarp}$^+$ (L) & \textbf{1275} & \textbf{18.8} & {78.8}\textsuperscript{\scriptsize$\pm$ 0.6} \stz \\
\midrule\midrule

\multirow{6}{*}{\rotatebox{90}{\shortstack{\texttt{DeepLabV3} \\ \texttt{ResNet101}}}}
 & \texttt{None}$^\circ$ \cite{Chen2017, chen2022mtp} & \textit{202} & - & 78.7{\scriptsize\textcolor{white}{$\pm$ 0.0}} \stz \\
 & Slimming$^\circ$ \cite{slimming, chen2022mtp}  & \textit{155} & - & 78.4{\scriptsize\textcolor{white}{$\pm$ 0.0}} \stz \\
 & MTP$^\circ$ \cite{chen2022mtp} & \textit{158} & - &78.6{\scriptsize\textcolor{white}{$\pm$ 0.0}} \stz \\
\cmidrule{2-5}
 & \texttt{None} \cite{Chen2017}& 2781 & 11.0 & 78.8\textsuperscript{\scriptsize$\pm$ 0.3} \stz \\
 & Ours: \texttt{HWarp} (L)& \textbf{1728} & \textbf{17.2} & 78.8\textsuperscript{\scriptsize$\pm$ 0.3} \stz \\
 & Ours: \texttt{HWarp}$^+$ (L)& \textbf{1728} & \textbf{17.2}& 78.6\textsuperscript{\scriptsize$\pm$ 0.1} \stz \\
\midrule\midrule

\multirow{7}{*}{\rotatebox{90}{\shortstack{\texttt{BiSeNet} \\ \texttt{ResNet18}}}} 
 & \texttt{None}$^\circ$ \cite{Yu2018, chen2022mtp} & 104 & - & 74.8{\scriptsize\textcolor{white}{$\pm$ 0.0}} \stz \\
 & Slimming$^\circ$ \cite{slimming, chen2022mtp} & 86 & - & 73.0{\scriptsize\textcolor{white}{$\pm$ 0.0}} \stz \\
 & FPGM$^\circ$ \cite{he2019filter, chen2022mtp} & 87 & - & 73.1{\scriptsize\textcolor{white}{$\pm$ 0.0}} \stz \\
 & MTP$^\circ$ \cite{chen2022mtp} & 88 & - & 73.5{\scriptsize\textcolor{white}{$\pm$ 0.0}} \stz \\
\cmidrule{2-5}
 & \texttt{None} \cite{Yu2018}& 119 & 93.8 & 74.4\textsuperscript{\scriptsize$\pm$ 0.1} \stz \\
 & Ours: \texttt{HWarp} (L) & \textbf{74} & \textbf{114.3} & {73.6}\textsuperscript{\scriptsize$\pm$ 0.3} \stz \\
 & Ours: \texttt{HWarp}$^+$ (L) & \textbf{74} & \textbf{114.3} & 73.6\textsuperscript{\scriptsize$\pm$ 0.6} \stz \\
\bottomrule[.9pt]
\end{tabular}}

%% file: figures/datasets/a2d2.tex
\small
\begin{tikzpicture}[every node/.style={font=\fontsize{8.5}{9}\selectfont}]


\begin{axis}[
name=plot3,
at={(0cm,0cm)},
width=86mm,
height=60mm,
legend cell align={left},
axis line style={tu7},
grid style={tu73},
legend style={fill opacity=1.0, draw opacity=1, text opacity=1, at={(1.03,0.97)}, anchor=south east, draw=tu73, fill=white, line width=0.85,}, 
legend image post style={inner sep=1pt, outer sep=0pt},
tick align=outside,
tick pos=left,
xmin=0, xmax=1400,
xlabel={GFLOPs},
xmajorgrids,
ylabel={mIoU on $\mathcal{D}^\mathrm{A2D2}_\mathrm{val}$ (\%)},
ylabel shift = 0mm,
ymajorgrids,
ymin=40, ymax=80
]
\addplot[
      scatter,
      solid,
      tu9,
      mark options={solid},
      mark size=1.25pt,
      line width=2.0pt,
      scatter src=explicit symbolic,
      point meta=explicit symbolic,
      scatter/classes={1={mark=o,tu9,mark size=2.75pt},
                  0={no marks,tu9}
      },
      visualization depends on={value \thisrow{size} \as \pointclass}] table [x=FLOPs_segformer_mit-b5, y=mIoU_segformer_mit-b5, meta=Meta, col sep=comma] {figures/datasets/a2d2.csv};

\addplot[
      scatter,
      solid,
      tu8,
      mark options={solid},
      mark size=1.25pt,
      line width=2.0pt,
      scatter src=explicit symbolic,
      point meta=explicit symbolic,
      scatter/classes={1={mark=o,tu8,mark size=2.75pt},
                  0={no marks,tu8}
      },
      visualization depends on={value \thisrow{size} \as \pointclass}] table [x=FLOPs_segformer_mit-b4, y=mIoU_segformer_mit-b4, meta=Meta, col sep=comma] {figures/datasets/a2d2.csv};

\addplot[
      scatter,
      solid,
      tu6,
      mark options={solid},
      mark size=1.25pt,
      line width=2.0pt,
      scatter src=explicit symbolic,
      point meta=explicit symbolic,
      scatter/classes={1={mark=o,tu6,mark size=2.75pt},
                   0={no marks,tu6}
      },
      visualization depends on={value \thisrow{size} \as \pointclass}] table [x=FLOPs_segformer_mit-b3, y=mIoU_segformer_mit-b3, meta=Meta, col sep=comma] {figures/datasets/a2d2.csv};

\addplot[
      scatter,
      solid,
      tu5,
      mark options={solid},
      mark size=1.25pt,
      line width=2.0pt,
      scatter src=explicit symbolic,
      point meta=explicit symbolic,
      scatter/classes={1={mark=o,tu5,mark size=2.75pt},
                  0={no marks,tu5}
      },
      visualization depends on={value \thisrow{size} \as \pointclass}] table [x=FLOPs_segformer_mit-b2, y=mIoU_segformer_mit-b2, meta=Meta, col sep=comma] {figures/datasets/a2d2.csv};

\addplot[
      scatter,
      solid,
      tu3,
      mark options={solid},
      mark size=1.25pt,
      line width=2.0pt,
      scatter src=explicit symbolic,
      point meta=explicit symbolic,
      scatter/classes={1={mark=o,tu3,mark size=2.75pt},
                  0={no marks,tu3}
      },
      visualization depends on={value \thisrow{size} \as \pointclass}] table [x=FLOPs_segformer_mit-b1, y=mIoU_segformer_mit-b1, meta=Meta, col sep=comma] {figures/datasets/a2d2.csv};

\addplot[
      scatter,
      solid,
      tu4,
      mark options={solid},
      mark size=1.25pt,
      line width=2.0pt,
      scatter src=explicit symbolic,
      point meta=explicit symbolic,
      scatter/classes={1={mark=o,tu4,mark size=2.75pt},
                  0={no marks,tu4}
      },
      visualization depends on={value \thisrow{size} \as \pointclass}] table [x=FLOPs_segformer_mit-b0, y=mIoU_segformer_mit-b0, meta=Meta, col sep=comma] {figures/datasets/a2d2.csv};

\addlegendimage{only marks, mark=o, mark options={solid}, mark size=2.75, black,line width=1pt}
\label{baselinea2d2}
\addlegendimage{no marks, black,line width=2.0pt, shorten <=5pt, shorten >=5pt}
\label{hastea2d2}

\addlegendimage{no marks, tu9,line width=2.0pt, shorten <=5pt, shorten >=5pt}
\label{a2d2_b5}
\addlegendimage{no marks, tu8,line width=2.0pt, shorten <=5pt, shorten >=5pt}
\label{a2d2_b4}
\addlegendimage{no marks, tu6,line width=2.0pt, shorten <=5pt, shorten >=5pt}
\label{a2d2_b3}
\addlegendimage{no marks, tu5,line width=2.0pt, shorten <=5pt, shorten >=5pt}
\label{a2d2_b2}
\addlegendimage{no marks, tu3,line width=2.0pt, shorten <=5pt, shorten >=5pt}
\label{a2d2_b1}
\addlegendimage{no marks, tu4,line width=2.0pt, shorten <=5pt, shorten >=5pt}
\label{a2d2_b0}

\node [draw=tu71,fill=white,fill opacity=01,inner xsep=2,minimum height = 7mm] at (rel axis cs: 0.310,0.193) {\shortstack[l]{
\hspace*{0.3mm}\textbf{Method}\\
\hspace{-2mm}\remHyp{\ref{hastea2d2}}\hspace{-1mm}\texttt{HWarp}\\[-1pt]
\shortstack[l]{\hspace{0.3mm}\remHyp{\ref{baselinea2d2}} \texttt{None}}\\[-3pt]}};

\node [draw=tu71,fill=white,fill opacity=01,inner xsep=-1,minimum height = 7mm] at (rel axis cs: 0.70,0.345) {\shortstack[l]{
\hspace*{12mm}\textbf{Model}\\
\remHyp{\ref{a2d2_b0}}\texttt{SegFormer MiT-B0}\hspace{1mm} \\[-4pt]\\
\remHyp{\ref{a2d2_b1}}\texttt{SegFormer MiT-B1} \\[-4pt]\\
\remHyp{\ref{a2d2_b2}}\texttt{SegFormer MiT-B2} \\[-4pt]\\
\remHyp{\ref{a2d2_b3}}\texttt{SegFormer MiT-B3} \\[-4pt]\\
\remHyp{\ref{a2d2_b4}}\texttt{SegFormer MiT-B4} \\[-4pt]\\
\remHyp{\ref{a2d2_b5}}\texttt{SegFormer MiT-B5} \\[-4pt]}};
 
\end{axis}
\end{tikzpicture}

%% file: figures/datasets/kitti.tex
\small
\begin{tikzpicture}[every node/.style={font=\fontsize{8.5}{9}\selectfont}]


\begin{axis}[
name=plot3,
at={(0cm,0cm)},
width=86mm,
height=60mm,
legend cell align={left},
axis line style={tu7},
grid style={tu73},
legend style={fill opacity=1.0, draw opacity=1, text opacity=1, at={(1.03,0.97)}, anchor=south east, draw=tu73, fill=white, line width=0.85,}, 
legend image post style={inner sep=1pt, outer sep=0pt},
ytick={0,10,20,30,40,50,60,70},
tick align=outside,
tick pos=left,
xmin=0, xmax=155,
xlabel={GFLOPs},
xmajorgrids,
ylabel={mIoU on $\mathcal{D}^\mathrm{KITTI}_\mathrm{val}$ (\%)},
ylabel shift = 0mm,
ymajorgrids,
ymin=5, ymax=68
]
\addplot[
      scatter,
      solid,
      tu9,
      mark options={solid},
      mark size=1.25pt,
      line width=2.0pt,
      scatter src=explicit symbolic,
      point meta=explicit symbolic,
      scatter/classes={1={mark=o,tu9,mark size=2.75pt},
                  0={no marks,tu9}
      },
      visualization depends on={value \thisrow{size} \as \pointclass}] table [x=FLOPs_segformer_mit-b5, y=mIoU_segformer_mit-b5, meta=Meta, col sep=comma] {figures/datasets/kitti.csv};

\addplot[
      scatter,
      solid,
      tu8,
      mark options={solid},
      mark size=1.25pt,
      line width=2.0pt,
      scatter src=explicit symbolic,
      point meta=explicit symbolic,
      scatter/classes={1={mark=o,tu8,mark size=2.75pt},
                  0={no marks,tu8}
      },
      visualization depends on={value \thisrow{size} \as \pointclass}] table [x=FLOPs_segformer_mit-b4, y=mIoU_segformer_mit-b4, meta=Meta, col sep=comma] {figures/datasets/kitti.csv};

\addplot[
      scatter,
      solid,
      tu6,
      mark options={solid},
      mark size=1.25pt,
      line width=2.0pt,
      scatter src=explicit symbolic,
      point meta=explicit symbolic,
      scatter/classes={1={mark=o,tu6,mark size=2.75pt},
                  0={no marks,tu6}
      },
      visualization depends on={value \thisrow{size} \as \pointclass}] table [x=FLOPs_segformer_mit-b3, y=mIoU_segformer_mit-b3, meta=Meta, col sep=comma] {figures/datasets/kitti.csv};

\addplot[
      scatter,
      solid,
      tu5,
      mark options={solid},
      mark size=1.25pt,
      line width=2.0pt,
      scatter src=explicit symbolic,
      point meta=explicit symbolic,
      scatter/classes={1={mark=o,tu5,mark size=2.75pt},
                  0={no marks,tu5}
      },
      visualization depends on={value \thisrow{size} \as \pointclass}] table [x=FLOPs_segformer_mit-b2, y=mIoU_segformer_mit-b2, meta=Meta, col sep=comma] {figures/datasets/kitti.csv};

\addplot[
      scatter,
      solid,
      tu3,
      mark options={solid},
      mark size=1.25pt,
      line width=2.0pt,
      scatter src=explicit symbolic,
      point meta=explicit symbolic,
      scatter/classes={1={mark=o,tu3,mark size=2.75pt},
                  0={no marks,tu3}
      },
      visualization depends on={value \thisrow{size} \as \pointclass}] table [x=FLOPs_segformer_mit-b1, y=mIoU_segformer_mit-b1, meta=Meta, col sep=comma] {figures/datasets/kitti.csv};

\addplot[
      scatter,
      solid,
      tu4,
      mark options={solid},
      mark size=1.25pt,
      line width=2.0pt,
      scatter src=explicit symbolic,
      point meta=explicit symbolic,
      scatter/classes={1={mark=o,tu4,mark size=2.75pt},
                  0={no marks,tu4}
      },
      visualization depends on={value \thisrow{size} \as \pointclass}] table [x=FLOPs_segformer_mit-b0, y=mIoU_segformer_mit-b0, meta=Meta, col sep=comma] {figures/datasets/kitti.csv};

\addlegendimage{only marks, mark=o, mark options={solid}, mark size=2.75, black,line width=1pt}
\label{baselinekitti}
\addlegendimage{no marks, black,line width=2.0pt, shorten <=5pt, shorten >=5pt}
\label{hastekitti}

\addlegendimage{no marks, tu9,line width=2.0pt, shorten <=5pt, shorten >=5pt}
\label{kitti_b5}
\addlegendimage{no marks, tu8,line width=2.0pt, shorten <=5pt, shorten >=5pt}
\label{kitti_b4}
\addlegendimage{no marks, tu6,line width=2.0pt, shorten <=5pt, shorten >=5pt}
\label{kitti_b3}
\addlegendimage{no marks, tu5,line width=2.0pt, shorten <=5pt, shorten >=5pt}
\label{kitti_b2}
\addlegendimage{no marks, tu3,line width=2.0pt, shorten <=5pt, shorten >=5pt}
\label{kitti_b1}
\addlegendimage{no marks, tu4,line width=2.0pt, shorten <=5pt, shorten >=5pt}
\label{kitti_b0}

\node [draw=tu71,fill=white,fill opacity=01,inner xsep=2,minimum height = 7mm] at (rel axis cs: 0.310,0.196) {\shortstack[l]{
\hspace*{0.3mm}\textbf{Method}\\
\hspace{-2mm}\remHyp{\ref{hastekitti}}\hspace{-1mm}\texttt{HWarp}\\[-1pt]
\shortstack[l]{\hspace{0.3mm}\remHyp{\ref{baselinekitti}} \texttt{None}}\\[-3pt]}};

\node [draw=tu71,fill=white,fill opacity=01,inner xsep=-1,minimum height = 7mm] at (rel axis cs: 0.70,0.344) {\shortstack[l]{
\hspace*{12mm}\textbf{Model}\\
\remHyp{\ref{kitti_b0}}\texttt{SegFormer MiT-B0}\hspace{1mm} \\[-4pt]\\
\remHyp{\ref{kitti_b1}}\texttt{SegFormer MiT-B1} \\[-4pt]\\
\remHyp{\ref{kitti_b2}}\texttt{SegFormer MiT-B2} \\[-4pt]\\
\remHyp{\ref{kitti_b3}}\texttt{SegFormer MiT-B3} \\[-4pt]\\
\remHyp{\ref{kitti_b4}}\texttt{SegFormer MiT-B4} \\[-4pt]\\
\remHyp{\ref{kitti_b5}}\texttt{SegFormer MiT-B5} \\[-5pt]}};
 
\end{axis}
\end{tikzpicture}

%% file: figures/object_detection/flops_mAP_cityscapes.tex
\small
\begin{tikzpicture}[every node/.style={font=\fontsize{9}{10}\selectfont}]


\begin{axis}[
name=plot3,
at={(0cm,0cm)},
width=86mm,
height=60mm,
legend cell align={left},
axis line style={tu7},
grid style={tu73},
legend style={fill opacity=1.0, draw opacity=1, text opacity=1, at={(1.03,0.97)}, anchor=south east, draw=tu73, fill=white, line width=0.85,}, 
legend image post style={inner sep=1pt, outer sep=0pt},
tick align=outside,
tick pos=left,
xmin=0, xmax=480,
xlabel={GFLOPs},
xmajorgrids,
ytick={26,28,30,32,34,36,38,40,42, 44},
ylabel={mAP on $\mathcal{D}^\mathrm{CSDet}_\mathrm{val}$ (\%)},
ylabel shift = 0mm,
ymajorgrids,
ymin=26, ymax=44
]

\addplot[
      scatter,
      densely dotted,
      mark options={solid},
      mark size=3.25pt,
      line width=2.0pt,
      scatter src=explicit symbolic,
      point meta=explicit symbolic,
      scatter/classes={1024={mark=o, line width=2pt,black},
                   896={mark=x, line width=2pt,tu72},
                   768={mark=x, line width=2pt,tu3},
                   640={mark=x, line width=2pt,tu2},
                   512={mark=x, line width=2pt,tu1},
                   384={mark=x, line width=2pt,tu4},
                   256={mark=x, line width=2pt,tu9}
      },
      visualization depends on={value \thisrow{size} \as \pointclass}] table [x=flops_maskrcnn, y=mAP_maskrcnn, meta=size, col sep=comma] {figures/object_detection/data.csv};

\addplot[
      scatter,
      mark options={solid},
      mark size=3.35pt,
      line width=2.0pt,
      scatter src=explicit symbolic,
      point meta=explicit symbolic,
      scatter/classes={1024={mark=o, line width=2pt,black},
                   896={mark=x, line width=2pt,tu72},
                   768={mark=x, line width=2pt,tu3},
                   640={mark=x, line width=2pt,tu2},
                   512={mark=x, line width=2pt,tu1},
                   384={mark=x, line width=2pt,tu4},
                   256={mark=x, line width=2pt,tu9}
      },
      visualization depends on={value \thisrow{size} \as \pointclass}] table [x=flops_fasterrcnn, y=mAP_fasterrcnn, meta=size, col sep=comma] {figures/object_detection/data.csv};

\addlegendimage{no marks, black,line width=2pt}
\label{fasterrcnn}
\addlegendimage{densely dotted, no marks, black,line width=2pt}
\label{maskrcnn}

\addlegendimage{tu72, only marks, mark=x, line width=2pt, mark options={solid}, mark size=3.25}
\label{detection-896}
\addlegendimage{tu3, only marks, mark=x, line width=2pt, mark options={solid}, mark size=3.25}
\label{detection-768}
\addlegendimage{tu2, only marks, mark=x, line width=2pt, mark options={solid}, mark size=3.25}
\label{detection-640}
\addlegendimage{tu1, only marks, mark=x, line width=2pt, mark options={solid}, mark size=3.25}
\label{detection-512}
\addlegendimage{tu4, only marks, mark=x, line width=2pt, mark options={solid}, mark size=3.25}
\label{detection-384}
\addlegendimage{tu9, only marks, mark=x, line width=2pt, mark options={solid}, mark size=3.25}
\label{detection-256}
\addlegendimage{black, only marks, mark=o, line width=2pt, mark options={solid}, mark size=2.75, black}
\label{detection-1024}

\node [draw=tu71,fill=white,fill opacity=01,inner xsep=2,minimum height = 7mm] at (rel axis cs: 0.210,0.859) {\shortstack[l]{
\hspace*{9mm}\textbf{Model}\\
\remHyp{\ref{maskrcnn}} \texttt{Mask-RCNN}\\[-1pt]
\remHyp{\ref{fasterrcnn}} \texttt{Faster-RCNN}\\[-3pt]}};

\node [draw=tu71,fill=white,fill opacity=01,inner xsep=-2,minimum height = 7mm] at (rel axis cs: 0.80,0.36) {\shortstack[l]{
\hspace*{2mm}\textbf{Image height}\hspace*{2.3mm}\\
\hspace*{2mm}\remHyp{\ref{detection-1024}}\hspace*{-0.5mm} 1024 (\texttt{None})\\[-6pt]\\
\hspace*{2mm}\remHyp{\ref{detection-896}} 896 (\texttt{HWarp})\\[-6pt]\\
\hspace*{2mm}\remHyp{\ref{detection-768}} 768 (\texttt{HWarp})\\[-6pt]\\
\hspace*{2mm}\remHyp{\ref{detection-640}} 640 (\texttt{HWarp})\\[-6pt]\\
\hspace*{2mm}\remHyp{\ref{detection-512}} 512 (\texttt{HWarp})\\[-6pt]\\
\hspace*{2mm}\remHyp{\ref{detection-384}} 384 (\texttt{HWarp})\\[-6pt]\\
\hspace*{2mm}\remHyp{\ref{detection-256}} 256 (\texttt{HWarp})\\[-5pt]}};
 
\end{axis}
\end{tikzpicture}

%% file: figures/instance_segmentation/flops_PQ_cityscapes2.tex
\small
\begin{tikzpicture}[every node/.style={font=\fontsize{9}{10}\selectfont}]


\begin{axis}[
name=plot3,
at={(0cm,0cm)},
width=86mm,
height=60mm,
legend cell align={left},
axis line style={tu7},
grid style={tu73},
legend style={fill opacity=1.0, draw opacity=1, text opacity=1, at={(1.03,0.97)}, anchor=south east, draw=tu73, fill=white, line width=0.85,}, 
legend image post style={inner sep=1pt, outer sep=0pt},
tick align=outside,
tick pos=left,
xmin=0, xmax=2000,
xlabel={GFLOPs},
xmajorgrids,
ylabel={PQ on $\mathcal{D}^\mathrm{CSPan}_\mathrm{val}$ (\%)},
ylabel shift = 0mm,
ymajorgrids,
ymin=45, ymax=67,
]

\addplot[
      scatter,
      densely dotted,
      mark options={solid},
      mark size=3.25pt,
      line width=2.0pt,
      scatter src=explicit symbolic,
      point meta=explicit symbolic,
      scatter/classes={1024={mark=o,black},
                   896={mark=x,tu72},
                   768={mark=x,tu3},
                   640={mark=x,tu2},
                   512={mark=x,tu1},
                   384={mark=x,tu4},
                   256={mark=x,tu9}
      },
      visualization depends on={value \thisrow{size} \as \pointclass}] table [x=FLOPs_maskformer2_R50_bs16_90k_HASTE.yaml, y=PQ_maskformer2_R50_bs16_90k_HASTE.yaml, meta=resolution, col sep=comma] {figures/instance_segmentation/data.csv};

\addplot[
      scatter,
      mark options={solid},
      mark size=3.25pt,
      line width=2.0pt,
      scatter src=explicit symbolic,
      point meta=explicit symbolic,
      scatter/classes={1024={mark=o,black},
                   896={mark=x,tu72},
                   768={mark=x,tu3},
                   640={mark=x,tu2},
                   512={mark=x,tu1},
                   384={mark=x,tu4},
                   256={mark=x,tu9}
      },
      visualization depends on={value \thisrow{size} \as \pointclass}] table [x=FLOPs_maskformer2_swin_large_IN21k_384_bs16_90k_HASTE.yaml, y=PQ_maskformer2_swin_large_IN21k_384_bs16_90k_HASTE.yaml, meta=resolution, col sep=comma] {figures/instance_segmentation/data.csv};


\addplot[
      scatter,
      densely dashed,
      mark options={solid},
      mark size=3.25pt,
      line width=2.0pt,
      scatter src=explicit symbolic,
      point meta=explicit symbolic,
      scatter/classes={1024={mark=o,black},
                   896={mark=x,tu72},
                   768={mark=x,tu3},
                   640={mark=x,tu2},
                   512={mark=x,tu1},
                   384={mark=x,tu4},
                   256={mark=x,tu9}
      },
      visualization depends on={value \thisrow{size} \as \pointclass}] table [x=FLOPs_maskformer2_swin_small_bs16_90k_HASTE.yaml, y=PQ_maskformer2_swin_small_bs16_90k_HASTE.yaml, meta=resolution, col sep=comma] {figures/instance_segmentation/data.csv};


\addlegendimage{densely dotted, no marks, black,line width=2pt}
\label{maskformer2_R50}
\addlegendimage{densely dashed, no marks, mark size=2.25, black,line width=2pt}
\label{maskformer2_swin-small}
\addlegendimage{no marks, black,line width=2pt}
\label{maskformer2_swin-large}

\addlegendimage{tu72, only marks, mark=x, line width=2pt, mark options={solid}, mark size=3.25}
\label{panoptic-896}
\addlegendimage{tu3, only marks, mark=x, line width=2pt, mark options={solid}, mark size=3.25}
\label{panoptic-768}
\addlegendimage{tu2, only marks, mark=x, line width=2pt, mark options={solid}, mark size=3.25}
\label{panoptic-640}
\addlegendimage{tu1, only marks, mark=x, line width=2pt, mark options={solid}, mark size=3.25}
\label{panoptic-512}
\addlegendimage{tu4, only marks, mark=x, line width=2pt, mark options={solid}, mark size=3.25}
\label{panoptic-384}
\addlegendimage{tu9, only marks, mark=x, line width=2pt, mark options={solid}, mark size=3.25}
\label{panoptic-256}
\addlegendimage{black, only marks, mark=o, line width=2pt, mark options={solid}, mark size=2.75, black}
\label{panoptic-1024}

\node [draw=tu71,fill=white,fill opacity=01,inner xsep=2,minimum height = 7mm] at (rel axis cs: 0.41,0.24) {\shortstack[l]{
\hspace*{8mm}\textbf{Model}\\
\remHyp{\ref{maskformer2_swin-large}} \texttt{M2F-Swin-L}\\[-1pt]
\remHyp{\ref{maskformer2_swin-small}} \texttt{M2F-Swin-S}\\[-1pt]
\remHyp{\ref{maskformer2_R50}} \texttt{M2F-R50}\\[-3pt]}};

\node [draw=tu71,fill=white,fill opacity=01,inner xsep=-2,minimum height = 7mm] at (rel axis cs: 0.80,0.366) {\shortstack[l]{
\hspace*{2mm}\textbf{Image height}\hspace*{2.3mm}\\
\hspace*{2mm}\remHyp{\ref{panoptic-1024}}\hspace*{-0.5mm} 1024 (\texttt{None})\\[-6pt]\\
\hspace*{2mm}\remHyp{\ref{panoptic-896}} 896 (\texttt{HWarp})\\[-6pt]\\
\hspace*{2mm}\remHyp{\ref{panoptic-768}} 768 (\texttt{HWarp})\\[-6pt]\\
\hspace*{2mm}\remHyp{\ref{panoptic-640}} 640 (\texttt{HWarp})\\[-6pt]\\
\hspace*{2mm}\remHyp{\ref{panoptic-512}} 512 (\texttt{HWarp})\\[-6pt]\\
\hspace*{2mm}\remHyp{\ref{panoptic-384}} 384 (\texttt{HWarp})\\[-6pt]\\
\hspace*{2mm}\remHyp{\ref{panoptic-256}} 256 (\texttt{HWarp})\\[-5pt]}};
 
\end{axis}
\end{tikzpicture}

%% file: figures/warped_image3.tex
\small
    \begin{tikzpicture}
        \node[anchor=south west, inner sep=0] (imageA) at (0,0) {
            \includegraphics[draft=false,width=0.33\textwidth]{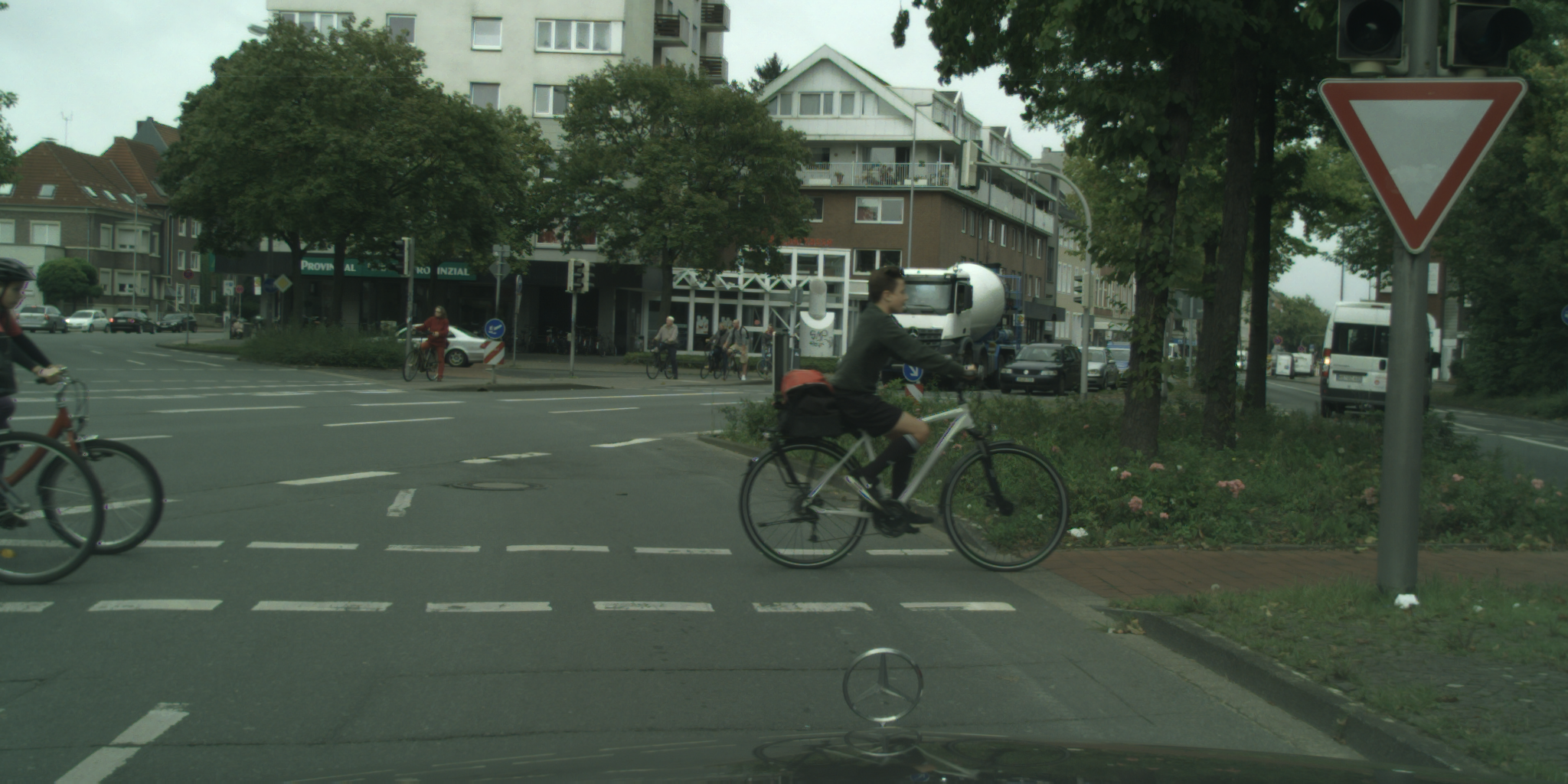}
        };
        \node[anchor=north west, yshift=-0.3em, xshift=3em, fontscale=0.3] at (imageA.south west) {(a) Original-sized image $\mathbf{x}$};

        \node[anchor=south west, inner sep=0] (imageB) at (0,-1.95) {
            \includegraphics[draft=false,width=0.33\textwidth]{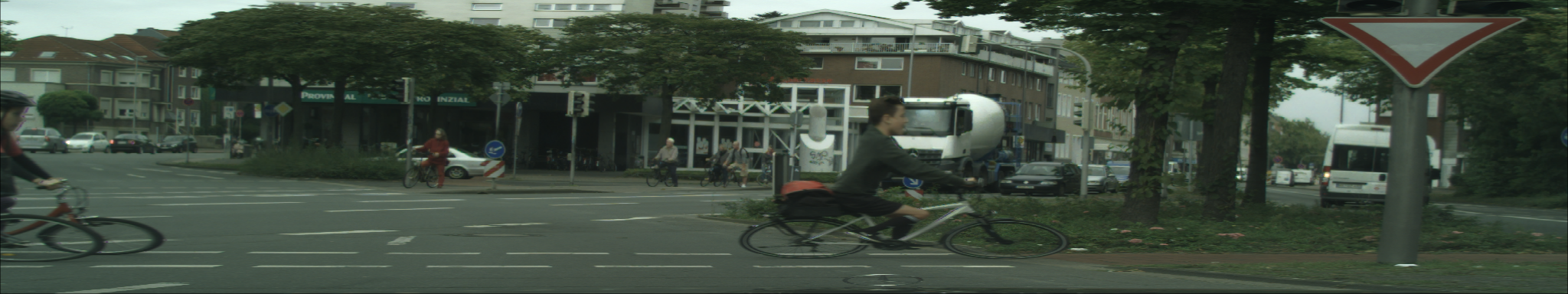}
        };
        \node[anchor=north west, yshift=-0.3em, xshift=4.5em, fontscale=0.3, align=center] at (imageB.south west) {(b) Warped image $\mathbf{x}^*$};

        \node[anchor=south west, inner sep=0] (imageA2) at (6,0) {
            \includegraphics[draft=false,width=0.33\textwidth]{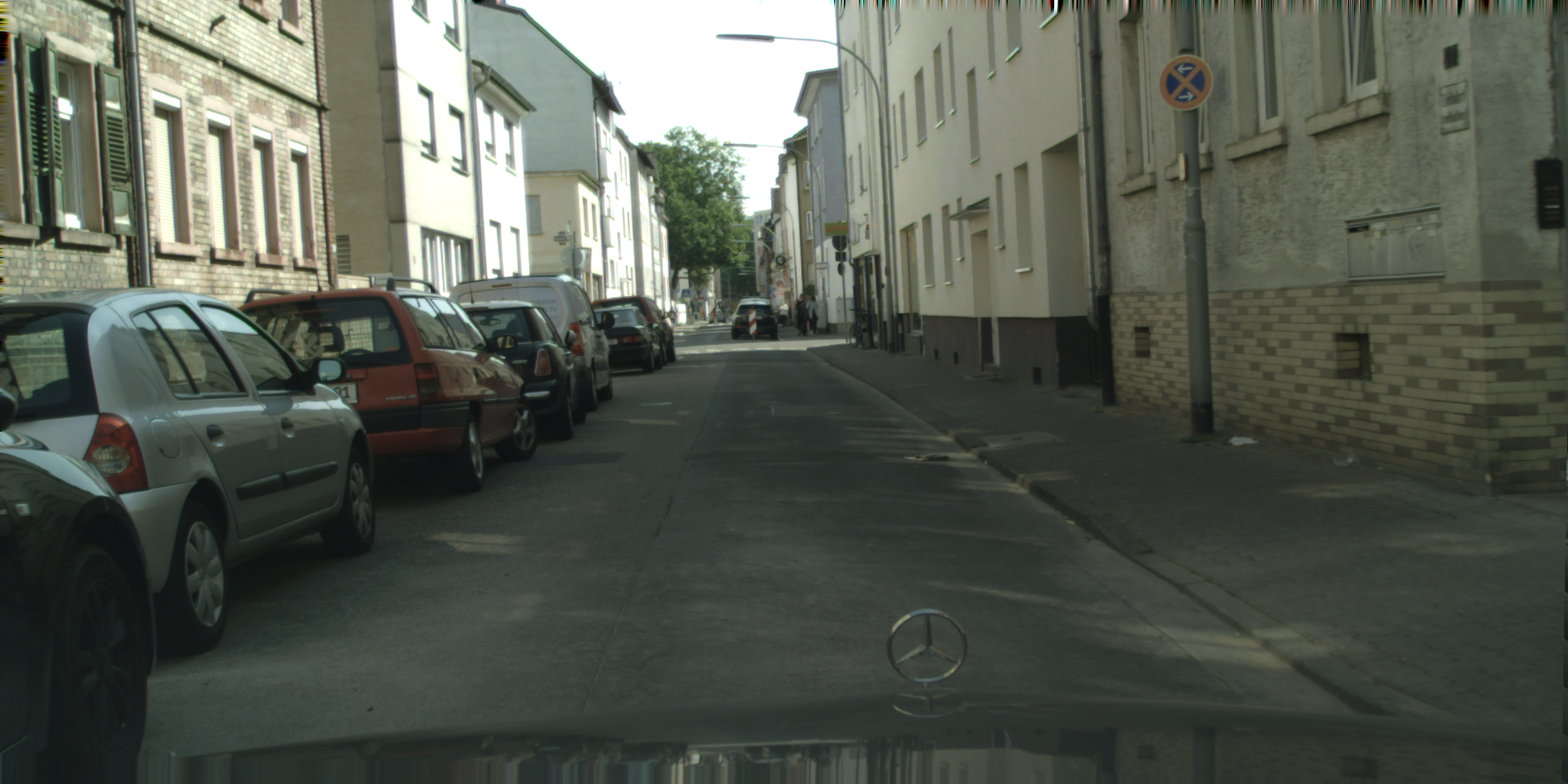}
        };
        \node[anchor=north west, yshift=-0.3em, xshift=3em, fontscale=0.3] at (imageA2.south west) {(a) Original-sized image $\mathbf{x}$};

        \node[anchor=south west, inner sep=0] (imageB2) at (6,-1.95) {
            \includegraphics[draft=false,width=0.33\textwidth]{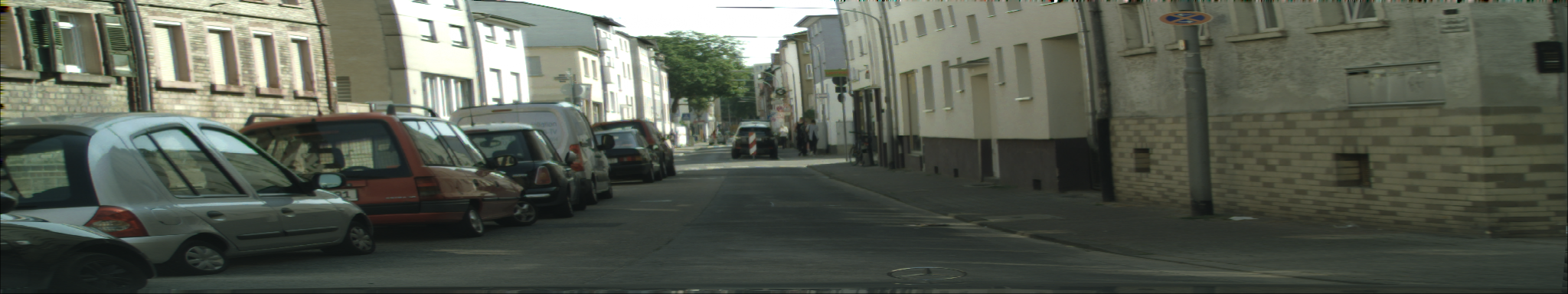}
        };
        \node[anchor=north west, yshift=-0.3em, xshift=4.5em, fontscale=0.3, align=center] at (imageB2.south west) {(b) Warped image $\mathbf{x}^*$};

        \node[anchor=south west, inner sep=0] (imageA3) at (12,0) {
            \includegraphics[draft=false,width=0.33\textwidth]{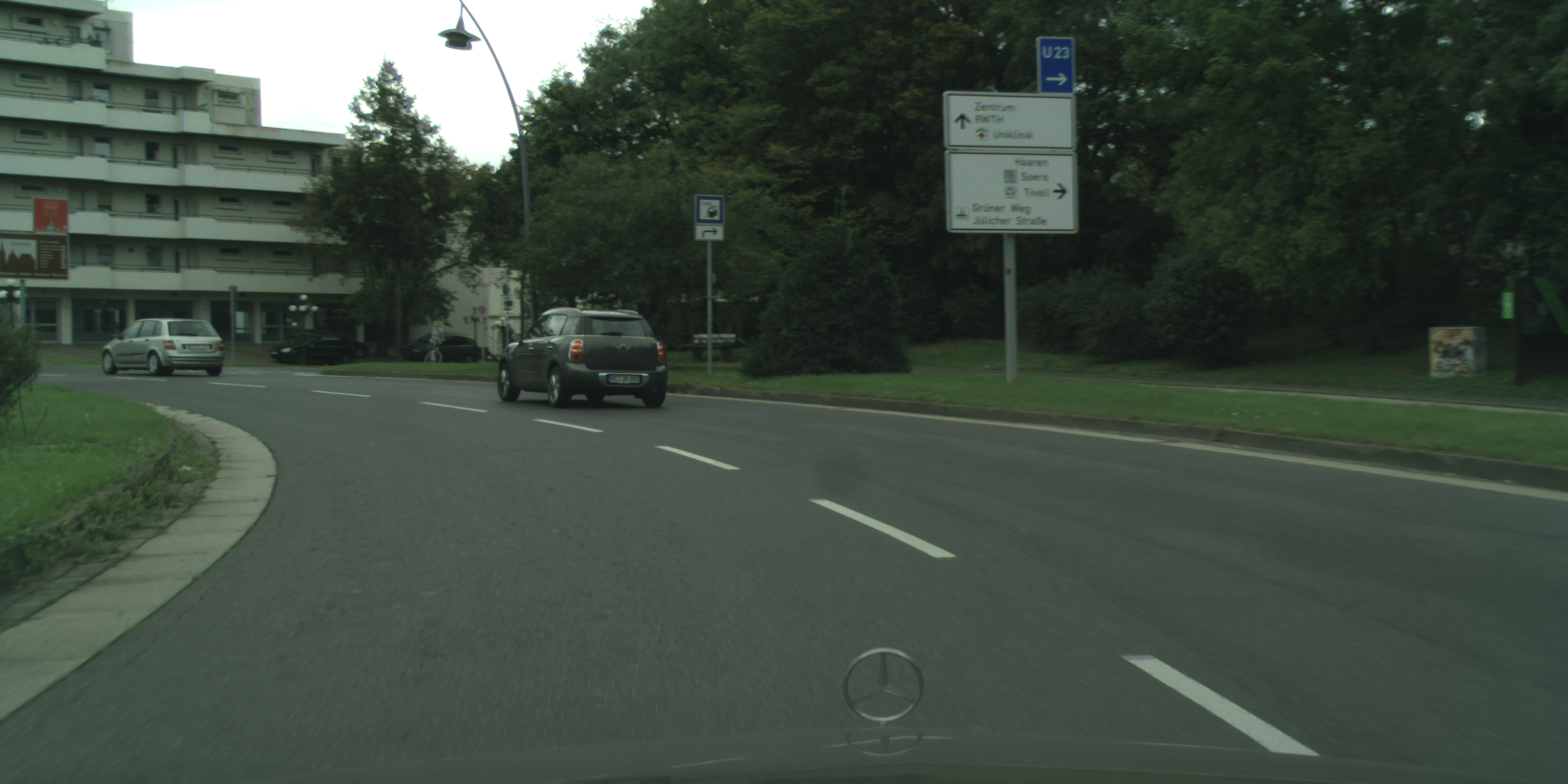}
        };
        \node[anchor=north west, yshift=-0.3em, xshift=3em, fontscale=0.3] at (imageA3.south west) {(a) Original-sized image $\mathbf{x}$};

        \node[anchor=south west, inner sep=0] (imageB3) at (12,-1.95) {
            \includegraphics[draft=false,width=0.33\textwidth]{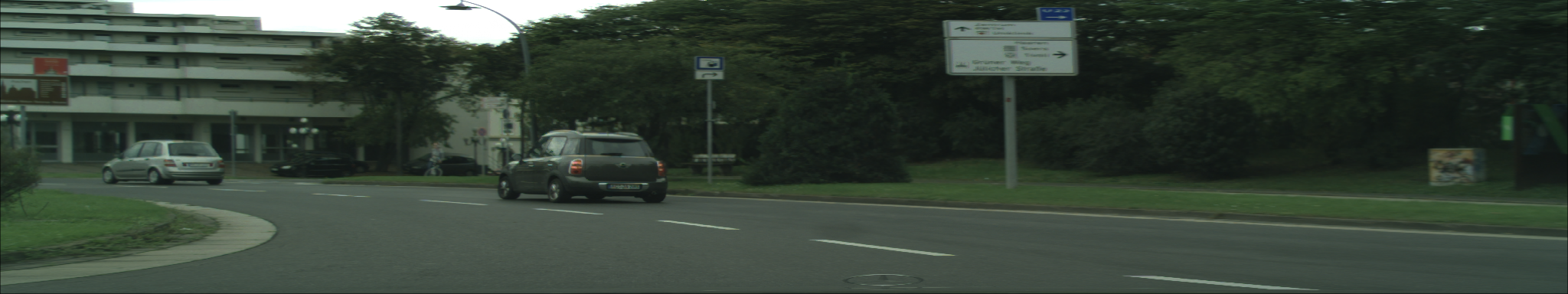}
        };
        \node[anchor=north west, yshift=-0.3em, xshift=4.5em, fontscale=0.3, align=center] at (imageB3.south west) {(b) Warped image $\mathbf{x}^*$};

    \end{tikzpicture}

%% file: figures/pinhole_camera_model/pinhole_model.tex
\begin{tikzpicture}[every node/.style={font=\fontsize{9}{10}\selectfont}]
    \pgfmathsetmacro{\originX}{0}
    \pgfmathsetmacro{\originY}{0}
    \pgfmathsetmacro{\groundX}{6}
    \pgfmathsetmacro{\camY}{\originY+2}
    \pgfmathsetmacro{\camX}{\originX}
    \pgfmathsetmacro{\imageX}{\camX+2}
    \pgfmathsetmacro{\imageY}{\camY}
    \pgfmathsetmacro{\imagePlaneTop}{\camY+0.8}
    \pgfmathsetmacro{\imagePlaneBottom}{\camY-0.8}
    \pgfmathsetmacro{\groundY}{\originY}
    \pgfmathsetmacro{\focalX}{\imageX}
    \pgfmathsetmacro{\focalY}{\camY}
    \pgfmathsetmacro{\intersectX}{\focalX}
    
    \pgfmathsetmacro{\m}{(\groundY-\camY)/(\groundX-\camX)}
    
    \pgfmathsetmacro{\intersectY}{\camY + \m * (\intersectX - \camX)}

    \pgfmathsetmacro{\intersectYCamYCenter}{0.5*\intersectY + 0.5* \camY}

    \coordinate (Camera) at (\camX,\camY);
    \coordinate (Origin) at (\originX,\originY);
    \coordinate (ImageCenter) at (\imageX,\imageY);
    \coordinate (ImagePlaneTop) at (\imageX,\imagePlaneTop);
    \coordinate (ImagePlaneBottom) at (\imageX,\imagePlaneBottom);
    \coordinate (Ground) at (\groundX,\groundY);
    \coordinate (FocalLength) at (\focalX,\focalY);
    \coordinate (Intersection) at (\intersectX,\intersectY);

    \draw[thick] (\camX-1.0, \camY-0.2) rectangle (\camX-0.3, \camY+0.2);
    \draw[thick] (\camX-0.3, \camY) -- (\camX, \camY+0.2) -- (\camX, \camY-0.2) -- cycle;

    \filldraw (Camera) circle (2pt) node[above left] {};
    \filldraw (Origin) circle (2pt) node[below left]{};
    \filldraw (ImageCenter) circle (2pt) node[above right] {};
    \filldraw (Ground) circle (2pt) node[below] {};
    \filldraw (Intersection) circle (2pt) node[above right] {};
    \filldraw (FocalLength) circle (2pt) node[below right] {};

    \draw (ImagePlaneBottom) -- (ImagePlaneTop) node[midway, right] {};

    \draw[dashed, {Stealth[length=2mm, width=2mm]}-{Stealth[length=2mm, width=2mm]},shorten <=0.8mm,   shorten >=0.8mm] (Origin) -- (Camera) node[midway, left] {};
    
    \draw[{Stealth[length=2mm, width=2mm]}-{Stealth[length=2mm, width=2mm]},shorten <=0.8mm,
  shorten >=0.8mm] (Origin) -- (Ground) node[midway, below] {};
    
    \draw[dashed, {Stealth[length=2mm, width=2mm]}-{Stealth[length=2mm, width=2mm]},shorten <=0.8mm,   shorten >=0.8mm] (Camera) -- (Ground) node[midway, above right] {};
    
    \draw[dashed, {Stealth[length=2mm, width=2mm]}-{Stealth[length=2mm, width=2mm]},shorten <=0.8mm,   shorten >=0.8mm] (Camera) -- (Intersection);
    
    \draw[dashed, {Stealth[length=2mm, width=2mm]}-{Stealth[length=2mm, width=2mm]},shorten <=0.8mm,
  shorten >=0.8mm] (Camera) -- (FocalLength) node[midway, below] {};
    
    \draw[line width = 0.5pt] plot[smooth, tension=.7] coordinates {(0.1,2.3) (0.3,2.2) (0.5,2.2) (0.6,2.1)};
    \node [rotate=0, align=center] (f1dim) at (0.2,2.4) {$d^\mathrm{focal}$};
    
    \draw[line width = 0.5pt] plot[smooth, tension=.7] coordinates {(2.0359,2.7643) (2.3,2.9) (2.5,2.7) (2.7,2.8)};
    \node [rotate=0, align=center] (f1dim) at (3.55,2.8673) {image plane};

    \draw[line width = 0.5pt] plot[smooth, tension=.7] coordinates {(2.0359,\intersectYCamYCenter) (2.3,\intersectYCamYCenter+0.1) (2.5,\intersectYCamYCenter-0.1) (2.7,\intersectYCamYCenter)};
    \node [rotate=0, align=center] (f1dim) at (3.75-0.1,\intersectYCamYCenter+0.0) {$|H^\mathrm{horizon}-h|$};
    
    \draw[line width = 0.5pt] plot[smooth, tension=.7] coordinates {(3.4,0.9) (3.6,1.1) (3.8,1.0) (4.2,1.2)};
    \node [rotate=0, align=center] (f1dim) at (5.1,1.2) {line of sight};
    
    \draw[line width = 0.5pt] plot[smooth, tension=.7] coordinates {(2.0,\camY) (2.35,\camY) (2.35,\camY) (2.35,\camY)};
    \node [rotate=0, align=center] (f1dim) at (2.95,\camY+0.05) {$H^\mathrm{horizon}$};
    
    \draw[line width = 0.5pt] plot[smooth, tension=.7] coordinates {(2.0,\intersectY) (2.2608,\intersectY) (2.2608,\intersectY) (2.35,\intersectY)};
    \node [rotate=0, align=center] (f1dim) at (2.4456,\intersectY+0.05) {$h$};

    \draw[{Stealth[length=2mm, width=2mm]}-{Stealth[length=2mm, width=2mm]},shorten <=0.8mm,
  shorten >=0.8mm] (ImageCenter) -- (Intersection) node[midway, below] {};
    
    \node [rotate=0, align=center] (f1dim) at (2.3,0.25) {$d^\mathrm{ground}$};
    
    \node [rotate=0, align=center] (f1dim) at (-0.45,0.8) {$d^\mathrm{cam}$};

    \pic [draw, <->,
      angle radius=8mm, angle eccentricity=0.7,
      "$\alpha$"] {angle = Origin--Camera--Intersection};

    \pic [draw, <->,
      angle radius=17mm, angle eccentricity=0.7, text height=-0.05cm, "$\pi\!/\!2\!-\!\alpha$"{yshift=-2.5pt}] {angle = Intersection--Camera--ImageCenter};

\end{tikzpicture}

%% file: tables/comparison_Hwarp-_and_HWarp.tex
\setlength{\tabcolsep}{2pt}
\aboverulesep=0pt
\belowrulesep=0pt
\hspace{-0.33cm}

\resizebox{0.6\linewidth}{!}{
\begin{tabular}{@{}lrrrrrr@{}}
\toprule[.9pt]
\textbf{Method} & $H^*$ & K & \makecell{\textbf{FLOPs}\\(G)} & \makecell{\textbf{fps}\\ \texttt{A100}} & \makecell{\textbf{fps}\\ \texttt{1080}} & \textbf{\makecell{mIoU \\$\csval$ (\%)}}\vspace{0.5mm}\stz \\
\midrule
\texttt{OpenCV} \cite{opencv_library} & $992$ & - & 0.0 & 40 & 18 & 76.30\stz \\
\texttt{Kornia (Pytorch grid\_sample) \cite{eriba2019kornia}} & $992$ & - & 0.0 & \underline{2222} & 772 & 76.25\stz \\
\midrule
\texttt{HWarp}$^-$ & $992$ & - & 45.8 & 192 & 188 & \textbf{76.69}\stz \\
\midrule
\texttt{HWarp} & $992$ & 1 & 8.3 & 1020 & 1030 & \textbf{76.69}\stz \\
\texttt{HWarp} & $992$ & 4 & 2.1 & 2174 & \underline{1680} & \textbf{76.69}\stz \\
\texttt{HWarp} & $992$ & 8 & 1.0 & \textbf{2326} & \textbf{1863} & \textbf{76.69}\stz \\
\texttt{HWarp} & $992$ & 16 & \underline{0.5} & 1282 & 1082 & \textbf{76.69}\stz \\
\texttt{HWarp} & $992$ & 32 & \textbf{0.3} & 676 & 601 & \textbf{76.69}\stz \\
\midrule\midrule
\texttt{OpenCV} \cite{opencv_library} & $512$ & - &0.0 & 45 & 18 & 70.01\stz \\
\texttt{Kornia (Pytorch grid\_sample) \cite{eriba2019kornia}} & $512$ & - & 0.0 & 2174 & 770 & 69.94\stz \\
\midrule
\texttt{HWarp}$^-$ & $512$ & - & 23.6 & 357 & 195 & \underline{70.34}\stz \\
\midrule
\texttt{HWarp} & $512$ & 1 & 4.3 & 1818 & 1062 & \underline{70.34}\stz \\
\texttt{HWarp} & $512$ & 4 & 1.1 & \textbf{3333} & \underline{1717} & \textbf{70.35}\stz \\
\texttt{HWarp} & $512$ & 8 & 0.5 & \underline{2283} & \textbf{1887} & \underline{70.34}\stz \\
\texttt{HWarp} & $512$ & 16 & \underline{0.3} & 1220 & 1159 & 70.33\stz \\
\texttt{HWarp} & $512$ & 32 & \textbf{0.1} & 667 & 624 & 70.32\stz \\
\midrule

\bottomrule[.9pt]
\end{tabular}}

%% file: tables/comparison_with_pruning_1080.tex
\setlength{\tabcolsep}{2pt}
\aboverulesep=0pt
\belowrulesep=0pt
\hspace{-0.33cm}
\resizebox{0.6\linewidth}{!}{
\begin{tabular}{@{}clrrrr@{}}
\toprule[.9pt]
\textbf{Model} & \textbf{Method} & \makecell{\textbf{FLOPs}\\(G)}& \makecell{\textbf{fps}\\ \texttt{A100}} & \makecell{\textbf{fps}\\ \texttt{1080}} & \textbf{\makecell{mIoU \\$\csval$ (\%)}}\vspace{0.5mm}\stz \\
\midrule

\multirow{5}{*}{\rotatebox{90}{\shortstack{\texttt{SegFormer} \\ \texttt{MiT-B0}}}}
 & \texttt{None}$^\circ$ \cite{Xie2021} & 126 & - & - & 76.2{\scriptsize\textcolor{white}{$\pm$ 0.0}} \stz \\
 & \texttt{DynaSegFormer}$^\circ$ \cite{Bai} & 47 & - & - & 74.3{\scriptsize\textcolor{white}{$\pm$ 0.0}} \stz \\
\cmidrule{2-6}
 & \texttt{None} \cite{Xie2021}& 126 & 23.6 & 5.7 & 76.4\textsuperscript{\scriptsize$\pm$ 0.4} \stz \\
 & Ours: \texttt{HWarp} (S)& \textbf{46} & \textbf{35.2} & \textbf{13.6} & {75.0}\textsuperscript{\scriptsize$\pm$ 0.0} \stz \\
 & Ours: \texttt{HWarp}$^+$ (S)& \textbf{46} & \textbf{35.2} & \textbf{13.6} & 75.4\textsuperscript{\scriptsize$\pm$ 0.6} \stz\\
\midrule\midrule

\multirow{5}{*}{\rotatebox{90}{\shortstack{\texttt{SegFormer} \\ \texttt{MiT-B2}}}}
 & \texttt{None}$^\circ$ \cite{Xie2021} & 717 & - & - & 81.0{\scriptsize\textcolor{white}{$\pm$ 0.0}} \stz \\
 & \texttt{DynaSegFormer}$^\circ$ \cite{Bai}  & 287 & - & - & 80.3{\scriptsize\textcolor{white}{$\pm$ 0.0}} \stz \\
\cmidrule{2-6}
 & \texttt{None} \cite{Xie2021}& 717 & 10.1 & 2.4 & 81.0\textsuperscript{\scriptsize$\pm$ 0.1} \stz \\
 & Ours: \texttt{HWarp} (M) & \textbf{203} & \textbf{14.2} & \textbf{5.2} & {80.3}\textsuperscript{\scriptsize$\pm$ 0.2} \stz \\
 & Ours: \texttt{HWarp}$^+$ (M) & \textbf{203} & \textbf{14.2} & \textbf{5.2} & 80.5\textsuperscript{\scriptsize$\pm$ 0.1} \stz \\
\midrule\midrule

\multirow{5}{*}{\rotatebox{90}{\shortstack{\texttt{PSPNet} \\ \texttt{ResNet101}}}}
 & \texttt{None}$^\circ$ \cite{Zhao2016a, CAP} & 2228 & - & - & 78.4{\scriptsize\textcolor{white}{$\pm$ 0.0}} \stz \\
 & CAP$^\circ$ \cite{CAP}  & 1453 & - & - & 78.2{\scriptsize\textcolor{white}{$\pm$ 0.0}} \stz \\
\cmidrule{2-6}
 & \texttt{None} \cite{Zhao2016a}& 2051 & 12.1 & 1.8 & 78.7\textsuperscript{\scriptsize$\pm$ 0.4} \stz \\
 & Ours: \texttt{HWarp} (L) & \textbf{1275} & \textbf{18.8} & \textbf{2.8} & 79.0\textsuperscript{\scriptsize$\pm$ 0.3} \stz \\
 & Ours: \texttt{HWarp}$^+$ (L) & \textbf{1275} & \textbf{18.8} & \textbf{2.8} & {78.8}\textsuperscript{\scriptsize$\pm$ 0.6} \stz \\
\midrule\midrule

\multirow{6}{*}{\rotatebox{90}{\shortstack{\texttt{DeepLabV3} \\ \texttt{ResNet101}}}}
 & \texttt{None}$^\circ$ \cite{Chen2017, chen2022mtp} & \textit{202} & - & - & 78.7{\scriptsize\textcolor{white}{$\pm$ 0.0}} \stz \\
 & Slimming$^\circ$ \cite{slimming, chen2022mtp}  & \textit{155} & - & - & 78.4{\scriptsize\textcolor{white}{$\pm$ 0.0}} \stz \\
 & MTP$^\circ$ \cite{chen2022mtp} & \textit{158} & - & - &78.6{\scriptsize\textcolor{white}{$\pm$ 0.0}} \stz \\
\cmidrule{2-6}
 & \texttt{None} \cite{Chen2017}& 2781 & 11.0 & 1.3 & 78.8\textsuperscript{\scriptsize$\pm$ 0.3} \stz \\
 & Ours: \texttt{HWarp} (L)& \textbf{1728} & \textbf{17.2} & \textbf{2.1} & 78.8\textsuperscript{\scriptsize$\pm$ 0.3} \stz \\
 & Ours: \texttt{HWarp}$^+$ (L)& \textbf{1728} & \textbf{17.2}& \textbf{2.1} & 78.6\textsuperscript{\scriptsize$\pm$ 0.1} \stz \\
\midrule\midrule

\multirow{7}{*}{\rotatebox{90}{\shortstack{\texttt{BiSeNet} \\ \texttt{ResNet18}}}} 
 & \texttt{None}$^\circ$ \cite{Yu2018, chen2022mtp} & 104 & - & - & 74.8{\scriptsize\textcolor{white}{$\pm$ 0.0}} \stz \\
 & Slimming$^\circ$ \cite{slimming, chen2022mtp} & 86 & - & - & 73.0{\scriptsize\textcolor{white}{$\pm$ 0.0}} \stz \\
 & FPGM$^\circ$ \cite{he2019filter, chen2022mtp} & 87 & - & - & 73.1{\scriptsize\textcolor{white}{$\pm$ 0.0}} \stz \\
 & MTP$^\circ$ \cite{chen2022mtp} & 88 & - & - & 73.5{\scriptsize\textcolor{white}{$\pm$ 0.0}} \stz \\
\cmidrule{2-6}
 & \texttt{None} \cite{Yu2018}& 119 & 93.8 & 33.4 & 74.4\textsuperscript{\scriptsize$\pm$ 0.1} \stz \\
 & Ours: \texttt{HWarp} (L) & \textbf{74} & \textbf{114.3} & \textbf{47.0} & {73.6}\textsuperscript{\scriptsize$\pm$ 0.3} \stz \\
 & Ours: \texttt{HWarp}$^+$ (L) & \textbf{74} & \textbf{114.3} & \textbf{47.0} & 73.6\textsuperscript{\scriptsize$\pm$ 0.6} \stz \\
\bottomrule[.9pt]
\end{tabular}}

%% file: figures/warpingmatrixA/matrix_slicing_tanh.tex
\large

\pgfplotstableread[col sep=comma]{figures/warpingmatrixA/data_tanh.csv}\datatable

\begin{tabular}{cc}

\begin{tikzpicture}[every node/.style={font=\fontsize{28}{30}\selectfont}]
\begin{axis}[
    xlabel={$h^*$},
    ylabel={$h$},
    grid=minor,
    minor xtick={0.5,1.5,...,260.5},
    minor ytick={0.5,1.5,...,260.5},
    xtick={1,8,16,...,64},
    ytick={1,8,16,24,32,40,48,56,64},
    yticklabels={1,8,16,24,$\textcolor{red}{H^\mathrm{tanh}}\ 32$,40,48,56,64},
    width=7cm, 
    height=14cm, 
    scale only axis,
    ymin=0.5, 
    ymax=64.5, 
    xmin=0.5, 
    xmax=32.5, 
    ylabel style={at={(axis description cs:-0.26,0.6)}, anchor=south},
    title style={at={(0.5,-0.26)}, anchor=north, align=center},
]

\addplot[
      only marks,
      mark=*,
      mark options={solid},
      mark size=1.313pt,
      line width=1.0pt,
                  ] table [x=hstar, y=h] {\datatable};

\addplot[red, line width=2pt] coordinates {(0,32) (100,32)};

\end{axis}

\end{tikzpicture}

\end{tabular}

%% file: tables/tanhWarp.tex
\setlength{\tabcolsep}{2pt}
\aboverulesep=0pt
\belowrulesep=0pt
\hspace{-0.33cm}

\begin{tabular}{@{}lrrr@{}}
\toprule[.9pt]
\textbf{Method} & $H^*$ & $W^*$ & \textbf{\makecell{mIoU \\$\csval$ (\%)}}\stz \\
\midrule

\texttt{tanh-warp} \cite{Lin_2019_CVPR} ($H^\mathrm{tanh}=\frac{H}{2}$) & $704$ & $1504$ & 74.1\stz \\
\texttt{tanh-warp}, horizon-aligned ($H^\mathrm{tanh}=H^\mathrm{horizon}$) & $704$ & $1504$ & \underline{74.6}\stz \\
Our $M(h)$ in \texttt{HWarp} ($H^\mathrm{horizon}$)& $704$ & $1504$ & \textbf{75.0}\stz \\
\bottomrule

\bottomrule[.9pt]
\end{tabular}